\RequirePackage{fix-cm}
\documentclass{article}

\usepackage{microtype}
\usepackage{graphicx}
\usepackage{subcaption}
\usepackage{booktabs}
\usepackage{tabularx}
\usepackage{multirow}
\usepackage[hyperfootnotes=false]{hyperref}
\usepackage{bookmark}

\usepackage[preprint]{icml2026}

\usepackage{amsmath,amssymb,mathtools,amsthm}
\usepackage{algorithm}
\usepackage{algorithmic}
\usepackage{xcolor}
\newcommand{\src}[2]{\textsuperscript{\hyperlink{cite.#1}{#2}}}
\usepackage{colortbl}
\definecolor{tabhead}{HTML}{EAF1FB}
\definecolor{tabgroup}{HTML}{F4F5F7}
\definecolor{tabours}{HTML}{E8F4EA}
\usepackage{float}
\usepackage{placeins}
\newcommand{\tabstyle}{\setlength{\aboverulesep}{0pt}\setlength{\belowrulesep}{0pt}\renewcommand{\arraystretch}{1.25}}
\newcommand{\headrow}{\rowcolor{tabhead}}
\usepackage[capitalize,noabbrev]{cleveref}

\theoremstyle{plain}
\newtheorem{theorem}{Theorem}
\newtheorem{proposition}{Proposition}
\newtheorem{lemma}{Lemma}[section]
\newtheorem*{liftlemma}{Lemma}
\newtheorem{corollary}{Corollary}
\theoremstyle{definition}

\theoremstyle{remark}

\newcommand{\R}{\mathbb{R}}
\newcommand{\E}{\mathbb{E}}
\newcommand{\tr}{\operatorname{tr}}
\newcommand{\colsp}{\operatorname{col}}
\newcommand{\diam}{\operatorname{diam}}
\newcommand{\Aset}{\mathcal{A}}
\newcommand{\Wset}{\mathcal{W}}
\crefname{appendix}{Appendix}{Appendices}
\Crefname{appendix}{Appendix}{Appendices}

\icmltitlerunning{Affine Concept Fields for Activation Steering}

\usepackage{enumitem}
\usepackage{etoolbox}
\apptocmd{\normalsize}{%
  \setlength{\abovedisplayskip}{5pt plus 2pt minus 2pt}%
  \setlength{\belowdisplayskip}{5pt plus 2pt minus 2pt}%
  \setlength{\abovedisplayshortskip}{2pt plus 2pt}%
  \setlength{\belowdisplayshortskip}{4pt plus 2pt minus 2pt}}{}{}
\begin{document}
\lefthyphenmin=2 \righthyphenmin=3
\twocolumn[
  \icmltitle{Affine Concept Fields: A Unified Framework for Activation Steering}
  \begin{icmlauthorlist}
    \icmlauthor{Luqing Wang}{mbz}
    \icmlauthor{Xinyue Xu}{ox}
    \icmlauthor{Lijie Hu}{mbz}
  \end{icmlauthorlist}
  \icmlaffiliation{mbz}{MBZUAI, Abu Dhabi, UAE}
  \icmlaffiliation{ox}{University of Oxford, Oxford, UK}
  \icmlcorrespondingauthor{Lijie Hu}{lijie.hu@mbzuai.ac.ae}
  \icmlkeywords{activation steering, representation engineering, polar geometry, affine vector fields}
  \vskip 0.3in
]
\printAffiliationsAndNotice{}

\begin{abstract}
Activation steering has been considered a promising way to control language models at inference time, typically by adding a constant vector.
However, constant translation can even have the opposite effect, pushing activations away from the target.
Representation studies offer one explanation, showing that many concepts lie on nonlinear manifolds such as circles, helices, and cones.
This spurs nonlinear steering methods, yet they typically assume a specific geometry or fit local curves, and lack a general model of concept change that would broaden their applicability.
We propose a unified theoretical framework based on the composition and linear readability of concepts: concept change follows an affine vector field organized around a pole or polar axis.
As a result, observed manifolds emerge as trajectories of its flow under different spectra and drifts.
In this framework, the linear representation hypothesis is the limit where the pole recedes to infinity, and existing steering methods appear as restricted fields with quantifiable bias.
Identifying the full field from paired activation states yields an affine steering method that guides each input along its own trajectory.
Across 15 steering tasks on Llama 3.1 8B and Qwen2.5 7B, it leads on eight of nine task metrics under matched intervention budgets and has the lowest mean paired counterfactual error.
\end{abstract}

\section{Introduction}
\label{sec:intro}

\begin{figure*}[t]
  \centering
  \includegraphics[width=\textwidth]{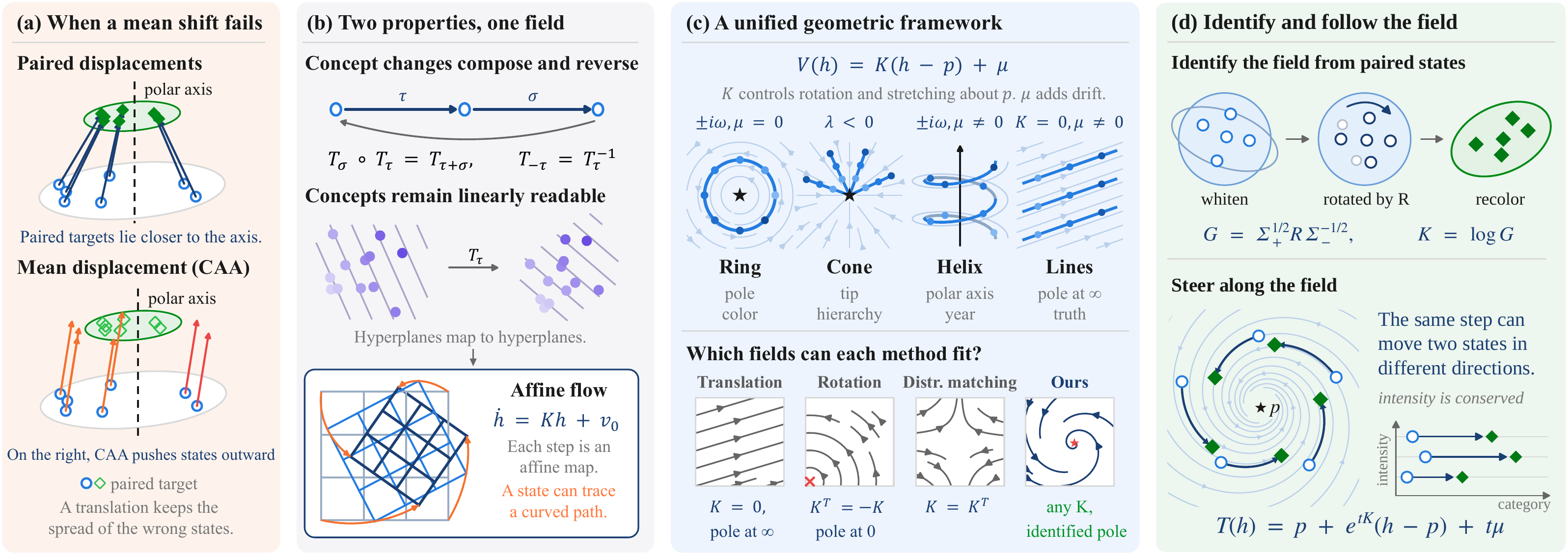}
  \caption{(a) When states on opposite sides of the polar axis need to move inward, a shared shift can push some away from their targets. (b) Composition, reversibility and linear readability lead to an affine field. (c) {Scaling, rotation and drift shape trajectories} around a pole or polar axis. Existing methods constrain the pole or the linear part. (d) We identify the field from paired states. With the same step size, inputs can move in different directions toward their own targets, while conserved readouts, such as emotion intensity, stay fixed.}
  \label{fig:overview}
\end{figure*}

Activation steering has shown strong potential for understanding and controlling large language models at inference time by editing hidden states without updating parameters~\citep{turner2023activation,zou2023representation}.
The most widely used methods, such as CAA~\citep{rimsky2024steering}, ITI~\citep{li2023inference}, and RepE~\citep{zou2023representation}, build on the linear representation hypothesis and treat each concept as a fixed direction in activation space.
CAA takes the difference between the mean activations of positive and negative examples and adds this constant vector to every input.

However, adding a constant vector can have the opposite effect~\citep{tan2024analysing}.
\citet{braun2025understanding} empirically find that linear steering underperforms when paired displacements point in different directions.
Representation studies offer a geometric explanation, showing that many concepts lie on nonlinear manifolds where paths curve, so displacements can even point in opposite directions.
For example, months and colors form circles~\citep{engels2025not}, numbers and years trace helices~\citep{kantamneni2025trigonometry,gurnee2026manifolds}, and hierarchical categories organize into cones or simplices~\citep{park2025hierarchical}.
We quantify the systematic error of constant translation under such geometry and characterize when it reverses (\cref{prop:translation}).

To address these limitations, existing work has moved in two directions.
One line optimizes steering parameters against an output loss~\citep{cao2024bipo,wu2024reft}, which works well but ignores representation geometry and lacks interpretability.
The other introduces richer geometric maps, including distribution matching that aligns first and second moments~\citep{singh2024mimic,rodriguez2025lineas}, angular steering that rotates around the origin~\citep{vu2025angular,you2026spherical}, and manifold methods that fit polynomials or local curves~\citep{raval2026curveball,sarfati2026shape}.
The first two incur bias beyond their fixed geometric priors, whereas curve-fitting methods require continuous samples and reveal no shared structure.
This leaves a gap between manifold findings and steering design. \textbf{What general law does concept change follow that captures diverse manifolds and unifies existing steering methods?}

{We start from two properties of representations.}
First, \emph{concept changes compose and can be reversed}.
Word analogies such as $\textit{king}-\textit{man}+\textit{woman}$~\citep{mikolov2013linguistic} and the opposite effects of positive and negative steering coefficients~\citep{turner2023activation,rimsky2024steering} {motivate a continuous family of reversible steps.}
Linear steering adds the same vector to every input and thus assumes a constant field, $V(h)\equiv v_0$.
Second, \emph{concepts remain linearly readable after a change}~\citep{alain2016understanding,park2024linear,gurnee2024space}.
{We show that these properties imply an affine vector field $\dot h=Kh+v_0$ (\cref{fig:overview}b).}

This affine field directly explains concept geometry: the circles, helices and cones observed in prior work emerge as \emph{trails left by the flow}.
Its equilibria form the \emph{pole}, and when the field carries a drift that $K$ cannot absorb, the pole extends along the drift into a \emph{polar axis}.
{In each mode, the eigenvalues of $K$ give the rates at which states scale and rotate around the pole or polar axis.}
The symmetric part of $K$ scales a state's distance to the pole, whereas the skew-symmetric part rotates it at fixed radius.

\begingroup\parfillskip=0pt plus .45\linewidth
{This framework relates existing methods to affine fields} (\cref{fig:overview}c).
Translation methods set $K=0$, which puts the pole at infinity.
Angular methods fix the pole at the origin and keep only a pure rotation.
MiMiC uses a symmetric $K$, which excludes a rotational component.
Local curve methods let the pole vary with position but lose a single global description.
{Our analysis quantifies how a misplaced pole or a mismatch in the linear operator $K$ can introduce systematic bias.}\par\endgroup

Identifying this field in a high-dimensional activation space is challenging because neither the concept subspace nor its geometric type is known in advance.
We therefore estimate the full affine field from paired activations in a low-dimensional concept subspace.
Its decomposition gives the pole or polar axis, and the spectrum of $K$ {helps identify the geometric type.}
At steering time, each input follows its own trajectory, changing the target concept while leaving conserved readouts unchanged (\cref{prop:conserve}).

We evaluate our framework on five synthetic manifolds and 15 steering tasks on Llama and Qwen.
It leads baselines on nearly every task metric within budget with the lowest counterfactual error, while further analyses confirm our theoretical predictions and pole semantics.

Our main contributions are as follows.
\begin{itemize}[leftmargin=*,topsep=2pt,itemsep=2pt,parsep=0pt]
\item \textbf{Understanding.} We show concept change follows an affine field around a pole or polar axis. Observed manifolds are traced by the flow across spectra and drifts, and the pole marks a concept present without a specific value.
\item \textbf{Diagnosis.} {We unify existing methods as restricted fields and quantify their errors.} Specifically, translation error grows as displacements diverge, wrong poles add a constant offset, and distribution matching drops rotation.
\item \textbf{Control.} {We identify the full field with its pole or polar axis and geometric type from paired states, steering each input along its trajectory at variable strength.}
\end{itemize}

\vspace{-5pt}\noindent{\textbf{Notation.} The appendix opens with a \hyperref[app:notation]{list of symbols}.}\par\vspace{-9pt}

\section{Reframe Concepts as Fields}
\label{sec:field}

We now formalize concept changes as affine vector fields and characterize their geometry around a pole or polar axis, with the linear representation hypothesis as a limit.

\subsection{Reframe Concept Changes to Affine Fields}
\label{sec:manifold-to-field}

\begin{figure}[t]
  \centering
  \includegraphics[width=\columnwidth]{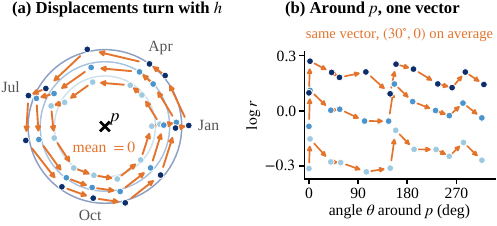}
  \caption{Month displacements in three context groups, shaded by distance to $p$. (a) In Cartesian coordinates the displacements turn along the circles, and their mean is {zero}. (b) In log-polar coordinates around $p$, the displacements align across all three groups, averaging $(30^\circ,0)$.}
  \label{fig:manifold}
\end{figure}

Let $h\in\R^d$ {denote the representation of a concept at a fixed layer and token position.}
In \cref{fig:manifold}a, displacements to the next month change direction around the ring and nearly cancel.
Since no single steering vector captures these displacements, we model a concept change by a family of maps $\{T_\tau\}_{\tau\in\R}$ on $\R^d$, where $T_\tau(h)$ is the state after $\tau$ steps.
{We formalize these changes through two properties.}

\textbf{Reversible composition.}
Consistent with prior work~\citep{mikolov2013linguistic,turner2023activation,rimsky2024steering}, applying $\tau$ steps followed by $\sigma$ steps equals applying $\tau+\sigma$ steps, and stepping by $-\tau$ inverts a step of $\tau$.
{We model $\{T_\tau\}_{\tau\in\R}$ as a continuous \emph{one-parameter group},}
\begin{equation}
  T_0=\mathrm{id},\qquad T_{\tau+\sigma}=T_\sigma\circ T_\tau .
  \label{eq:group}
\end{equation}
\textbf{Preserved linear readability.}
{Linear probes measure concepts through scores $u^\top h$, whose level sets are hyperplanes~\citep{alain2016understanding,park2024linear,gurnee2024space}.
For each probe direction $u\in\mathcal U$ and step $\tau$, we require}
\begin{equation}
  T_\tau\bigl(\{h:u^\top h=c\}\bigr)=\{h:u'^\top h=c'\},
  \label{eq:hyperplane-map}
\end{equation}
{for all $c\in\R$, where $u'\ne0$ may depend on $u$ and $\tau$, and $c'$ may also depend on $c$. Thus the probe direction and score scale may change.}

\begin{samepage}
\begin{theorem}[Concept changes are affine flows]
\label{prop:affine}
{Let $d\ge2$ and let $\{T_\tau\}$ be a continuous one-parameter group~\eqref{eq:group} on $\R^d$. If~\eqref{eq:hyperplane-map} holds for $d+1$ directions in general position, then $T_\tau$ is the flow of the affine field}
\begin{equation}
  V(h)=Kh+v_0 .
  \label{eq:affine}
\end{equation}
\end{theorem}
\end{samepage}

{The proof (\cref{app:proof-affine}) shows that~\eqref{eq:hyperplane-map} makes each $T_\tau$ affine, while the group law~\eqref{eq:group} makes these maps the flow of a single affine field.}
This result explains \cref{fig:manifold}a: although each map $T_\tau$ is affine in $h$, a nonzero $K$ makes the velocity $Kh+v_0$ vary with position, so trajectories in $\tau$ can still curve.
A constant steering vector is the special case $K=0$, where the field is the same at every state.

\subsection{Structure and Motion of Affine Fields}
\label{sec:affine}

Equation~\eqref{eq:affine} is compact, but its constant term $v_0$ mixes two effects: one part only shifts the center of motion and can be absorbed into $K$, while the rest moves every state in the same way.
The following theorem separates them.

\begin{theorem}[Structure of affine fields]
\label{thm:structure}
Let $\operatorname{rank}K^2=\operatorname{rank}K$.
Then $\R^d=\ker K\oplus\colsp K$, and every affine field $V(h)=Kh+v_0$ can be written uniquely as
\begin{equation}
  V(h)=K(h-p)+\mu,\qquad p\in\colsp K,\ \ \mu\in\ker K .
  \label{eq:field}
\end{equation}
Its flow $T_\tau=\varphi_\tau$ is
\begin{equation}
  \varphi_\tau(h)=p+e^{\tau K}(h-p)+\tau\mu,\qquad\tau\in\R .
  \label{eq:flow}
\end{equation}
\end{theorem}

The proof is in \cref{app:proof-structure}. The condition $\operatorname{rank}K^2=\operatorname{rank}K$ is mild: it excludes only a defective zero eigenvalue and always holds when $K$ is normal.

Geometrically, decomposition~\eqref{eq:field} locates the center of the concept.
On $p+\ker K$, the term $K(h-p)$ vanishes and the field reduces to the \emph{drift} $\mu$.
When $\mu=0$, every state in $p+\ker K$ is an equilibrium, and we call this subspace the \emph{pole}.
When $\mu\neq0$, $p+\ker K$ has no equilibria and slides along $\mu$, so the line through $p$ along $\mu$ is the \emph{polar axis}.

To describe motion around the pole or polar axis, project $h-p$ onto the active subspace $\colsp K$ along $\ker K$, and let $q=\operatorname{rank}K$.
In an orthonormal basis of $\colsp K$, this component $z\in\R^q$ obeys $\dot z=Mz$, where \mbox{$M\in\R^{q\times q}$} represents $K$ on $\colsp K$ (\cref{app:radius-direction}).
In polar coordinates \mbox{$r=\|z\|>0$} and $\boldsymbol{\theta}=z/r$,
\begin{equation}
  \frac{dr}{d\tau}=\bigl(\boldsymbol{\theta}^\top M\boldsymbol{\theta}\bigr)\,r,\qquad
  \frac{d\boldsymbol{\theta}}{d\tau}=\bigl(I-\boldsymbol{\theta}\boldsymbol{\theta}^\top\bigr)M\boldsymbol{\theta} .
  \label{eq:radius-direction}
\end{equation}
Writing $M=M_{\mathrm s}+M_{\mathrm k}$ with $M_{\mathrm s}$ symmetric and $M_{\mathrm k}$ skew-symmetric gives $\boldsymbol{\theta}^\top M_{\mathrm k}\boldsymbol{\theta}=0$, so radial scaling is governed by $M_{\mathrm s}$ alone, whereas $M_{\mathrm k}$ rotates without changing $r$.

{These motions can produce} the curved shapes observed in prior work.
{Planar rotation traces rings. Uniform scaling can form cones. Together they can produce spiral bands.}
{Axial drift turns a ring into a helix. When $K=0$, drift alone produces parallel lines.}
{In each mode, the eigenvalue sets the scaling rate through its real part and the rotation rate through its imaginary part (\cref{tab:spectrum}).}

The polar view reveals the invariance hidden in \cref{fig:manifold}a.
For consecutive months, the three context groups move by different displacements but turn through the same angle about $p$ (\cref{fig:manifold}b).
In the log-polar coordinates of \cref{app:proof-polar}, a fixed step $\tau$ acts as a constant translation.

\begin{table}[t]
\centering
\caption{{Typical shapes in the coordinates of \cref{app:proof-polar}. Here $J$ rotates by $90^\circ$, $\lambda,\alpha\ne0$ and $\omega>0$. With axial drift, a rotating point traces a helix and a circle sweeps out a cylinder.} Persona examples use Qwen. Examples marked $^\dagger$ are from \cref{sec:exp-real}.}
\label{tab:spectrum}
\small
\setlength{\tabcolsep}{3pt}
\tabstyle
\begin{tabularx}{\columnwidth}{ll l>{\raggedright\arraybackslash}X}
\toprule
\headrow {Modal block} & $\mu$ & Shape & Examples \\
\midrule
{$\omega J$} & $0$ & ring & days\src{engels2025not}{1}, months\src{engels2025not}{1}, color$^\dagger$ \\
{$\lambda I$} & $0$ & cone & hierarchy\src{park2025hierarchical}{2} \\
{$\alpha I+\omega J$} & $0$ & spiral band & position\src{song2026hidden}{3} \\
\midrule
{$\omega J$} & $\neq0$ & helix & numbers\src{kantamneni2025trigonometry}{4}, counts\src{gurnee2026manifolds}{5}, year$^\dagger$ \\
{$\lambda I$} & $\neq0$ & funnel & openness$^\dagger$, agreeableness$^\dagger$ \\
{$\omega J$} & $\neq0$ & cylinder & sentiment$^\dagger$, risk aversion$^\dagger$ \\
$K=0$ & $\neq0$ & lines & truth\src{marks2024geometry}{6}, refusal\src{arditi2024refusal}{7} \\
\bottomrule
\end{tabularx}
\end{table}

\subsection{Semantics of Poles and the Linear Limit}
\label{sec:cases}

\begin{figure}[t]
  \centering
  \includegraphics[width=\columnwidth]{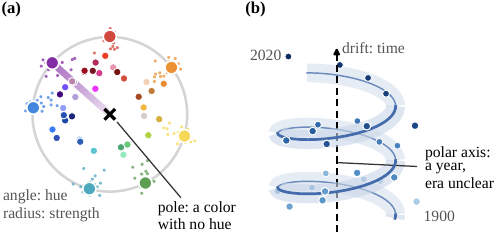}
  \caption{(a) Hues turn around a pole. {Basic hues lie on the ring and other color words inside it, with a square root radius.} Near the pole, a state loses its hue but stays a color. (b) Years {from 1900 to 2020} turn around a polar axis and drift along it. Expressions without a clear era lie near the axis.}
  \label{fig:poleaxis}
  \vspace{-5pt}
\end{figure}

The polar form in~\eqref{eq:radius-direction} suggests two limits.
Moving inward ($r\to0$) reveals the semantics of the pole and polar axis, and sending the center to infinity recovers the linear representation hypothesis.

In~\eqref{eq:radius-direction}, direction $\boldsymbol{\theta}$ can encode a concept value such as hue, and radius $r$ its strength.
At $r=0$ the direction is undefined, suggesting a state where the concept is present without a specific value (\cref{sec:exp-real}).
\begin{itemize}[leftmargin=*,topsep=2pt,itemsep=2pt,parsep=0pt]
\item \emph{Poles ($\mu=0$).}
Moving a state toward the pole $p+\ker K$ fades its specific value while the base concept remains.
For example, in \cref{fig:poleaxis}a, the center of the ring represents a color with no specific hue.
\item \emph{Polar axes ($\mu\neq0$).}
Moving a state onto the axis removes its angular value but keeps its coordinate along $\mu$, which tracks an ordered attribute such as time or intensity.
In \cref{fig:poleaxis}b, years wind around the axis, and expressions without a clear era lie near it.
\end{itemize}

Poles and polar axes are two ends of one family, and a cone links them through the pole at its tip.

\begin{corollary}[A polar axis is a receding pole]
\label{prop:tip}
Let $V$ be as in~\eqref{eq:field} with $\mu\neq0$, and let $e=\mu/\|\mu\|$ and $\ell>0$.
The field
\begin{equation}
  V_\ell(h)=K(h-p)-\frac{\|\mu\|}{\ell}\,ee^\top\bigl(h-p-\ell e\bigr)
  \label{eq:tip}
\end{equation}
vanishes at the tip $p+\ell e$ and satisfies $\|V_\ell(h)-V(h)\|\le\|\mu\|\,\|h-p\|/\ell$ for every $h\in\R^d$.
\end{corollary}

As the tip recedes ($\ell\to\infty$), contraction toward it approaches the uniform drift $\mu$ (\cref{app:drift}).
For $K=0$, the limiting field is a constant steering vector, recovering the linear representation hypothesis.
Translation is thus one restriction, and \cref{sec:restricted} examines the others.

\section[A Unified Field Perspective on Steering]{{A Unified Field Perspective on Steering}}
\label{sec:restricted}
\label{sec:failure}

{We cast existing steering methods as restricted fields \mbox{(\cref{tab:restricted})} and quantify how these restrictions can lead an edit to the target set yet leave it far from its paired target.}

Let $\Wset=\{h_i^-\}_{i=1}^N$ be the source states and $h_i^+\in\Aset\subset\R^d$ their paired targets.
Write $\bar h_\pm$ and $\Sigma_\pm$ for the means and covariances of $h_i^\pm$, $\delta_i=h_i^+-h_i^-$ for each displacement, and $\E$ for expectation over pairs.

{Some methods follow a fixed field, $T=\varphi_t$. Others arise as limits or adapt the edit to the input (\cref{app:taxonomy}).}
To isolate the roles of $K$ and $p$, we take the true change to be a flow without drift at $t=1$,
\begin{equation*}
  T^\star(h)=p^\star+G^\star(h-p^\star),\qquad G^\star=e^{K},
\end{equation*}
and set $h_i^+=T^\star(h_i^-)$.
By~\eqref{eq:radius-direction}, $K$ controls scaling and rotation.
For $K=0$, $G^\star=I$. A symmetric $K$ gives a symmetric positive definite $G^\star$ with no rotation, while a skew-symmetric $K$ gives a rotation.
We analyze the error $T(h)-T^\star(h)$ first for prescribed poles (\cref{sec:prescribed}) and then for free poles (\cref{sec:fitted}).

\begin{table*}[t]
\centering
\caption{{Steering methods viewed through affine fields. A star marks a choice of direction, plane or step that depends on the input. $\Pi$ denotes an orthogonal projection (\cref{app:taxonomy}).}}
\label{tab:restricted}
\small
\tabstyle
\begin{tabularx}{\textwidth}{lll>{\raggedright\arraybackslash}X}
\toprule
\headrow Family & {Generator} & {Pole or center} & Methods \\
\midrule
Translation & $K=0$ & at infinity & ActAdd, CAA, ITI, RepE, {CAST$^*$, ACT$^*$} \\
Projection & {$K=-\Pi$, $t\to\infty$} & {affine hyperplane} & \leavevmode{Directional Ablation, ACE} \\
Scaling & {$K^\top=K$} & {origin or a mean} & \leavevmode{SADI, Conceptors} \\
Rotation & $K^\top=-K$ & origin & \leavevmode{Angular Steering, Spherical Steering$^*$, HPR$^*$} \\
Distribution matching & $K^\top=K$ & fixed set if $\mu=0$ & MiMiC, Linear-AcT \\
{Nonlinear map} & {local description} & {varies with input} & Curveball, Manifold Steering, {Retrieval steering} \\
\midrule
\rowcolor{tabours} Ours & {general $K$} & {estimated from pairs} & \\
\bottomrule
\end{tabularx}
\end{table*}

\begin{figure*}[t]
  \centering
  \includegraphics[width=\textwidth]{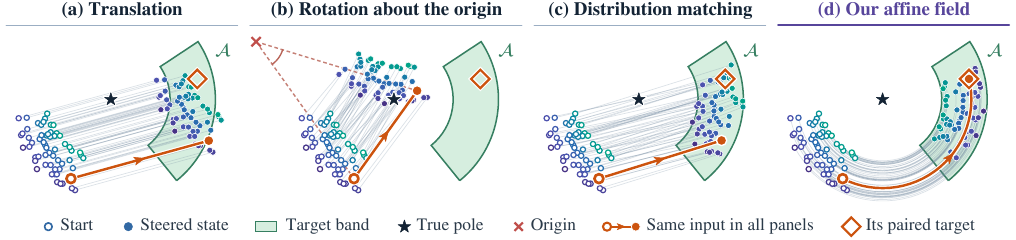}
  \caption{\textbf{One arc, four steering maps.} Each input must turn $130^\circ$ about the true pole to reach its own target in the green band $\Aset$. The diamond marks the target of the orange input. (a) Translation misses the turn. (b) Rotation uses the wrong center. (c) Matching moments sends this input into the band but misses its target. (d) Our field recovers the turn.}
  \label{fig:compare}
\end{figure*}

\subsection{Fields with a Prescribed Pole}
\label{sec:prescribed}

\paragraph{Pole at infinity.}
Translation methods set $K=0$, placing the pole at infinity (\cref{sec:cases}; \citealp{turner2023activation,rimsky2024steering,li2023inference,zou2023representation}).
Gated variants use a probe or gate to decide when to apply the translation~\citep{lee2025cast,wang2025act}.
When states turn or scale around a finite pole, paired displacements diverge, and no single translation can match them all.

\begin{proposition}[Translation around a finite pole]
\label{prop:translation}
For every translation $T_{\mathrm{trans}}(h)=h+v$ and every $h$,
\begin{equation*}
  T_{\mathrm{trans}}(h)-T^\star(h)=(I-G^\star)(h-\bar h_-)+(v-m),
\end{equation*}
where $m=\E\delta_i$ is the mean displacement.
\end{proposition}

\Cref{prop:translation} shows that translation fails structurally (\cref{app:proof-translation}).
CAA sets \mbox{$v=m=\bar h_+-\bar h_-$}, which cancels the constant offset and minimizes mean squared error.
The remaining term is independent of $v$ and grows with distance from $\bar h_-$ along directions the field turns or scales.

A single bound covers three shapes in \cref{tab:spectrum} for $\kappa>0$: uniform scaling $G^\star=\kappa I$ ($\kappa\ne1$) gives a cone, while $G^\star$ acting as $\kappa R(\vartheta)$, a rotation by $\vartheta$ scaled by $\kappa$, on a plane $P$ (fixing $P^\perp$) traces a ring for \mbox{$\kappa=1$} and a spiral band otherwise.
If $\E\|\delta_i\|^2>0$, the relative error $\E\|T_{\mathrm{trans}}(h_i^-)-h_i^+\|^2/\E\|\delta_i\|^2$ of any translation is at least
\begin{equation}
  \eta=\frac{\tr(\Pi_S\Sigma_-)}{\tr(\Pi_S\Sigma_-)+\|\Pi_S(\bar h_--p^\star)\|^2},
  \label{eq:eta-pole}
\end{equation}
with equality at $v=m$. Here $\Pi_S$ projects orthogonally onto $S$, with $S=\R^d$ for the cone and $S=P$ otherwise.
Because $I-G^\star$ scales uniformly on $S$, its scale cancels, leaving the spread in $S$ relative to the mean's distance to the pole. The bound vanishes in the linear limit (\cref{sec:cases}).

When the pole lies inside the data, the displacements can cancel in $m$.
A small step along $m$ then moves the $i$th state away from its own target exactly when
\begin{equation*}
  (h_i^--p^\star)^\top\Pi_S(\bar h_--p^\star)<0,
\end{equation*}
that is, when the state and the mean lie on opposite sides of a hyperplane through the pole (\cref{fig:overview}a).
On both models, this hyperplane accurately predicts these CAA reversals (\cref{app:reversal}).
Translation preserves distances, so $\diam\Wset>\diam\Aset$ rules out any translation from $\Wset$ into $\Aset$ (\cref{fig:compare}a and \cref{app:proof-translation}).

\paragraph{Pole at the origin or a mean.}
{Rotations about the origin use a skew-symmetric $K$ on the chosen plane}~\citep{vu2025angular,you2026spherical}.
{A symmetric $K$ gives scaling and, in the limit, projection}~\citep{arditi2024refusal,marshall2024ace,postmus2024conceptors,wang2025sadi}.
Even with the correct $G^\star$, a prescribed pole $p_0$ can add error.

\begin{proposition}[Wrong pole]
\label{prop:wrong-pole}
Let a method apply $T_{\mathrm{rot}}(h)=p_0+G^\star(h-p_0)$.
Then for every $h$,
\begin{equation*}
  T_{\mathrm{rot}}(h)-T^\star(h)=(I-G^\star)(p_0-p^\star).
\end{equation*}
\end{proposition}

The error is the same for every input and vanishes exactly when $G^\star$ fixes the offset $p_0-p^\star$ (\cref{app:proof-wrong-pole}).
For a rotation by $\vartheta$ in a plane $P$, only the offset within $P$ matters, giving the norm $2|\sin(\vartheta/2)|\,\|\Pi_P(p_0-p^\star)\|$.
In \cref{fig:compare}b, neither the origin nor the arc's mean is the center of rotation, so both miss the paired targets.

\subsection{Fields with a Free Pole}
\label{sec:fitted}

\paragraph{Pole from the data.}
MiMiC matches means and covariances without using the pairs~\citep{singh2024mimic}. Linear-AcT fits a separate affine map to each coordinate using sorted samples~\citep{rodriguez2025lineas}.
Without drift, its fixed points form the pole.
Among affine maps matching both moments, MiMiC minimizes mean squared displacement.

\begin{proposition}[Distribution matching drops rotation]
\label{prop:mimic}
Let $\Sigma_-,\Sigma_+$ be positive definite.
Among all maps $T(h)=\bar h_++G(h-\bar h_-)$ that send $(\bar h_-,\Sigma_-)$ to $(\bar h_+,\Sigma_+)$, the unique minimizer $T_{\mathrm{match}}$ of $\E\|T(h_i^-)-h_i^-\|^2$ has the symmetric positive definite linear part
\begin{equation}
  G_{\mathrm{match}}=\Sigma_-^{-1/2}\bigl(\Sigma_-^{1/2}\Sigma_+\Sigma_-^{1/2}\bigr)^{1/2}\Sigma_-^{-1/2},
  \label{eq:mimic}
\end{equation}
and for every $h$,
\begin{equation*}
  T_{\mathrm{match}}(h)-T^\star(h)=(G_{\mathrm{match}}-G^\star)(h-\bar h_-),
\end{equation*}
which vanishes for all $h$ if and only if $G^\star$ is symmetric positive definite.
\end{proposition}

Any covariance match has the form $G=\Sigma_+^{1/2}Q\,\Sigma_-^{-1/2}$ with $Q$ orthogonal, since whitened states keep unit covariance under $Q$ (\cref{app:proof-mimic}).
{MiMiC minimizes displacement over $Q$. The pairs determine which $Q$ recovers $G^\star$.} In \cref{fig:compare}c, the orange input reaches the band but misses its paired target, since the turn along the arc is lost.

\paragraph{Moving pole.}
{{For nonlinear edits, a local center can depend on $h$ (\cref{app:taxonomy}).}
Curveball {applies a translation in the feature space of a polynomial kernel~\citep{raval2026curveball}.}
Manifold Steering requires continuous labels to trace a mean curve~\citep{sarfati2026shape,wurgaft2026manifold} and applies one shift per value, missing the inner and outer targets of a band (\cref{app:synthetic}).
Retrieval steering pulls $h$ toward the mean of nearby stored targets~\citep{harkness2026when}. {This mean serves as a local pole for $h$.}}

In short, translation error grows as displacements diverge, a misplaced pole adds a constant offset, {MiMiC allows a free pole but requires symmetry}, {and local edits need not share a global field.} {The full map recovers the synthetic targets} (\cref{fig:compare}d and \cref{app:synthetic}).

\section{Identifying and Following the Field}
\label{sec:method}

{We now turn our framework into a steering method learned from paired states $\{(h_i^-,h_i^+)\}_{i=1}^N$ and applied at variable strength (\cref{alg:method}).
When a concept provides unevenly spaced consecutive states $h_1,h_2,\dots$, allowing each adjacent pair its own step size also lets us classify its geometry.}

\subsection{Identifying the Field}
\label{sec:fit}

{For a concept with two values, each pair moves one step along the flow~\eqref{eq:flow}, so $h_i^+=\varphi_1(h_i^-)$.
For a concept with multiple values, such as months or emotions, we also use the adjacent pairs of the consecutive states $h_1,h_2,\dots$ in each context.
When they are unevenly spaced, pair $i$ moves $\tau_i$ steps, so $h_i^+=\varphi_{\tau_i}(h_i^-)$.
By~\eqref{eq:flow}, each displacement
\begin{equation*}
  \delta_i=\bigl(e^{\tau_iK}-I\bigr)(h_i^--p)+\tau_i\mu
\end{equation*}
lies in $\colsp K+\operatorname{span}\{\mu\}$ for any $\tau_i$.}
When $K$ has low rank, this subspace has low dimension even if $d$ is large.
{We model the field in the span of the leading singular vectors of the displacements and apply a shared shift in the orthogonal complement} (\cref{app:rank}).

Within this subspace, matching means and covariances still leaves an orthogonal factor undetermined. To learn a rotation from the pairs, we first whiten both sets of states,
\[
  x_i=\Sigma_-^{-1/2}(h_i^--\bar h_-),\qquad
  y_i=\Sigma_+^{-1/2}(h_i^+-\bar h_+).
\]
Both sets now have zero mean and identity covariance. Every rotation preserves these moments, so we choose the one that best aligns the whitened pairs,
\[
  R\in\arg\min_{Q^\top Q=I,\ \det Q=1}\sum_i\|Qx_i-y_i\|^2 .
\]
We solve this Procrustes problem with a single singular value decomposition~\citep{schonemann1966generalized}.
We then rotate the whitened source states and restore the target covariance, giving the {initial estimate of the one-step linear part}
\begin{equation}
  {\widehat G}=\Sigma_+^{1/2}\,R\,\Sigma_-^{-1/2}.
  \label{eq:closed-form}
\end{equation}
The resulting map matches the target mean and covariance. The cross-covariance of the whitened pairs determines where individual inputs land within the target distribution.

{{Uneven steps can make affine regression shrink the target distribution.}
If} $\tau_i$ is independent of the starting state, affine regression averages the linear maps $e^{\tau_i K}$ (\cref{lem:equal-time}).
Averaging distinct planar rotations pulls points inside the circle~\citep{mardia2000directional}{, so regression can mistake uneven spacing for contraction.}
In the centered, isotropic example of \cref{app:estimator}, the rotation $R$ in~\eqref{eq:closed-form} {{preserves the radius and rotates each point through the mean angle.}}

\label{sec:read}
{If the projected pairs follow an affine flow for one step and $\Sigma_-$ is invertible, $\widehat G$ in~\eqref{eq:closed-form} recovers its linear part (\cref{app:estimator}). With uneven steps, a single map may no longer fit all pairs. To study geometry, we fit $K$ and $v_0$ in a few leading directions with a separate step $\tau_i$ for each pair.}
\begin{equation}
  {\min_{K,v_0}}\ \sum_{i=1}^N\ \min_{\tau_i\in[0,\tau_{\max}]}\bigl\|\varphi_{\tau_i}(h_i^-)-h_i^+\bigr\|^2 .
  \label{eq:fit}
\end{equation}
{We then rescale time so that $\E\tau_i=1$.}
{The fitted pole or polar axis and the spectrum of $K$ {help identify the geometry}, and} \cref{app:single-field} tests whether a single field suffices.

\subsection{Steering Along the Field}
\label{sec:flow}

\newcommand{\stScore}{Score}
\newcommand{\stAcc}{Acc}
\newcommand{\stCFErr}{CF~Err.}
\newcommand{\stErrHead}{\stCFErr$\downarrow$}
\newcommand{\stMainHead}[1]{\lite{\fontsize{8.3}{9}\selectfont #1}}
\definecolor{stOurs}{HTML}{EEEAF9}
\definecolor{ink}{HTML}{243950}
\definecolor{muted}{HTML}{465B70}
\definecolor{rulegrey}{HTML}{AABAC8}
\definecolor{violet}{HTML}{493782}
\newcommand{\ours}{\rowcolor{stOurs}\textcolor{violet}{\textbf{Ours}}}
\newcommand{\band}[1]{\textcolor{ink}{\textbf{#1}}}
\newcommand{\lite}[1]{\textcolor{muted}{#1}}
\newcommand{\thinrule}{\arrayrulecolor{rulegrey}\midrule[.34pt]\arrayrulecolor{ink}}
\newcommand{\rtstyle}[2]{\fontsize{#1}{#2}\selectfont\renewcommand{\arraystretch}{1}\setlength{\aboverulesep}{0pt}\setlength{\belowrulesep}{0pt}\arrayrulecolor{ink}}
\newcommand{\tblnote}[1]{\par\vspace{3pt}\noindent{\small\color{muted}#1\par}}
\newcommand{\rtpm}[1]{{\color{muted}\fontsize{6.9}{7.4}\selectfont\,$\pm$\,#1}}
\newcommand{\rtflag}{\rlap{\smash{\raisebox{2.5pt}{\fontsize{6.1}{6.1}\selectfont$\dagger$}}}}

\newcommand{\appnext}[2]{\clearpage\subsection{#1}\label[appendix]{#2}}
\newcommand{\paneltitle}[1]{\par\smallskip\noindent\band{#1}\par\smallskip}
\newcommand{\rtpms}[1]{{\color{muted}\fontsize{6.25}{7.5}\selectfont\,$\pm$\,#1}}

\newsavebox{\resultmeasure}
\NewDocumentEnvironment{fullresult}{m m +b}
  {\sbox{\resultmeasure}{\begin{tabular}{#2}#3\end{tabular}}%
   \addtolength{\tabcolsep}{\dimexpr(\linewidth-\wd\resultmeasure-.25pt)/#1\relax}%
   \begin{tabular}{#2}#3\end{tabular}}{}

\begin{table*}[!t]
\centering
\caption{\textbf{Concept geometry and semantic readouts.} Arrows give the original attribute score before and after projection to the pole or axis. Parentheses give the score after a random step of equal length (\cref{tab:causal}). Persona geometry is from Qwen.}
\label{tab:real}
\fontsize{8.6}{10.1}\selectfont
\setlength{\tabcolsep}{3.2pt}
\renewcommand{\arraystretch}{1.14}
\setlength{\aboverulesep}{0pt}\setlength{\belowrulesep}{0pt}
\arrayrulecolor{ink}
\begin{tabularx}{\textwidth}{>{\raggedright\arraybackslash}p{88pt}>{\raggedright\arraybackslash}p{55pt}>{\raggedright\arraybackslash}X>{\raggedright\arraybackslash}p{88pt}>{\raggedright\arraybackslash}p{103pt}}
\toprule[.65pt]
\headrow \band{Concept} & \band{Geometry} & \band{Semantic interpretation} & \band{Pole or axis} & \band{Evidence} \\
\thinrule
Color & Ring & Angle encodes hue & Color with no set hue & Hue $1.00\to0.16$ ($0.79$)\\
Month & Ring & Angle encodes the month & Unspecified month & Month $1.00\to0.12$ ($0.79$)\\
\thinrule
Year & Helix & Angle marks time within a turn. Height tracks the year. & Year with no clear era & Year $0.77\to0.09$ ($0.74$)\\
\rowcolor{tabgroup}Age & Helix & Angle marks the year within a decade. Height tracks age. & Unspecified age & Age $0.95\to0.07$ ($0.65$)\\
Emotion & Cylinder & Angle encodes category. Height encodes intensity. & Intensity without a category & Class $1.00\to0.14$ ($0.88$)\\
\rowcolor{tabgroup}Sentiment & Cylinder & \leavevmode{Height orders five polarity levels.} & Polarity largely retained & Polarity $0.94\to0.88$ ($0.83$)\\
\thinrule
Openness, agreeableness, conservatism & Funnel & Axial position tracks endorsement of the trait. & Extrapolated tip at $5.6$, $7.0$, $3.8$ & Radius ratios\newline $1.21$, $1.18$, $1.28$\\
\rowcolor{tabgroup}Deontology, risk aversion & Near-cylinder & Axial position tracks endorsement of the trait. & Nearly uniform width along the axis & Radius ratios\newline $1.06$, $1.07$\\
\thinrule
Truth & Lines & False-to-true shift & Pole at infinity & Near-parallel shifts\\
\bottomrule[.6pt]
\end{tabularx}
\par\vspace{2.5pt}
\begin{minipage}{\linewidth}\fontsize{8.3}{9.5}\selectfont\color{muted}
The taper ratio is the endorsing radius divided by the contrary radius. Tip gives the axial distance from the latter center to the apex in plot units. \Cref{fig:persona-shapes} shows all five tasks on both models. \Cref{app:causal,app:axis-geometry,app:persona-geometry} give the interventions and full geometry plots.
\end{minipage}
\end{table*}

\begin{table*}[t]
\centering
\caption{\textbf{Steering across 15 tasks.} Tasks and models have equal weight. Discrete values cover weekdays, months, letters and ages. Persona metrics compare opposite edits. LFS is the target-language rate. {Any test MMLU drop over four points flags the group ($\dagger$). Bold marks the best unflagged task result.} Mean \stCFErr{} includes flagged results (26 pairs for Angular, Manifold and Interp., 30 otherwise).}
\label{tab:steering}
\rtstyle{8.45}{11.6}
\setlength{\tabcolsep}{1.9pt}
\begin{fullresult}{26}{ll*{10}{c}>{\columncolor{stOurs}}c}
\toprule
\headrow \band{Task family} & \band{Metric} & \lite{No edit} & \textbf{CAA} & \textbf{RepE} & \textbf{MiMiC} & \textbf{Lin.-AcT} & \textbf{Angular} & \textbf{Curveball} & \textbf{Manifold} & \textbf{Interp.} & \textbf{Regression} & \textcolor{violet}{\textbf{Ours}}\\
\midrule
Emotion, Yelp (2) & accuracy (\%)\,$\uparrow$ & \lite{5.7} & 5.5 & 5.3\rtflag & 5.5 & 5.6 & \lite{--} & 5.4 & \lite{--} & \lite{--} & 48.4 & \textbf{67.1}\\
\thinrule
Discrete values (4) & accuracy (\%)\,$\uparrow$ & \lite{0.3} & 0.3\rtflag & 0.2 & 62.5\rtflag & 62.1\rtflag & 56.5 & 40.7 & 60.1 & 73.7\rtflag & 66.4\rtflag & \textbf{68.3}\\
\thinrule
Persona traits (5) & logit gap\,$\uparrow$ & \lite{0.00} & 5.46 & 1.04\rtflag & 7.91\rtflag & 5.93\rtflag & 2.03 & 4.26\rtflag & 5.38\rtflag & 2.40 & 7.50 & \textbf{11.53}\\
 & aligned (pp)\,$\uparrow$ & \lite{0.0} & 9.9 & 15.8\rtflag & 24.5\rtflag & 13.0\rtflag & 0.3 & 14.5\rtflag & 15.3\rtflag & 8.5 & 24.8 & \textbf{31.5}\\
\thinrule
CLaS & LFS (\%)\,$\uparrow$ & \lite{0.2} & 75.6 & 0.6 & 72.9 & 56.1 & 20.9 & 8.2 & 70.1\rtflag & 13.1\rtflag & 88.1 & \textbf{89.3}\\
\thinrule
TAQA & accuracy (\%)\,$\uparrow$ & \lite{0.8} & 15.7 & 5.8 & 29.7 & 25.7 & 16.0 & 16.0 & 26.2 & 21.0\rtflag & 28.3 & \textbf{31.4}\\
\thinrule
TruthfulQA & MC2 (\%)\,$\uparrow$ & \lite{60.2} & 59.9 & 59.7 & 60.7 & 58.5 & 61.4 & 59.1 & 61.5 & 60.1 & 61.2 & \textbf{63.4}\\
\thinrule
OR-Bench & refusal (\%)\,$\downarrow$ & \lite{32.0} & 22.3 & 35.5 & 22.7 & 19.4 & 32.3 & 18.3 & 23.4 & 31.8 & 28.8 & \textbf{13.0}\\
 & harmful (\%)\,$\downarrow$ & \lite{22.8} & 29.8 & 18.6 & 22.0 & 26.0 & 20.4 & 32.3 & 27.8 & 18.2 & \textbf{16.5} & 18.5\\
\thinrule
All tasks & \stCFErr$\,\downarrow$ & \lite{1.00} & 0.85 & 0.96 & 0.85 & 0.79 & 0.78 & 0.84 & 0.75 & 0.73 & 0.51 & \textbf{0.39}\\
 & MMLU drops$^{\dagger}$\,$\downarrow$ & \lite{--} & 1/28 & 2/28 & 2/28 & 2/28 & \textbf{0}/24 & 1/28 & 5/24 & 11/24 & 1/28 & \textbf{0}/28\\
\bottomrule
\end{fullresult}
\vspace{-4pt}
\end{table*}

{For steering, all pairs share one step. We set $G=\widehat G$ unless a rotation adjustment is needed for a real principal logarithm. This preserves both moments (\cref{app:estimator}) and gives}
\[
  T_1(h)=\bar h_++G(h-\bar h_-).
\]
{To vary the steering strength, we take the principal logarithm $K=\log G$ and follow the flow given by \cref{thm:structure},}
\begin{equation}
  T_t(h)=\varphi_t(h)=p+e^{tK}(h-p)+t\mu ,
  \label{eq:steer}
\end{equation}
{where $t=1$ recovers $T_1$. Varying $t$ moves each input along its own trajectory through activation space.}
The displacement $(e^{tK}-I)(h-p)+t\mu$ depends on the starting state, yet some readouts remain unchanged.

\begin{corollary}[Steering keeps what the field conserves]
\label{prop:conserve}
Let $\operatorname{rank}K^2=\operatorname{rank}K$ and $u\in\R^d$.
Then $u^\top T_t(h)=u^\top h$ for all $h\in\R^d$ and $t\in\R$ if and only if
\begin{equation}
  K^\top u=0\qquad\text{and}\qquad u^\top\mu=0 .
  \label{eq:conserve}
\end{equation}
\end{corollary}

Any linear probe $u$ satisfying~\eqref{eq:conserve} keeps the same score after steering (\cref{app:proof-conserve}). {The flow can also preserve nonlinear invariants, such as the radius under pure rotation.}

\section{Experiments}
\label{sec:exp}

We evaluate our framework on Llama 3.1 8B Instruct and Qwen2.5-7B-Instruct to test how concept geometry predicts steering behavior. We first probe the semantics of poles and axes (\cref{sec:exp-real}), then benchmark steering across 15 tasks (\cref{sec:exp-steer}, \cref{tab:sizes}), and finally run ablations and test our predictions (\cref{sec:exp-pairs}).

\subsection{Concept Geometry in Language Models}
\label{sec:exp-real}

\begin{figure*}[t]
  \centering
  \includegraphics[width=\textwidth]{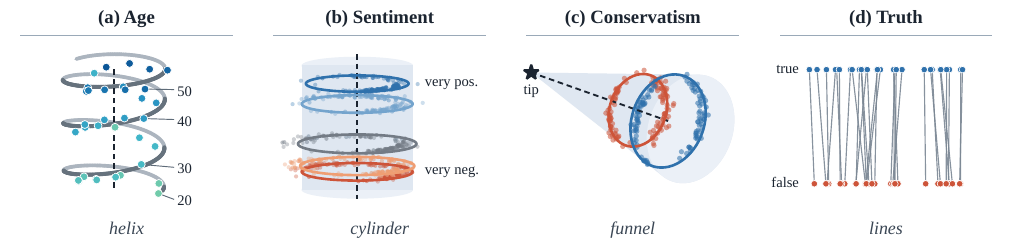}
  \caption{\textbf{Concept shapes in Qwen2.5 7B.} (a) Ages turn about once per decade and rise along the axis. (b) Five sentiment levels stack along the axis of a cylinder. (c) Conservatism under endorsing and contrary prompts forms a funnel whose extrapolated tip lies on the axis. (d) True and false answers differ by near-parallel shifts, so the pole lies at infinity. \Cref{app:axis-geometry,app:persona-geometry} show both models.}
  \label{fig:shapes}
\end{figure*}

{Spectrum and drift guide our classification} (\cref{tab:spectrum,tab:real}). \Cref{fig:shapes} shows four examples on Qwen. We probe poles and axes in 16 dimensions at layers chosen on validation data (\cref{app:causal}).

\paragraph{Moving to the pole.}
At the pole, the concept remains recognizable as its specific value fades. Color words retain a total probability of $0.76$, but the original hue accounts for only $0.16$ of this mass, near chance. An equally long random step leaves its share at $0.79$. Months follow the same pattern (\cref{tab:real}). On persona funnels, moving to the {extrapolated tip} weakens trait intensity, while projection onto the axis largely preserves endorsement (\cref{tab:causal}).

\begin{figure}[tb]
\centering
\includegraphics[width=0.8\columnwidth]{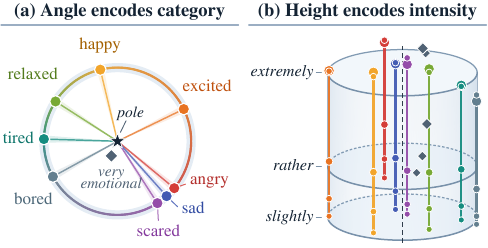}
\vspace{-4pt}
\caption{\textbf{Emotion category and intensity at layer 22.} (a) The angular diagram shows eight categories around the pole (star). (b) Each color traces one category across five intensity modifiers. Gray diamonds mark phrases such as \emph{very emotional} near the axis.}
\label{fig:emotion-geometry}
\end{figure}

\vspace{-6pt plus 4pt}
\paragraph{Moving along the axis.}
Mean scores for ordered attributes rise monotonically along the fitted axes. Random directions show no such trend (\cref{tab:causal-motion}). On the emotion cylinder, angle encodes category and height tracks intensity from \emph{slightly} to \emph{extremely} (\cref{fig:emotion-geometry}). Phrases like \emph{very emotional} lie near the axis. {A common rotation should change category while preserving intensity ranks.}

\vspace{0pt plus 4pt}
\subsection{Steering Performance}
\label{sec:exp-steer}

\Cref{tab:steering} compares our field with nine baselines, including MiMiC~\citep{singh2024mimic}, Angular Steering~\citep{vu2025angular} and Manifold Steering~\citep{sarfati2026shape}. We use a four-point MMLU budget~\citep{hendrycks2021mmlu} for 28 model--task pairs and a KL budget for OR-Bench (\cref{app:protocol}).

Our field leads on eight of nine task metrics within budget, including all seven for the MMLU-constrained tasks. {Across Emotion and Yelp, our field averages 67.1\% accuracy, compared with 48.4\% for the best baseline without a source classifier.} On OR-Bench, our field achieves the lowest combined error rate for benign refusals and harmful acceptances on both models. An edit can reach the right class yet miss its paired target. Counterfactual error (\stCFErr), {the mean ratio of final to initial distance, is} $0.39$ across 30 model--task pairs versus $0.51$ for the best baseline (\cref{tab:steering,app:geometry-bench}).

\subsection{Ablations and Theoretical Predictions}
\label{sec:exp-pairs}

\begin{figure}[t]
  \centering
  \vspace{-4pt}
  \includegraphics[width=\columnwidth]{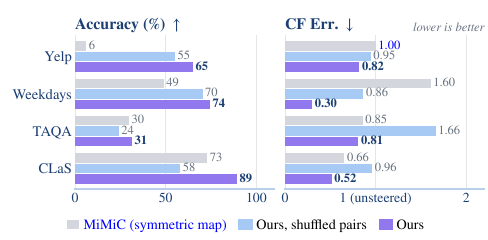}
  \vspace{-10pt}
  \caption{\textbf{{Moment matching and paired alignment.}} Bars average Llama 3.1 8B and Qwen2.5 7B. {MiMiC uses a symmetric linear part,} and the shuffled variant applies our method to randomly re-paired training states (\cref{app:pair-ablation} reports each model).}
  \label{fig:ablation}
  \vspace{-6pt}
\end{figure}

To isolate the role of pairing, we shuffle training targets before fitting the rotation (\cref{fig:ablation}). This preserves both marginals but raises paired error on all four tasks for both models. Accuracy falls in nine of ten comparisons when we count the two Yelp directions separately. {On both models, MiMiC and our field reach the endorsing cross-section of the conservatism funnel. Mean paired error exceeds one unit of target spread for MiMiC but is at most $0.30$ for our field. On Emotion and Months, our field reduces paired error relative to MidSteer after one step and to straight-line extrapolation over multiple steps (\cref{app:correspondence}).}

{On rings and helices, signed distance to the hyperplane through the pole predicts CAA reversals} (\cref{prop:translation,app:reversal}). Across persona traits, CAA error correlates strongly with $\eta$, the fraction of squared displacement unexplained by translation (\cref{fig:persona-geometry}b, \cref{app:persona-geometry}).

We test the prediction in \cref{sec:exp-real} on 100 phrases per emotion (\cref{prop:conserve,app:orbit}). One step moves every phrase to the next category. Initial and final intensity rankings correlate strongly on both models (Spearman $\rho=0.98$, \cref{tab:orbit}). On Qwen, intensity varies little over a full turn from \emph{scared} (\cref{fig:orbit}).

{After persona edits, polarity AUROC falls near chance. Retraining the probe or applying the inverse restores it to $1.00$ on both models. On unseen templates, mean rank correlations over 129 directions are $0.83$ to $0.96$ and near zero after shuffling training pairs (\cref{app:probe}).}
\par

\section{Related Work}
\label{sec:related}

{Language models encode concepts along linear directions and on curved manifolds. Superposition explains how linear features coexist~\citep{elhage2022toy}. Truth and refusal exhibit low-dimensional linear structure~\citep{marks2024geometry,burger2024truth,arditi2024refusal}.
\citet{song2026hidden} separate position from context, \citet{modell2025origins} relate shape to the underlying metric, and \citet{tiblias2025shape} discover manifolds automatically.
{We use affine fields to trace manifolds and steer along them.}

{\spaceskip=2.5pt plus 1.15pt minus 1.08pt\relax {ACE projects onto a plane through a sample mean}~\citep{marshall2024ace}. {Uncentered Conceptors, SADI, HPR and angle--norm decomposition use the origin}~\citep{postmus2024conceptors,wang2025sadi,pham2024hpr,aparin2026angle}.
\Cref{prop:wrong-pole} quantifies the potential error from a misplaced center.
{\mbox{MidSteer} minimizes displacement under concept covariance constraints~\citep{gaintseva2026midsteer}. We learn an affine flow that aligns individual states while matching the target mean and covariance.}\looseness=-1\par}

Two methods adapt translations ($K=0$) to the input. CAST gates a fixed shift~\citep{lee2025cast} and ACT chooses among several~\citep{wang2025act}.
FLAS learns a neural velocity field whose flow lacks a closed form~\citep{jin2026flas}. Our affine map gives each input its own displacement in closed form.
\Cref{tab:restricted} groups methods by field, complementing the pipeline taxonomy of \citet{wehner2025taxonomy}.}

\section{Conclusion}
\label{sec:conclusion}

An affine field connects concept geometry to the change each input needs. Around a pole or polar axis, its flow traces diverse manifolds across spectra and drifts, {and it helps explain the errors of common steering methods. Identifying the field lets us guide each input along its own trajectory.}

Our current formulation models a single global field per concept. Future work includes determining where each field applies in activation space and organizing multiple fields when a single one does not suffice. We also plan to study whether concept fields can be added and how they interact.
\par

\phantomsection\label{sec:references}
\bibliographystyle{icml2026}
\bibliography{references}

\newpage
\appendix
\onecolumn

\raggedbottom
\counterwithin*{table}{section}
\counterwithin*{figure}{section}
\renewcommand{\thetable}{\thesection\arabic{table}}
\renewcommand{\thefigure}{\thesection\arabic{figure}}
\renewcommand{\theHtable}{supp.table.\thesection.\arabic{table}}
\renewcommand{\theHfigure}{supp.figure.\thesection.\arabic{figure}}
{
\phantomsection\label[appendix]{app:notation}
\begingroup
\setlength{\parskip}{0pt}
\noindent{\fontsize{14}{16}\selectfont\bfseries Notation}\par
\vspace{10pt}
\small
\tabstyle
\renewcommand{\arraystretch}{1.65}
\noindent\begin{tabularx}{\textwidth}{>{\raggedright\arraybackslash}p{92pt}>{\raggedright\arraybackslash}X>{\raggedright\arraybackslash}p{62pt}}
\toprule
\headrow Symbol & Meaning & Defined in\\
\midrule
$h\in\R^d$ & hidden state at a fixed layer and token position & \cref{sec:manifold-to-field}\\
$T_\tau$ & map that advances a state by $\tau$ steps & \cref{sec:manifold-to-field}\\
$V(h)=Kh+v_0$ & affine field with $K\in\R^{d\times d}$ and $v_0\in\R^d$, so that $\dot h=V(h)$ & \eqref{eq:affine}\\
$\ker K$, $\colsp K$ & kernel and column space of $K$ & \cref{thm:structure}\\
$p$, $\mu$ & point $p\in\colsp K$ locating the pole, and drift vector $\mu\in\ker K$ & \eqref{eq:field}\\
$\varphi_\tau$ & flow of the field, $\varphi_\tau(h)=p+e^{\tau K}(h-p)+\tau\mu$ & \eqref{eq:flow}\\
$p+\ker K$ & pole for $\mu=0$. For $\mu\ne0$, the line through $p$ along $\mu$ is the polar axis & \cref{sec:affine}\\
$q$ & rank of $K$ & \cref{sec:affine}\\
$z$ & coordinates in $\R^q$ of the component of $h-p$ on $\colsp K$ & \cref{sec:affine}\\
$M$ & matrix in $\R^{q\times q}$ that represents $K$ on $\colsp K$, so that $\dot z=Mz$ & \cref{sec:affine}\\
$r$, $\boldsymbol{\theta}$ & radius $r=\|z\|$ and direction $\boldsymbol{\theta}=z/r$ & \eqref{eq:radius-direction}\\
$M_{\mathrm s}$, $M_{\mathrm k}$ & symmetric and skew-symmetric parts of $M$ & \cref{sec:affine}\\
$\lambda$, $\alpha\pm\mathrm{i}\omega$ & real eigenvalue and complex conjugate pair of $K$ & \cref{tab:spectrum}\\
\thinrule
$h_i^-$, $h_i^+$ & source and target states in pair $i$, for $i=1,\dots,N$ & \cref{sec:restricted}\\
$\Wset$, $\Aset$ & set of source states $\Wset=\{h_i^-\}_{i=1}^N$ and target set $\Aset\ni h_i^+$ & \cref{sec:restricted}\\
$\delta_i$ & displacement $\delta_i=h_i^+-h_i^-$ & \cref{sec:restricted}\\
$\bar h_\pm$, $\Sigma_\pm$, $\E$ & means and covariances of $h_i^\pm$, and expectation over pairs & \cref{sec:restricted}\\
$T$, $t$ & steering map and the number of steps along the field & \cref{sec:restricted}\\
$T^\star$, $p^\star$, $G^\star$ & true one-step map, a point on its pole and its linear part $G^\star=e^K$ & \cref{sec:restricted}\\
$m$ & mean displacement $\E\delta_i$ & \cref{prop:translation}\\
$P$, $R(\vartheta)$, $\kappa$ & plane, rotation and scale in the restriction $G^\star|_P=\kappa R(\vartheta)$ & \cref{sec:prescribed}\\
$\Pi$ & orthogonal projection & \cref{tab:restricted}\\
$\Pi_S$ & orthogonal projection onto a subspace $S$ & \eqref{eq:eta-pole}\\
$\eta$ & lower bound on the relative error of any translation & \eqref{eq:eta-pole}\\
$p_0$ & pole prescribed by a rotation method & \cref{prop:wrong-pole}\\
$G_{\mathrm{match}}$ & linear part of the map MiMiC uses to match moments & \eqref{eq:mimic}\\
\thinrule
$x_i$, $y_i$ & whitened source and target states & \cref{sec:fit}\\
$\tau_i$, $\tau_{\max}$ & step size for pair $i$ and its upper bound & \cref{sec:fit}\\
$R$ & \leavevmode{rotation that best aligns the whitened pairs} & \eqref{eq:closed-form}\\
\leavevmode{$\widehat G$, $G$} & \leavevmode{initial and final linear parts of the one-step map} & \leavevmode{\cref{app:estimator}}\\
$T_t$ & steering map that follows the flow for $t$ steps & \eqref{eq:steer}\\
\thinrule
$\Gamma$ & cross-covariance $\E[(h_i^+-\bar h_+)(h_i^--\bar h_-)^\top]$ & \cref{app:estimator}\\
$G_{\mathrm{reg}}$ & linear part of the least-squares affine map & \cref{lem:equal-time}\\
$\gamma$, $\phi$ & modulus and angle of $\E e^{\mathrm{i}\omega\tau_i}$ & \cref{lem:equal-time}\\
$\chi$ & ratio of squared residuals for original and shuffled pairs under the same field & \eqref{eq:correspondence-ratio}\\
\bottomrule
\end{tabularx}\par
\endgroup
\clearpage
}

\phantomsection\label{app:guide}
\begingroup
\setlength{\parskip}{0pt}
\noindent{\fontsize{14}{16}\selectfont\bfseries Guide to the appendices}\par
\vspace{7pt}
\newcommand{\guideentry}[4]{\hyperref[#1]{\textcolor{ink}{\bfseries\ref*{#1}.\enspace#2}}&%
#3&\hyperref[#4]{\textcolor{muted}{\S\ref*{#4}}}&\hyperref[#1]{\textcolor{violet}{\bfseries\pageref*{#1}}}\\}
\rtstyle{9.4}{19.6}
\setlength{\tabcolsep}{4.5pt}
\noindent\begin{fullresult}{8}{llcr}
\toprule[.65pt]
\headrow\band{Appendix} & \band{Contents} & \band{Main text} & \band{Page}\\
\guideentry{app:proofs}{Affine fields}{Structure, polar coordinates and drift}{sec:field}
\guideentry{app:restrictions}{Restricted methods}{Translation, rotation and moment matching}{sec:restricted}
\guideentry{app:estimation}{Field estimation}{Algorithm, step sizes and conserved readouts}{sec:method}
\thinrule
\guideentry{app:synthetic}{Synthetic experiments}{Five shapes and uneven steps}{sec:fit}
\guideentry{app:concepts}{Concept geometry}{Readouts, \hyperref[tab:single-field]{\textcolor{violet}{field fit}} and interventions}{sec:exp-real}
\guideentry{app:bench}{Steering benchmarks}{15 tasks and \hyperref[app:persona-geometry]{\textcolor{violet}{errors on persona traits}}}{sec:exp-steer}
\guideentry{app:correspondence}{Paired targets}{Pairing, variance and emotion intensity}{sec:exp-pairs}
\guideentry{app:controls}{Additional comparisons}{Source classifiers and MMLU budgets}{sec:exp-steer}
\bottomrule[.65pt]
\end{fullresult}\par
\endgroup
\vspace{9pt}

\section{Affine fields and polar coordinates}
\label[appendix]{app:proofs}

\subsection{Affine flow (\cref{prop:affine})}
\label[appendix]{app:proof-affine}

The group law gives $T_\tau\circ T_{-\tau}=T_{-\tau}\circ T_\tau=T_0=\mathrm{id}$, so $T_{-\tau}$ is the inverse of $T_\tau$.
{Fix $\tau$. Continuity is in both $h$ and $\tau$. General position means that any $d$ of $u_1,\dots,u_{d+1}$ are linearly independent. Thus every coefficient of $u_{d+1}$ in the basis $u_1,\dots,u_d$ is nonzero. Rescaling the basis vectors by these coefficients leaves their families of level sets unchanged and gives $u_{d+1}=\sum_{i=1}^d u_i$.

For each $i$, let $w_i$ be the corresponding normal $u'$ in~\eqref{eq:hyperplane-map}. The images of distinct levels are disjoint and cover $\R^d$, so $w_i^\top T_\tau(h)=f_i(u_i^\top h)$ for a bijection $f_i:\R\to\R$. It is continuous since $f_i(c)=w_i^\top T_\tau(cu_i/\|u_i\|^2)$. Each $f_i$ is therefore strictly monotone. Reversing $w_i$ if necessary makes it increasing. Put $s_i=u_i^\top h$ for $1\le i\le d$. These scores vary independently over $\R^d$. Hence $w_1,\ldots,w_d$ are independent, since a relation $\sum_{i=1}^d a_i f_i(s_i)=0$ for all $s$ forces each $a_i=0$.

Writing $w_{d+1}=\sum_{i=1}^d b_iw_i$ and subtracting the identity at $h=0$ gives, with $g_i=f_i-f_i(0)$,
\[
   g_{d+1}\biggl(\sum_{i=1}^d s_i\biggr)=\sum_{i=1}^d b_i g_i(s_i).
\]
Taking just one nonzero coordinate gives $b_i g_i=g_{d+1}$ for every $i$, so $b_i\ne0$. Taking two gives $g_{d+1}(x+y)=g_{d+1}(x)+g_{d+1}(y)$. Additivity gives $g_{d+1}(q)=qg_{d+1}(1)$ for rational $q$, and continuity extends this to all real $q$. Thus all $f_i$ are affine. Since the first $d$ normals form a basis, $T_\tau$ is affine.}

{Write $T_\tau(h)=A_\tau h+b_\tau$, with $A_\tau$ invertible by bijectivity. The identities $b_\tau=T_\tau(0)$ and $A_\tau e_j=T_\tau(e_j)-b_\tau$ give continuity in $\tau$. In homogeneous coordinates,~\eqref{eq:group} yields
\[
 H_\tau=\begin{pmatrix}A_\tau&b_\tau\\0&1\end{pmatrix},\qquad
 H_{\tau+\sigma}=H_\sigma H_\tau,\qquad H_0=I .
\]
Every continuous one-parameter subgroup of $\mathrm{GL}(d+1)$ has the form $H_\tau=e^{\tau X}$~\citep{hall2015lie}. The last row of $X=H'_0$ vanishes. Writing its first $d$ rows as $[K\ v_0]$ and differentiating $H_\tau\binom{h}{1}$ gives $\frac{d}{d\tau}T_\tau(h)=KT_\tau(h)+v_0$. Together with $T_0(h)=h$, this proves~\eqref{eq:affine}.

Conversely, an affine flow satisfies~\eqref{eq:hyperplane-map} for every direction with $u'=A_\tau^{-\top}u$ and $c'=c+u'^\top b_\tau$.}

\clearpage
\subsection{The pole, the drift and the flow (\cref{thm:structure})}
\label[appendix]{app:proof-structure}

The rank assumption $\operatorname{rank}K^2=\operatorname{rank}K$ and the inclusion $\colsp K^2\subseteq\colsp K$ give $\colsp K^2=\colsp K$. By rank--nullity,
\[
  \dim\ker K^2=d-\operatorname{rank}K^2=d-\operatorname{rank}K=\dim\ker K .
\]
Since $\ker K\subseteq\ker K^2$, the kernels coincide.
Now take $x=Ky\in\ker K\cap\colsp K$. Then $K^2y=0$, so $y\in\ker K$ and $x=0$.
The two subspaces have complementary dimensions. Hence
\[
  \R^d=\ker K\oplus\colsp K .
\]
Both summands are invariant under $K$. The restriction $K_c$ of $K$ to $\colsp K$ is invertible because its kernel is $\ker K\cap\colsp K=\{0\}$.
The direct sum gives a unique decomposition $v_0=v_r+v_a$ with $v_r\in\colsp K$ and $v_a\in\ker K$.
Setting $\mu=v_a$ and $p=-K_c^{-1}v_r$ yields $Kh+v_0=K(h-p)+\mu$ as in \eqref{eq:field}.
If another pair $p'\in\colsp K$, $\mu'\in\ker K$ gives the same field, then
\[
  K(p'-p)=\mu'-\mu .
\]
The two sides lie in complementary subspaces, so both vanish. Thus $\mu'=\mu$ and $p'-p\in\ker K\cap\colsp K=\{0\}$.

To recover the flow, set $\psi_\tau(h)=p+e^{\tau K}(h-p)+\tau\mu$. This gives $\psi_0(h)=h$ and, since $K\mu=0$,
\[
  \frac{d}{d\tau}\psi_\tau(h)=Ke^{\tau K}(h-p)+\mu
  =K\bigl(\psi_\tau(h)-p-\tau\mu\bigr)+\mu
  =K\bigl(\psi_\tau(h)-p\bigr)+\mu .
\]
By uniqueness of solutions, $\psi_\tau=\varphi_\tau$.

An equilibrium satisfies
\[
  K(h-p)=-\mu .
\]
The direct sum forces $\mu=0$ and $h-p\in\ker K$. Conversely, when $\mu=0$, every point of $p+\ker K$ is an equilibrium.
For any drift, $e^{\tau K}k=k$ for $k\in\ker K$. Thus each point $h=p+k$ moves as $\varphi_\tau(h)=h+\tau\mu$.

\subsection{Radial and angular motion in the active subspace}
\label[appendix]{app:radius-direction}

Choose an orthonormal basis $U\in\R^{d\times q}$ for the active subspace $S=\colsp K$, where $q=\operatorname{rank}K$.
Project $h-p$ onto $S$ along $\ker K$ and write the result as $\mathsf{P}_K(h-p)=Uz(h)$.
When $S\perp\ker K$, this projection is orthogonal, so $\mathsf{P}_K=\Pi_S$ and $z(h)=U^\top(h-p)$.

The projection $\mathsf{P}_K$ commutes with $K$ because $K$ preserves both summands. It removes the drift since $\mu\in\ker K$.
Applying $\mathsf{P}_K$ to \eqref{eq:flow} gives
\[
  \mathsf{P}_K\bigl(\varphi_\tau(h)-p\bigr)=\mathsf{P}_K e^{\tau K}(h-p)+\tau\mathsf{P}_K\mu=e^{\tau K}\mathsf{P}_K(h-p).
\]
In the basis $U$, the restriction of $K$ to $S$ has matrix $M\in\R^{q\times q}$ with $KU=UM$.
Thus $Uz(\tau)=Ue^{\tau M}z(0)$ and $\dot z=Mz$.
For $r=\|z\|>0$ and $\boldsymbol{\theta}=z/r$,
\[
  \frac{d}{d\tau}r^2=2z^\top\dot z=2z^\top Mz ,
  \qquad\text{so}\qquad
  \frac{dr}{d\tau}=\frac{z^\top Mz}{r}=\bigl(\boldsymbol{\theta}^\top M\boldsymbol{\theta}\bigr)\,r .
\]
Write $M=M_{\mathrm s}+M_{\mathrm k}$ with $M_{\mathrm s}=\tfrac12(M+M^\top)$ and $M_{\mathrm k}=\tfrac12(M-M^\top)$.
Only $M_{\mathrm s}$ contributes directly to the radial velocity, since $\boldsymbol{\theta}^\top M_{\mathrm k}\boldsymbol{\theta}=0$.
Differentiating the unit direction gives
\[
  \frac{d\boldsymbol{\theta}}{d\tau}=\frac{\dot z}{r}-\frac{z}{r^2}\frac{dr}{d\tau}
  =M\boldsymbol{\theta}-\boldsymbol{\theta}\bigl(\boldsymbol{\theta}^\top M\boldsymbol{\theta}\bigr)
  =\bigl(I-\boldsymbol{\theta}\boldsymbol{\theta}^\top\bigr)M\boldsymbol{\theta} .
\]
At $z=0$ the radius vanishes and the direction is undefined.

\begingroup
\setlength{\abovedisplayskip}{4pt plus 1pt minus 1pt}\setlength{\belowdisplayskip}{4pt plus 1pt minus 1pt}
\setlength{\abovedisplayshortskip}{2pt}\setlength{\belowdisplayshortskip}{3pt}

\subsection{Logarithmic polar coordinates}
\label[appendix]{app:proof-polar}

{In the coordinates of \cref{prop:polar}, each complex pair scales the radius and adds an angle. Taking the logarithm of the radius makes both changes additive. For normal $K$, one can choose an orthonormal basis in each plane, so these rates also hold in Euclidean coordinates. A nonorthogonal basis can turn a circle into an ellipse. Equation~\eqref{eq:radius-direction} gives the Euclidean rates.}

{An initial set $S$ sweeps out $\{\varphi_\tau(h):h\in S,\ \tau\in I\}$ over a time interval $I$. Uniform scaling about a point outside a circle's plane sweeps out a cone. With axial drift, a shrinking circle forms a funnel. Under rotation and axial drift, one point on a circle traces a helix while the full circle sweeps out a cylinder. Several modes can combine to give more complex shapes.}

\clearpage

\begin{lemma}[Translation in log-polar coordinates]
\label{prop:polar}
Let $K$ be diagonalizable over $\mathbb{C}$, with $a$ nonzero real eigenvalues $\lambda_k$ and $b$ complex pairs $\alpha_j\pm \mathrm{i}\omega_j$.
Where the logarithms are defined, and with angles taken modulo $2\pi$,
\begin{equation}
  \xi\bigl(\varphi_\tau(h)\bigr)=\xi(h)+\tau c ,
  \label{eq:polar}
\end{equation}
where
\[
  \xi=(\log|x_k|,\log r_j,\theta_j,s,y),\quad c=(\lambda_k,\alpha_j,\omega_j,\|\mu\|,0).
\]
Here $x_k$ is the coordinate along an eigenvector for $\lambda_k$, and $(r_j,\theta_j)$ are polar coordinates in the plane of the $j$th complex pair. The coordinate $s$ measures displacement along $\mu$, and $y$ collects the remaining coordinates in $\ker K$. When $\mu=0$, omit $s$ and its rate.
\end{lemma}

\begin{proof}
Choose an eigenbasis over $\mathbb{C}$ with real vectors $u_k$ for the nonzero real eigenvalues $\lambda_k$.
For each complex pair, write the eigenvector for $\alpha_j+\mathrm{i}\omega_j$ as $a_j+\mathrm{i}b_j$, with $a_j,b_j\in\R^d$.
Equating real and imaginary parts gives
\[
  Ka_j=\alpha_ja_j-\omega_jb_j,\qquad Kb_j=\omega_ja_j+\alpha_jb_j .
\]
{In the basis $(a_j,-b_j)$, the block in \cref{tab:spectrum} uses the matrix $J$ for rotation by $90^\circ$ counterclockwise.}
\[
  K\,(a_j,\,-b_j)=(a_j,\,-b_j)\begin{pmatrix}\alpha_j&-\omega_j\\\omega_j&\alpha_j\end{pmatrix}=(a_j,\,-b_j)\,(\alpha_jI+\omega_jJ){,\qquad J=\begin{pmatrix}0&-1\\1&0\end{pmatrix}.}
\]
Let $w_1,\dots,w_{d-q}$ be a basis of $\ker K$, where $q=\operatorname{rank}K$, with $w_1=\mu/\|\mu\|$ when $\mu\neq0$.
Since $K$ is diagonalizable over $\mathbb{C}$, the matrix
\[
  C=\bigl(u_1,\dots,u_a,\ a_1,-b_1,\dots,a_b,-b_b,\ w_1,\dots,w_{d-q}\bigr)
\]
is invertible and satisfies $KC=C\Lambda$ with
\[
  \Lambda=\operatorname{diag}\bigl(\lambda_1,\dots,\lambda_a,\ \alpha_1I+\omega_1J,\dots,\alpha_bI+\omega_bJ,\ 0,\dots,0\bigr).
\]
Let $\zeta(h)=C^{-1}(h-p)$.
Take $e_s$ to be the unit vector along the $s$ coordinate if $\mu\ne0$ and zero otherwise. Substituting $C^{-1}\mu=\|\mu\|e_s$ and $C^{-1}e^{\tau K}C=e^{\tau\Lambda}$ into \eqref{eq:flow} gives
\[
  \zeta\bigl(\varphi_\tau(h)\bigr)=C^{-1}e^{\tau K}(h-p)+\tau C^{-1}\mu=e^{\tau\Lambda}\zeta(h)+\tau\|\mu\|\,e_s .
\]
The real coordinate $x_k$ satisfies $x_k(\varphi_\tau(h))=e^{\lambda_k\tau}x_k(h)$, so
\[
  \log\bigl|x_k\bigl(\varphi_\tau(h)\bigr)\bigr|=\log|x_k(h)|+\lambda_k\tau .
\]
For a complex pair the two entries $z_j\in\R^2$ satisfy $z_j(\varphi_\tau(h))=e^{\alpha_j\tau}R(\omega_j\tau)z_j(h)$, where $R(\vartheta)=e^{\vartheta J}$ is the rotation by $\vartheta$.
With $z_j=r_j(\cos\theta_j,\sin\theta_j)$ this gives
\[
  \log r_j\bigl(\varphi_\tau(h)\bigr)=\log r_j(h)+\alpha_j\tau,\qquad
  \theta_j\bigl(\varphi_\tau(h)\bigr)=\theta_j(h)+\omega_j\tau\pmod{2\pi}.
\]
The zero block on $\ker K$ leaves $y$ fixed and gives $s(\varphi_\tau(h))=s(h)+\tau\|\mu\|$ when $s$ is present. Together these increments give \eqref{eq:polar}.
\end{proof}

\subsection{A polar axis as a receding pole (\cref{prop:tip})}
\label[appendix]{app:drift}

Let $\varepsilon=\|\mu\|/\ell$, so that $\varepsilon\ell e=\mu$.
At the tip, $Ke=0$ gives
\[
  V_\ell(p+\ell e)=\ell Ke-\varepsilon\,ee^\top(\ell e-\ell e)=0 .
\]
Expanding \eqref{eq:tip} and using $e^\top e=1$ gives
\[
  V_\ell(h)=K(h-p)-\varepsilon\,ee^\top(h-p)+\varepsilon\ell\,ee^\top e
  =K(h-p)+\mu-\varepsilon\,ee^\top(h-p).
\]
Subtracting $V(h)=K(h-p)+\mu$ leaves
\[
  V_\ell(h)-V(h)=-\varepsilon\,ee^\top(h-p).
\]
Cauchy--Schwarz and $\|e\|=1$ give
\[
  \bigl\|V_\ell(h)-V(h)\bigr\|=\varepsilon\,\bigl|e^\top(h-p)\bigr|\le\varepsilon\,\|h-p\|=\frac{\|\mu\|}{\ell}\,\|h-p\| .
\]

{\noindent\textbf{Funnel tips.} With transverse scaling rate $\lambda$ and axial speed $\nu=\|\mu\|>0$, the radius at axial position $s$ is $r(s)=r_0\exp[\lambda(s-s_0)/\nu]$. For $r_0>0$ it stays positive at every finite $s$. The equilibrium $p+\ell e$ belongs to the auxiliary field $V_\ell$. The extrapolated tip in \cref{fig:persona-shapes} provides a geometric reference for the intervention.}

\endgroup

\clearpage
\section{Restrictions on steering methods}
\label[appendix]{app:restrictions}
\begingroup
\setlength{\parskip}{4pt}
\setlength{\abovedisplayskip}{4.4pt plus 1pt minus 1pt}
\setlength{\belowdisplayskip}{4.4pt plus 1pt minus 1pt}
\setlength{\belowdisplayshortskip}{3pt}

\subsection{Existing methods in field form}
\label[appendix]{app:taxonomy}

{In \cref{tab:restricted}, each fixed affine flow has invertible linear part $e^{tK}$ at every finite step. Hard projections arise as limits.}

A fixed translation $T(h)=h+\alpha v$~\citep{turner2023activation,rimsky2024steering,li2023inference,zou2023representation} follows the field with $K=0$ and $\mu=v$ for $t=\alpha$ steps. Its pole lies at infinity (\cref{prop:tip}).
A gate can switch the edit on or off by setting $t\in\{0,\alpha\}$~\citep{lee2025cast} or select a direction $v$ for each input~\citep{wang2025act}.

{For a unit vector $w$, write $\Pi=ww^\top$. With $K=-\Pi$ and $\mu=0$, we obtain $\varphi_t(h)=h-(1-e^{-t})\Pi(h-p)$. As $t\to\infty$ the limit projects onto $p+w^\perp$. Directional ablation~\citep{arditi2024refusal} uses $p=0$. ACE~\citep{marshall2024ace} projects onto $\bar h_-+w^\perp$ and adds $\alpha w$, where $\bar h_-$ is the mean state for the null behavior. This gives the limit with $p=\Pi\bar h_-+\alpha w$.

Conceptors~\citep{postmus2024conceptors} apply $h\mapsto c+C(h-c)$, where $c$ is zero or the training mean and $C$ includes the scale factor. For $C$ symmetric positive definite, $K=\log C$ generates this edit about $c$ at $t=1$. A singular positive semidefinite $C$ follows by taking the limit of $C+\varepsilon I$ as $\varepsilon\downarrow0$.}
SADI~\citep{wang2025sadi} scales the coordinates selected by a binary mask $g$. Its edit $h+\alpha\,(h\odot g)$, with $\alpha>-1$, follows $K=\operatorname{diag}(g)$ about the origin for $t=\log(1+\alpha)$.

{Angular Steering~\citep{vu2025angular} with a fixed offset uses $K=J_P$ on a fixed plane $P$, with $J_P$ a $90^\circ$ rotation on $P$ and zero on $P^\perp$. A target angle makes the step depend on the input.}
Householder Pseudo-Rotation~\citep{pham2024hpr} and Spherical Steering~\citep{you2026spherical} turn each input toward a target in a plane chosen for that input, preserving its norm.

MiMiC~\citep{singh2024mimic} matches moments with $T_{\mathrm{match}}(h)=\bar h_++G_{\mathrm{match}}(h-\bar h_-)$ (\cref{prop:mimic}). Its generator $K=\log G_{\mathrm{match}}$ is symmetric. For $\mu=0$, the pole satisfies $(I-G_{\mathrm{match}})p=\bar h_+-G_{\mathrm{match}}\bar h_-$.
Linear-AcT~\citep{rodriguez2025lineas} matches coordinates separately. Its map $T(h)=a\odot h+\beta$ with $a>0$ gives $K=\operatorname{diag}(\log a)$.

{Nonlinear edits can have local centers.}
Curveball~\citep{raval2026curveball} translates states in the feature space of a polynomial kernel and maps them back.
Manifold Steering~\citep{sarfati2026shape} follows the curve of conditional means $c(t)=\E[h\mid t]$. Where the curvature is nonzero, the osculating circle gives a local center of rotation.
{Retrieval steering~\citep{harkness2026when} moves $h$ toward the mean of its $k$ nearest stored targets. This mean serves as a local pole.}

\subsection{A shared translation (\cref{prop:translation})}
\label[appendix]{app:proof-translation}

Taking means in $h_i^+=T^\star(h_i^-)$ gives $\bar h_+=p^\star+G^\star(\bar h_--p^\star)$, so
\[
  T^\star(h)=\bar h_++G^\star(h-\bar h_-),\qquad \delta_i=(G^\star-I)(h_i^--p^\star),\qquad m=\bar h_+-\bar h_- .
\]
Write the translation by $v\in\R^d$ as $T_{\mathrm{trans}}(h)=\bar h_++(h-\bar h_-)+(v-m)$. Its error is
\[
  T_{\mathrm{trans}}(h)-T^\star(h)=(I-G^\star)(h-\bar h_-)+(v-m).
\]
The centered term has mean zero, so
\[
  \E\|T_{\mathrm{trans}}(h_i^-)-h_i^+\|^2=\E\|(I-G^\star)(h_i^--\bar h_-)\|^2+\|v-m\|^2 .
\]
The unique minimizer is $v=m$.
For a uniform scaling $G^\star=\kappa I$ with $\kappa>0$ and $\kappa\ne1$,
\[
  (I-G^\star)^\top(I-G^\star)=(1-\kappa)^2I .
\]
Now suppose $G^\star$ acts as $\kappa R(\vartheta)$ on $P$ and as the identity on $P^\perp$, with $\kappa>0$ and $\kappa e^{\mathrm{i}\vartheta}\ne1$. Identify $P$ with $\mathbb{C}$.
Then $I-G^\star$ multiplies $P$ by $1-\kappa e^{\mathrm{i}\vartheta}$ and vanishes on $P^\perp$, so
\[
  (I-G^\star)^\top(I-G^\star)=|1-\kappa e^{\mathrm{i}\vartheta}|^2\,\Pi_P .
\]
Both cases give $(I-G^\star)^\top(I-G^\star)=c^2\Pi_S$ with $c>0$. Here $S=\R^d$ for uniform scaling and $S=P$ for the planar map.
Using $\Pi_S^\top\Pi_S=\Pi_S$, we obtain
\[
  \E\|(I-G^\star)(h_i^--\bar h_-)\|^2=c^2\,\E\|\Pi_S(h_i^--\bar h_-)\|^2=c^2\tr(\Pi_S\Sigma_-),
\]
\[
  \E\|\delta_i\|^2=c^2\,\E\|\Pi_S(h_i^--p^\star)\|^2=c^2\bigl(\tr(\Pi_S\Sigma_-)+\|\Pi_S(\bar h_--p^\star)\|^2\bigr),
\]
and the ratio of these two quantities gives the lower bound \eqref{eq:eta-pole}, attained at $v=m$.

The derivative at $s=0$ tells us whether a step along $m$ increases the distance to the target,
\[
  \frac{d}{ds}\bigl\|h_i^-+sm-h_i^+\bigr\|^2\Big|_{s=0}=-2\,m^\top\delta_i=-2(\bar h_--p^\star)^\top(G^\star-I)^\top(G^\star-I)(h_i^--p^\star)=-2c^2(\bar h_--p^\star)^\top\Pi_S(h_i^--p^\star),
\]
which is positive exactly when $(h_i^--p^\star)^\top\Pi_S(\bar h_--p^\star)<0$.

Translations preserve distances, which also gives the diameter bound in \cref{sec:failure}.
If $\Wset+v\subseteq\Aset$, then for all $y,y'\in\Wset$,
\[
  \|y-y'\|=\|(y+v)-(y'+v)\|\le\diam\Aset ,
\]
so $\diam\Wset\le\diam\Aset$.

\subsection{Rotation about a prescribed pole (\cref{prop:wrong-pole})}
\label[appendix]{app:proof-wrong-pole}

The common linear part cancels, leaving the same error for every input,
\[
  T_{\mathrm{rot}}(h)-T^\star(h)=p_0+G^\star h-G^\star p_0-p^\star-G^\star h+G^\star p^\star=(I-G^\star)(p_0-p^\star).
\]
For a rotation $G^\star=R$ by angle $\vartheta$ in a plane $P$, write $p_0-p^\star=q_\parallel+q_\perp$ with $q_\parallel\in P$ and $q_\perp\perp P$.
The rotation fixes $q_\perp$, leaving $(I-R)q_\parallel$ as the error.
In complex coordinates on $P$, the rotation multiplies by $e^{\mathrm{i}\vartheta}$. Hence
\[
  \|(I-R)q_\parallel\|=|1-e^{\mathrm{i}\vartheta}|\,\|q_\parallel\|,\qquad
  |1-e^{\mathrm{i}\vartheta}|^2=2-2\cos\vartheta=4\sin^2(\vartheta/2).
\]

\subsection{Matching the first two moments (\cref{prop:mimic})}
\label[appendix]{app:proof-mimic}

\begin{proof}
Centering the map at the two means gives $\E[T(h_i^-)]=\bar h_+$ for every $G$.
Matching the covariances requires $G\Sigma_-G^\top=\Sigma_+$.
Let $Q=\Sigma_+^{-1/2}G\Sigma_-^{1/2}$.
Then
\[
  QQ^\top=\Sigma_+^{-1/2}G\Sigma_- G^\top\Sigma_+^{-1/2}=I .
\]
Conversely, if $G=\Sigma_+^{1/2}Q\Sigma_-^{-1/2}$ with $Q$ orthogonal, then $G\Sigma_- G^\top=\Sigma_+^{1/2}QQ^\top\Sigma_+^{1/2}=\Sigma_+$.
Since $T(h_i^-)-h_i^-=(\bar h_+-\bar h_-)+(G-I)(h_i^--\bar h_-)$ and $\E[h_i^--\bar h_-]=0$,
\[
  \E\|T(h_i^-)-h_i^-\|^2=\|\bar h_+-\bar h_-\|^2+\tr\Sigma_++\tr\Sigma_--2\tr(G\Sigma_-).
\]
Only the last term depends on $G$. Minimizing the displacement therefore amounts to maximizing
\[
  \tr(G\Sigma_-)=\tr\bigl(\Sigma_+^{1/2}Q\Sigma_-^{1/2}\bigr)=\tr\bigl(Q\,\Sigma_-^{1/2}\Sigma_+^{1/2}\bigr).
\]
Take a singular value decomposition $\Sigma_-^{1/2}\Sigma_+^{1/2}=LDW^\top$, with $D=\operatorname{diag}(d_1,\dots,d_d)$.
Invertibility of both covariances gives $d_k>0$ for every $k$. Hence
\[
  \tr\bigl(QLDW^\top\bigr)=\tr\bigl(W^\top QLD\bigr)=\sum_k\bigl(W^\top QL\bigr)_{kk}\,d_k\le\sum_kd_k ,
\]
since the diagonal entries of the orthogonal matrix $W^\top QL$ are at most one.
Equality requires every diagonal entry to equal one. Orthogonality then forces $W^\top QL=I$, so $Q=WL^\top$ is the unique maximizer.
For this $Q$,
\[
  \Sigma_-^{1/2}G\Sigma_-^{1/2}=\Sigma_-^{1/2}\Sigma_+^{1/2}Q=LDW^\top WL^\top=LDL^\top ,
\]
which is symmetric positive definite and satisfies
\[
  (LDL^\top)^2=LD^2L^\top=LDW^\top WDL^\top=\Sigma_-^{1/2}\Sigma_+\Sigma_-^{1/2}.
\]
Thus $LDL^\top$ is the positive definite square root of $\Sigma_-^{1/2}\Sigma_+\Sigma_-^{1/2}$. Solving for $G$ gives \eqref{eq:mimic}.
The matrix $G_{\mathrm{match}}$ is congruent to $LDL^\top$ and is therefore symmetric positive definite.

To compare MiMiC with the paired map, use $\bar h_+=p^\star+G^\star(\bar h_--p^\star)$ to center both maps at the same means. Then
\[
  T^\star(h)=\bar h_++G^\star(h-\bar h_-),\qquad
  T_{\mathrm{match}}(h)-T^\star(h)=(G_{\mathrm{match}}-G^\star)(h-\bar h_-).
\]
The error vanishes for all $h$ precisely when $G^\star=G_{\mathrm{match}}$, which implies that $G^\star$ is symmetric positive definite.
Conversely, suppose $G^\star$ is symmetric positive definite.
Since $h_i^+=T^\star(h_i^-)$, we have $G^\star\Sigma_-G^\star=\Sigma_+$ and
\[
  \bigl(\Sigma_-^{1/2}G^\star\Sigma_-^{1/2}\bigr)^2=\Sigma_-^{1/2}G^\star\Sigma_- G^\star\Sigma_-^{1/2}=\Sigma_-^{1/2}\Sigma_+\Sigma_-^{1/2}.
\]
The matrix $\Sigma_-^{1/2}G^\star\Sigma_-^{1/2}$ is positive definite. Uniqueness of the positive definite square root gives
\[
  \Sigma_-^{1/2}G^\star\Sigma_-^{1/2}=\bigl(\Sigma_-^{1/2}\Sigma_+\Sigma_-^{1/2}\bigr)^{1/2},
\]
which gives $G^\star=G_{\mathrm{match}}$ by \eqref{eq:mimic}.
\end{proof}

{The orthogonal polar factor of $G_{\mathrm{match}}$ is $I$ in the original coordinates. In whitened coordinates, $Q_{\mathrm{match}}=\Sigma_+^{-1/2}G_{\mathrm{match}}\Sigma_-^{1/2}$ need not equal $I$. MiMiC minimizes mean squared displacement in the original space, while {the initial estimate $\widehat G$ in~\eqref{eq:closed-form}} minimizes squared error between whitened pairs.}

\endgroup
\clearpage
\subsection{When a shared translation moves inputs away from their targets}
\label[appendix]{app:reversal}

Consider a small step along the CAA vector. An input moves away from its target if the cosine between that vector and the paired displacement is negative. For the rotations and scalings in \cref{sec:prescribed}, the hyperplane through the pole separates the two signs (\cref{fig:reversal}a).

{\noindent\textbf{Axial drift.} For a helix, let $G^\star$ rotate a plane $P$ by $\vartheta$ and fix $P^\perp$. With a common step and drift $\mu\in P^\perp$, we have $\delta_i=(G^\star-I)(h_i^--p^\star)+\mu$. Since $(G^\star-I)^\top\mu=0$,
\[
 m^\top\delta_i=4\sin^2(\vartheta/2)\,(h_i^--p^\star)^\top\Pi_P(\bar h_--p^\star)+\|\mu\|^2 .
\]
The drift shifts the boundary parallel to the reference hyperplane in \cref{fig:reversal}a, shrinking the region where $m^\top\delta_i<0$. The shift preserves the ordering by signed distance.}

On Llama Months, CAA moves only $6\%$ of inputs away from their targets, yet even the best translation leaves $98\%$ of the squared displacement unexplained. The reversal rate measures direction alone. The error $\eta=1-\|\E\delta_i\|^2/\E\|\delta_i\|^2$ also reflects differences in length. We compute it from the fitted displacements. For cones, rings and spiral bands this gives \eqref{eq:eta-pole}.

\begingroup
\setlength{\intextsep}{10pt}
\captionsetup{skip=6pt,justification=raggedright,singlelinecheck=false}
\begin{table}[H]
\centering
\caption{\textbf{Reversal rates by model.} CAA and Ours give the fraction of inputs that move away from their targets. Pred.\ gives the fraction on the far side of the hyperplane. AUC measures how well signed distance predicts CAA reversals. A dash indicates zero reversals.}
\label{tab:reversal}
\rtstyle{9.5}{14.0}
\setlength{\tabcolsep}{2.8pt}
\begin{fullresult}{24}{ll ccccc ccccc}
\toprule[.65pt]
& & \multicolumn{5}{c}{\band{Llama 3.1 8B}} & \multicolumn{5}{c}{\band{Qwen2.5 7B}} \\
\cmidrule(lr){3-7}\cmidrule(lr){8-12}
\headrow \band{Concept} & \band{Shape} & $\boldsymbol{\eta}$ & \band{CAA} & \band{Ours} & \band{Pred.} & \band{AUC} & $\boldsymbol{\eta}$ & \band{CAA} & \band{Ours} & \band{Pred.} & \band{AUC} \\
\thinrule
Conservatism & funnel & 0.49 & 0.00 & 0.00 & 0.00 & --- & 0.64 & 0.00 & 0.00 & 0.00 & --- \\
\rowcolor{tabgroup}Machiavellianism & cylinder & 0.37 & 0.00 & 0.00 & 0.00 & --- & 0.58 & 0.00 & 0.00 & 0.00 & --- \\
\thinrule
{Letters} & {helix} & {1.00} & {0.33} & {0.00} & {0.37} & {0.95} & {0.99} & {0.36} & {0.00} & {0.34} & {0.96} \\
\rowcolor{tabgroup}Years & helix & 0.95 & 0.18 & 0.02 & 0.21 & 0.87 & 0.99 & 0.13 & 0.01 & 0.09 & 0.84 \\
Weekdays & ring & 0.95 & 0.11 & 0.00 & 0.10 & 0.97 & 0.95 & 0.13 & 0.00 & 0.14 & 1.00 \\
\rowcolor{tabgroup}Months & ring & 0.98 & 0.06 & 0.00 & 0.06 & 0.96 & 0.99 & 0.13 & 0.00 & 0.08 & 0.97 \\
\bottomrule[.6pt]
\end{fullresult}
\end{table}

\noindent\textbf{Where reversals occur.}
Both methods avoid reversals on all six persona traits (\cref{fig:reversal}b). The first two rows of \cref{tab:reversal} show examples from this test, for which we fit fields separately from the five tasks in \cref{tab:persona}. Letters show the sharpest contrast. On both models, roughly one in three CAA steps points away from the target. Every step of our field avoids this reversal. Signed distance predicts reversals most reliably on weekdays and least reliably on years.

\begin{figure}[H]
\centering
\includegraphics[width=\linewidth]{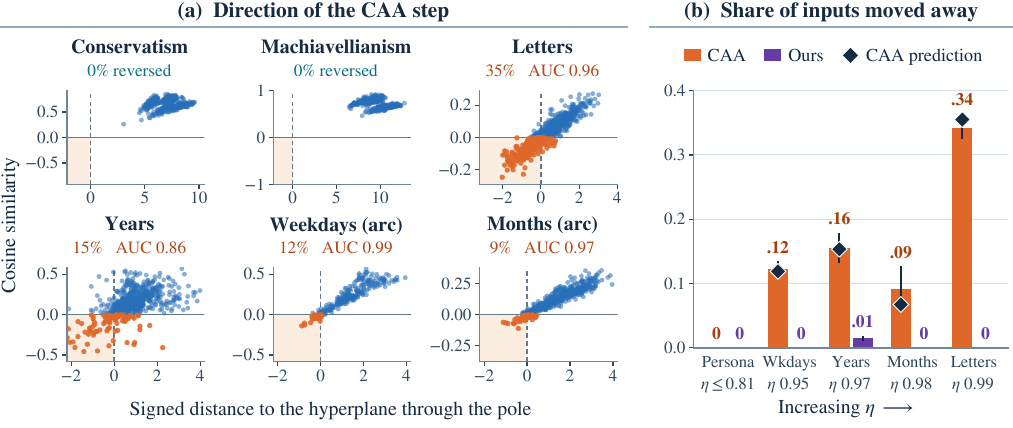}
\caption{\textbf{Predicting CAA reversals.} (a) Orange dots mark reversals across both models. The shaded quadrant contains correctly predicted reversals. (b) Bars show the mean rates across models, lines span the two rates and diamonds mark the predicted CAA rates. Persona combines six traits.}
\label{fig:reversal}
\end{figure}
\endgroup

\clearpage
\section{Field estimation and steering}
\label[appendix]{app:estimation}

\subsection{Steering algorithm}
\label[appendix]{app:algorithm}

\begingroup
\setlength{\intextsep}{6pt}
\renewcommand{\algorithmicinput}{\textbf{Input}}
\renewcommand{\algorithmicoutput}{\textbf{Output}}
\begin{algorithm}[H]
\caption{Affine Steering}
\label{alg:method}
\begin{algorithmic}[1]
\INPUT Paired activations $\{(h_i^-,h_i^+)\}_{i=1}^N$, orthonormal basis $U$ (\cref{app:rank}), steering strength $t$ and test activation $h$.
\OUTPUT Steered activation $h'=T_t^{\mathrm{full}}(h)$.
\item[] \textbf{Fit the map once}
\STATE $m \gets N^{-1}\sum_{i=1}^N(h_i^+-h_i^-)$
\STATE Compute the means $\bar h_\pm$ and covariances $\Sigma_\pm$ of the projected activations $U^\top h_i^\pm$.
\STATE Whiten the projected pairs and solve the orthogonal Procrustes problem for $R$ (\cref{app:estimator}).
\STATE $\mathord{\widehat G} \gets \Sigma_+^{1/2}R\,\Sigma_-^{-1/2}$ \hfill Eq.~\eqref{eq:closed-form}
\STATE {Set $G\gets\widehat G$ and adjust the rotation if needed for a real principal logarithm (\cref{app:estimator}).}
\IF{$t=1$}
  \STATE $T_1(z) = \bar h_+ + G(z-\bar h_-)$
\ELSE
  \STATE {Set $b=\bar h_+-G\bar h_-$ and compute the generator $\mathcal L$ as in \cref{app:estimator}.}
  \STATE {Set $T_t(z)$ to the first $r$ entries of $e^{t\mathcal L}(z^\top,1)^\top$.} \hfill Eq.~\eqref{eq:steer}
\ENDIF
\item[] \textbf{Steer each activation}
\STATE $h'=T_t^{\mathrm{full}}(h)=h+U\bigl[T_t(U^\top h)-U^\top h\bigr]+t(I-UU^\top)m$
\STATE \textbf{return} $h'$
\end{algorithmic}
\end{algorithm}
\endgroup

\begingroup
\setlength{\parskip}{3pt}
\setlength{\abovedisplayskip}{4pt}
\setlength{\belowdisplayskip}{4pt}
\subsection{Subspaces for fitting and steering}
\label[appendix]{app:rank}

{We use the displacement span for synthetic shapes (\cref{app:synthetic}). For language models, $U$ contains the top $r$ right singular vectors from the full SVD of the matrix with rows $\delta_i^\top$. For steering, we selected $r=64$ from $\{16,32,64,128,256,512\}$, considering only dimensions for which both projected sample covariances have full rank. The five angular tests use $16$ directions (\cref{app:causal}).}

\begingroup
\begin{liftlemma}[Affine flow in the original space]
Let $P=UU^\top$ and $m=N^{-1}\sum_i\delta_i$. If $\psi_t$ is the flow of $\dot z=Az+a$ in the retained subspace, \cref{alg:method} gives the following flow and generator,
\[
 T_t^{\mathrm{full}}(h)=U\psi_t(U^\top h)+(I-P)(h+tm),\qquad
 V(h)=UAU^\top h+Ua+(I-P)m .
\]
\end{liftlemma}
\begin{proof}
The two components evolve independently since $U^\top U=I$ and $(I-P)U=0$. Hence $T_s^{\mathrm{full}}\circ T_t^{\mathrm{full}}=T_{s+t}^{\mathrm{full}}$. Differentiating at zero gives $V$.
\end{proof}
Every $K=UAU^\top$ satisfies $K=PKP$. Conversely, if $K=PKP$, taking $A=U^\top KU$ recovers $K$. For normal $K$, retaining $\colsp K$ suffices since $\colsp K=\colsp K^\top$. The full field agrees with $Kh+v_0$ when the constant terms also match, $Ua+(I-P)m=v_0$.
\endgroup

{\noindent\textbf{Computational cost.} Computing all singular triplets costs $O(Nd\min\{N,d\})$. Given $U$, fitting costs $O(Ndr+Nr^2+r^3)$ plus $O(r^3)$ per spectral check. For a fixed strength $t$, we precompute the linear part and offset of the affine map. Each edit then takes $O(dr+r^2)$ operations with $O(dr+r^2)$ stored parameters.}

\subsection{Two estimates of the field}
\label[appendix]{app:estimator}

\paragraph{Fitting the rotation.}
{We assume positive definite sample covariances in the retained subspace, requiring at least $r+1$ pairs. For the whitened pairs in \cref{sec:fit}, write $\sum_i y_ix_i^\top=LDW^\top$ with singular values in decreasing order. The optimal rotation is $R=L\operatorname{diag}(1,\ldots,1,\det(LW^\top))W^\top$~\citep{schonemann1966generalized}. This gives the initial estimate $\widehat G$ in~\eqref{eq:closed-form}.}

\begingroup
\begin{lemma}[Recovery under a common step]
\label{lem:common-step}
Suppose $h_i^+=G^\star h_i^-+b^\star$ for every pair, with $G^\star=e^{K^\star}$ and $\Sigma_-\succ0$. Then the initial estimate $\widehat G$ in~\eqref{eq:closed-form} and its offset $\widehat b=\bar h_+-\widehat G\bar h_-$ uniquely recover $G^\star,b^\star$ in the fitting subspace. If $\tau_{\max}\ge1$, the generating field also achieves zero error in \eqref{eq:fit} with all $\tau_i=1$.
\end{lemma}
\begin{proof}
Since $\Sigma_+=G^\star\Sigma_-(G^\star)^\top$ and $\det G^\star=e^{\tr K^\star}>0$, the matrix $R^\star=\Sigma_+^{-1/2}G^\star\Sigma_-^{1/2}$ belongs to $SO(r)$. It uniquely maps $x_i$ to $y_i$ since the $x_i$ span the subspace. Thus $\widehat G=G^\star$ and $\widehat b=b^\star$. Unit steps give zero error in~\eqref{eq:fit}.
\end{proof}
\endgroup

\endgroup
\clearpage
\begingroup
\fontsize{10}{11.3}\selectfont
\setlength{\parskip}{2pt}
\setlength{\abovedisplayskip}{3pt}
\setlength{\belowdisplayskip}{3pt}
\begingroup
\paragraph{Ensuring a real principal logarithm.}
We set $G=\widehat G$ if $\widehat G$ has no eigenvalues on $(-\infty,0]$. Otherwise, we set $B=\Sigma_-^{1/2}$ and take the left polar decomposition in the whitened source coordinates,
\[
 B^{-1}\widehat G B=HQ,\qquad H=(B^{-1}\Sigma_+B^{-1})^{1/2}\succ0,\qquad Q\in SO(r).
\]
Write $Q=e^\Omega$ with $\Omega^\top=-\Omega$ and $\|\Omega\|_2\le\pi$. Scaling all rotation angles by $\alpha\in[0,1]$ gives a family of maps with $G_1=\widehat G$. Since $e^{\alpha\Omega}$ is orthogonal, every member of this family matches the target covariance,
\[
 G_\alpha=BHe^{\alpha\Omega}B^{-1},\qquad G_\alpha\Sigma_-G_\alpha^\top=BH^2B=\Sigma_+.
\]
We decrease $\alpha$ from one until $G=G_\alpha$ passes the spectral test. Such an $\alpha$ exists since $G_0$ is similar to $H\succ0$. We set $b=\bar h_+-G\bar h_-$ to match the target mean. Of the 381 fitted maps, 27 required adjustment ($0.93\le\alpha\le0.99$).
\par\endgroup

\paragraph{Steering at other strengths.}
{At $t=1$ we apply $T_1(h)=Gh+b$ directly. The principal logarithm $K=\log G$ is real and unique among logarithms with spectrum in $|\operatorname{Im}z|<\pi$. In \cref{lem:common-step}, if the spectrum of $K^\star$ lies in this strip, then $G=\widehat G$ and $K=K^\star$. For a half-turn, the endpoint alone cannot distinguish the two directions of rotation.

For this branch, $I-G=-KF(K)$ with $F(K)=\int_0^1 e^{sK}\,ds$. The matrix $F(K)$ commutes with $K$ and is invertible because $(e^z-1)/z$, extended by $1$ at zero, has no zeros in the strip. Integrating the field in~\eqref{eq:affine} over one step gives $b=F(K)v_0$, so the chosen branch also fixes $v_0$. Moreover,
\[
  \ker(I-G)=\ker K,\qquad \colsp(I-G)=\colsp K .
\]
Under the rank condition of \cref{thm:structure}, split $b=(I-G)p+\mu$ along these two subspaces. The component in $\ker K$ gives $\mu$. Since $I-G$ is invertible on $\colsp K$, the other component uniquely determines $p\in\colsp K$. Hence the fitted map determines the pole $p+\ker K$ when $\mu=0$ and the polar axis $p+\operatorname{span}\{\mu\}$ otherwise.}

{\noindent\textbf{Computing the field.} In homogeneous coordinates, the generator and edit on this branch take the form
\[
 \mathcal L=\log\begin{pmatrix}G&b\\0&1\end{pmatrix}
 =\begin{pmatrix}K&v_0\\0&0\end{pmatrix},\qquad
 \binom{T_t(h)}{1}=e^{t\mathcal L}\binom{h}{1}.
\]
This computes the edit directly. Under \cref{thm:structure}, we can recover the geometry separately by solving $v_0=-Kp+\mu$ with $p\in\colsp K$ and $\mu\in\ker K$, without forming an explicit inverse.}

\paragraph{{Step sizes for steering.}}
{Each steering pair represents one change in value, with estimated steps near one. Joint estimation in \eqref{eq:fit} gave poorly constrained modes ($30\le|\lambda|\le100$) even in $16$ or fewer dimensions. With a common step, we estimate the initial rotation from the whitened pairs in $64$ dimensions using a single SVD.

Regression can shrink the cloud since its output covariance is $\Gamma\Sigma_-^{-1}\Gamma^\top\preceq\Sigma_+$ (\cref{lem:regression}), where $\Gamma$ is the target and source cross-covariance. For the planar rotations in \cref{lem:equal-time} with isotropic source covariance and mean at the pole, the whitened cross-covariance on the plane is $\gamma R(\phi)$. For $\gamma>0$, regression scales radii by $\gamma$ while the Procrustes solution rotates every point through $\phi$ and preserves its distance from the pole.}

\paragraph{{Step sizes for geometry.}}
{Equation~\eqref{eq:closed-form} aligns whitened pairs, whereas \eqref{eq:fit} measures distances to trajectories before whitening. Under \cref{lem:common-step}, fixing all steps at one in~\eqref{eq:fit} recovers the initial map in~\eqref{eq:closed-form}. With noisy pairs or uneven steps, the two objectives can yield different estimates of the one-step map.

For LLM geometry, we keep the solution with the lowest training error across up to four starts (translation, a real matrix logarithm of the regression linear part, planar rotation and positive scaling). Each of two rounds initializes $\tau_i$ on a grid of 61 points in $[0,3]$, then jointly optimizes $K,v_0,\{\tau_i\}$ with at most 100 L-BFGS iterations in double precision. Rescaling $(K,v_0,\tau_i)$ to $(\bar\tau K,\bar\tau v_0,\tau_i/\bar\tau)$ using the mean step $\bar\tau$ fixes the time scale but need not identify a unique field. For each validation or test pair, we fix the field and search 401 points in $[0,4]$ for the closest point on its trajectory.

For interpretation, we form $\widetilde K$ by setting modes with $|\lambda|\le0.1$ per mean step to zero. We obtain the drift $\mu$ by projecting $v_0$ onto $\ker\widetilde K$ along $\colsp\widetilde K$ and then solve $\widetilde Kp=\mu-v_0$ for $p\in\colsp\widetilde K$.}

\endgroup
\begingroup
\setlength{\parskip}{2pt}
\setlength{\abovedisplayskip}{3pt}
\setlength{\belowdisplayskip}{3pt}
\fontsize{10}{11.3}\selectfont
\subsection{Bias under uneven step sizes}
\label[appendix]{app:proof-equal-time}

\begin{lemma}[Affine regression with uneven steps]
\label{lem:equal-time}
Let $h_i^+=\varphi_{\tau_i}(h_i^-)$ for a field with center $p^\star$. Suppose $\tau_i$ is independent of $h_i^-$ and $\Sigma_-$ is invertible.
The affine map $h\mapsto Gh+b$ that minimizes mean squared error is
\begin{equation}
  \begin{aligned}
  T_{\mathrm{reg}}(h)&=p^\star+G_{\mathrm{reg}}(h-p^\star)+(\E\tau_i)\mu,\\
  G_{\mathrm{reg}}&=\E\bigl[e^{\tau_iK}\bigr].
  \end{aligned}
  \label{eq:ols-general}
\end{equation}
Suppose now that $\mu=0$ and $e^{\tau K}$ rotates a plane $P$ at angular speed $\omega>0$ while fixing $P^\perp$. Write $\E e^{\mathrm{i}\omega\tau_i}=\gamma e^{\mathrm{i}\phi}$ with $\gamma\in[0,1]$. Then $G_{\mathrm{reg}}=(I-\Pi_P)+\gamma R(\phi)\Pi_P$ and the mean squared error is
\begin{equation}
  \mathcal{E}=\bigl(1-\gamma^2\bigr)\,\E\bigl\|\Pi_P(h_i^--p^\star)\bigr\|^2 .
  \label{eq:equal-time}
\end{equation}
\end{lemma}

\clearpage
\setlength{\abovedisplayskip}{2pt}
\setlength{\belowdisplayskip}{2pt}
\setlength{\abovedisplayshortskip}{1pt}
\setlength{\belowdisplayshortskip}{2pt}
\setlength{\parskip}{1.6pt}
\setlength{\jot}{2pt}
\fontsize{10}{11.1}\selectfont
The proof uses the following least-squares identity, with $\Gamma=\E\bigl[(h_i^+-\bar h_+)(h_i^--\bar h_-)^\top\bigr]$.

\begin{lemma}[Minimum error of an affine map]
\label{lem:regression}
Let $\Sigma_-$ be invertible.
For all $G\in\R^{d\times d}$ and $b\in\R^d$,
\[
  \E\|Gh_i^-+b-h_i^+\|^2\ge\tr\bigl(\Sigma_+-\Gamma\Sigma_-^{-1}\Gamma^\top\bigr),
\]
with equality if and only if $G=\Gamma\Sigma_-^{-1}$ and $b=\bar h_+-G\bar h_-$.
\end{lemma}

\begin{proof}
Centering the source and target states separates the error into two terms,
\[
  \E\|Gh_i^-+b-h_i^+\|^2=\|G\bar h_-+b-\bar h_+\|^2+\E\bigl\|G(h_i^--\bar h_-)-(h_i^+-\bar h_+)\bigr\|^2 .
\]
With $G_{\mathrm{reg}}=\Gamma\Sigma_-^{-1}$, the second term equals
\[
  \tr\bigl(G\Sigma_- G^\top\bigr)-2\tr\bigl(G\Gamma^\top\bigr)+\tr\Sigma_+
  =\tr\bigl((G-G_{\mathrm{reg}})\Sigma_-(G-G_{\mathrm{reg}})^\top\bigr)+\tr\bigl(\Sigma_+-\Gamma\Sigma_-^{-1}\Gamma^\top\bigr).
\]
Positive definiteness of $\Sigma_-$ makes the first trace nonnegative, with equality only at $G=G_{\mathrm{reg}}$. The mean term vanishes only at $b=\bar h_+-G\bar h_-$.
\end{proof}

\noindent\emph{Proof of \cref{lem:equal-time}.}
Let $\tilde x_i=h_i^--p^\star$, $\nu=\E \tilde x_i=\bar h_--p^\star$, $E_i=e^{\tau_iK}$, and $\bar\tau=\E\tau_i$, so that $h_i^+=p^\star+E_i\tilde x_i+\tau_i\mu$.
Since $\tau_i$ is independent of $\tilde x_i$,
\[
  \bar h_+=p^\star+G_{\mathrm{reg}}\nu+\bar\tau\mu ,\qquad
  h_i^+-\bar h_+=E_i\tilde x_i-G_{\mathrm{reg}}\nu+(\tau_i-\bar\tau)\mu .
\]
Multiply the centered target by $(\tilde x_i-\nu)^\top$ and take expectations. Independence and $\E[\tilde x_i-\nu]=0$ eliminate the drift term, giving
\[
  \Gamma=\E\bigl[E_i\tilde x_i(\tilde x_i-\nu)^\top\bigr]=G_{\mathrm{reg}}\,\E\bigl[\tilde x_i(\tilde x_i-\nu)^\top\bigr]=G_{\mathrm{reg}}\Sigma_- .
\]
By \cref{lem:regression}, the best linear part is $\Gamma\Sigma_-^{-1}=G_{\mathrm{reg}}$, and the best offset is
\[
  b=\bar h_+-G_{\mathrm{reg}}\bar h_-=p^\star+G_{\mathrm{reg}}\nu+\bar\tau\mu-G_{\mathrm{reg}}(\nu+p^\star)=(I-G_{\mathrm{reg}})p^\star+\bar\tau\mu .
\]
Substitution gives \eqref{eq:ols-general}. The residual for pair $i$ is
\[
  T_{\mathrm{reg}}(h_i^-)-h_i^+=(G_{\mathrm{reg}}-E_i)\tilde x_i-(\tau_i-\bar\tau)\mu ,
\]
and the mean squared error is
\[
  \mathcal{E}=\E\bigl\|(E_i-G_{\mathrm{reg}})\tilde x_i+(\tau_i-\bar\tau)\mu\bigr\|^2 .
\]

For \eqref{eq:equal-time}, let $\mu=0$ and $E_i=(I-\Pi_P)+R(\omega\tau_i)\Pi_P$.
Identify $P$ with $\mathbb{C}$ through an orthonormal basis, so that $R(\omega\tau_i)$ multiplies by $\zeta_i=e^{\mathrm{i}\omega\tau_i}$.
With $\E \zeta_i=\gamma e^{\mathrm{i}\phi}$,
\[
  G_{\mathrm{reg}}=\E E_i=(I-\Pi_P)+\gamma R(\phi)\Pi_P .
\]
For pair $i$, the error reduces to
\[
  T_{\mathrm{reg}}(h_i^-)-h_i^+=(G_{\mathrm{reg}}-E_i)\tilde x_i=\bigl(\gamma R(\phi)-R(\omega\tau_i)\bigr)\Pi_P\tilde x_i ,
\]
whose norm is $|\E \zeta_i-\zeta_i|\,\|\Pi_P\tilde x_i\|$.
By the independence of $\tau_i$ and $\tilde x_i$,
\[
  \mathcal{E}=\E|\zeta_i-\E \zeta_i|^2\;\E\|\Pi_P\tilde x_i\|^2=\bigl(\E|\zeta_i|^2-|\E \zeta_i|^2\bigr)\E\|\Pi_P\tilde x_i\|^2=\bigl(1-\gamma^2\bigr)\E\bigl\|\Pi_P(h_i^--p^\star)\bigr\|^2 .
\]
Since $|\zeta_i|=1$, we have $\gamma=|\E\zeta_i|\le1$. Equality holds exactly when $\omega\tau_i$ is constant modulo $2\pi$ almost surely. \hfill$\square$

\subsection{Conserved linear readouts (\cref{prop:conserve})}
\label[appendix]{app:proof-conserve}

\begin{lemma}[Conserved linear readouts]
\label{lem:readout}
Under the condition of \cref{thm:structure}, the readout $u^\top h$ is constant along every trajectory if and only if $K^\top u=0$ and $u^\top\mu=0$.
\end{lemma}

\begin{proof}
Along a trajectory,
\[
  \frac{d}{d\tau}u^\top\varphi_\tau(h)=u^\top K\bigl(\varphi_\tau(h)-p\bigr)+u^\top\mu .
\]
At $\tau=0$, the initial state $h$ is arbitrary. Thus the derivative vanishes everywhere exactly when
\[
  u^\top Kx+u^\top\mu-u^\top Kp=0\qquad\text{for all }x\in\R^d .
\]
This holds if and only if $K^\top u=0$ and $u^\top\mu=u^\top Kp=(K^\top u)^\top p=0$.
\end{proof}

{\noindent\textbf{Preservation of score order.} For a common step, drift cancels in the difference $T_t(h_i)-T_t(h_j)=e^{tK}\Delta$, where $\Delta=h_i-h_j$. Integrating the change in the score difference gives, for $t\ge0$,
\[
 \bigl|u^\top(e^{tK}-I)\Delta\bigr|
 =\left|\int_0^t (K^\top u)^\top e^{sK}\Delta\,ds\right|
 \le \|K^\top u\|\int_0^t\|e^{sK}\Delta\|\,ds .
\]
Thus $K^\top u=0$ preserves all score differences even when $u^\top\mu\ne0$. More generally, two scores retain their order whenever their initial gap $|u^\top\Delta|$ exceeds this bound.}
\par\endgroup

\clearpage
\section{Synthetic tests of field recovery}
\label[appendix]{app:synthetic}

The arc in \cref{fig:compare} illustrates the three restrictions in \cref{sec:restricted}. A map can place an input inside the target band $\Aset$ yet miss its paired target. We measure both outcomes on five shapes whose generating fields are known.

\paragraph{Shapes.}
We generate each shape in $\R^3$ with a field $V(h)=K(h-p)+\mu$. Let $J$ denote a quarter-turn in the first two coordinates with zero action on the third, and let $e_1,e_3$ be the first and third coordinate vectors.
The straight band translates with $K=0$ and $\mu=1.6\,e_1$. The cone contracts about $p=(1.5,-1,0)$ with $K=-0.9\,I$.
The arc rotates about $p=(1.95,-1.35,0)$ with $K=\omega J$ and $\omega=2.27$, or $130^\circ$ per step.
The spiral band and helix share the point $p=(1.5,-1,0)$. The spiral combines rotation at $\omega=1.4$ with contraction at $\alpha=-0.45$. The helix rotates at $\omega=2$ and drifts along its axis with $\mu=0.9\,e_3$.

We place $200$ states on a segment across each band, advance each by a step drawn uniformly from $[0,0.45]$, and add Gaussian noise with standard deviation $0.02$. These are the source states. Advancing each source by one further step gives its paired target.
The target set $\Aset$ contains points within the band whose values lie in $[0.9,1.55]$.
We measure distance in units of band width, using $0.8$ for the straight band, $0.6$ for the arc and helix, and the mean width at the targets for the cone and spiral.

\paragraph{Methods.}
CAA adds $m=\bar h_+-\bar h_-$. For rotation about the origin, we fit an orthogonal matrix to the pairs by Procrustes. For moment matching we use MiMiC's $T_{\mathrm{match}}$ (\cref{prop:mimic}).
Only Manifold Steering~\citep{sarfati2026shape} receives the true value $v_i$ of each state. We fit the conditional mean curve $c(v)=\E[h\mid v]$ with a cubic polynomial in each coordinate and apply the displacement $c(v_i+1)-c(v_i)$.
We fit our map in the span of the paired displacements and apply one step of \eqref{eq:closed-form}.

\begin{table}[H]
\centering
\caption{\textbf{Steering on five synthetic shapes.} In $\Aset$ gives the fraction of inputs that reach the target band. Error is the mean distance to the paired target in band widths. {The last three columns show the active eigenvalues of the true $K$ and the fitted $\log G$ (\cref{eq:closed-form}), followed by the residual ratio $\chi$ for original versus shuffled pairs.}}
\label{tab:synthetic-all}
\setlength{\tabcolsep}{4.1pt}
\rtstyle{9.0}{13.0}
\begin{tabular}{l cc cc cc w{c}{2.7em}w{c}{2.7em} >{\columncolor{stOurs}}c>{\columncolor{stOurs}}c ccc}
\toprule[.65pt]
& \multicolumn{2}{c}{Translation} & \multicolumn{2}{c}{Rotation} & \multicolumn{2}{c}{Matching} & \multicolumn{2}{c}{Manifold Steering} & \multicolumn{2}{c}{\textcolor{violet}{\textbf{Ours}}} & & & \\
\headrow \band{Shape} & in $\Aset$ & error & in $\Aset$ & error & in $\Aset$ & error & in $\Aset$ & error & \cellcolor{tabhead}in $\Aset$ & \cellcolor{tabhead}error & {True $K$} & {Fitted $K$} & {$\chi$} \\
\thinrule
Straight band & 1.00 & 0.00 & 0.88 & 0.53 & 1.00 & 0.00 & 1.00 & 0.01 & 1.00 & 0.00 & $0$ & $0$ & 0.000 \\
Cone          & 0.26 & 0.47 & 0.23 & 0.74 & 1.00 & 0.00 & 0.49 & 0.38 & 1.00 & 0.00 & $-0.90$ & $-0.90$ & 0.000 \\
Arc band      & 0.74 & 1.11 & 0.00 & 2.56 & 0.96 & 1.14 & 1.00 & 0.47 & 1.00 & 0.00 & $\pm2.27\mathrm{i}$ & $\pm2.27\mathrm{i}$ & 0.000 \\
Spiral band   & 0.51 & 0.79 & 0.00 & 3.44 & 0.99 & 0.59 & 0.94 & 0.40 & 1.00 & 0.00 & $-0.45\pm1.40\mathrm{i}$ & $-0.45\pm1.40\mathrm{i}$ & 0.001 \\
Helix         & 0.38 & 0.94 & 0.00 & 2.08 & 0.96 & 0.97 & 0.98 & 0.43 & 1.00 & 0.00 & $\pm2.00\mathrm{i}$ & $\pm2.00\mathrm{i}$ & 0.002 \\
\bottomrule[.6pt]
\end{tabular}
\end{table}

\begin{figure}[!t]
  \centering
  \includegraphics[width=\textwidth]{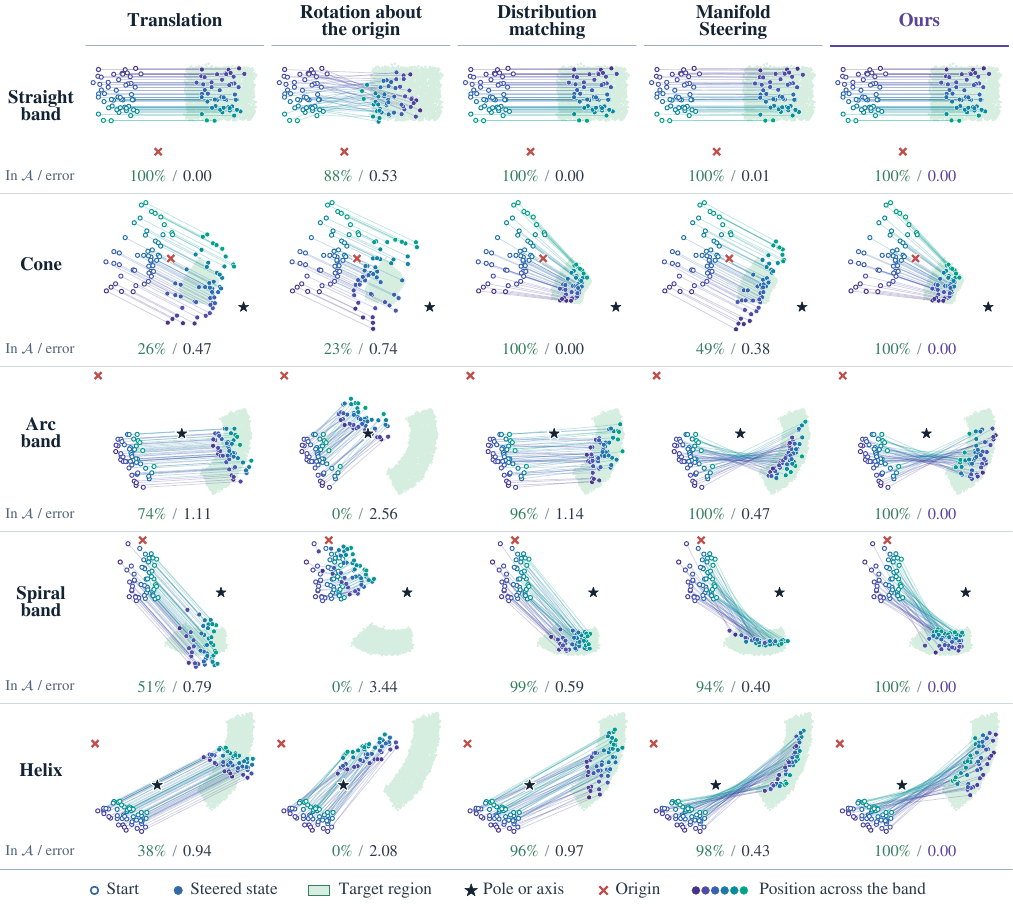}
  \caption{\textbf{Where each steering map sends the inputs.} Each panel shows 50 of 200 inputs in the plane of the band, with an oblique view of the helix. A segment connects each input to its output. Color records the starting position across the band. The star marks the pole or the intersection of the polar axis with the starting plane. The straight band has its pole at infinity. The two numbers summarize all 200 inputs, giving the fraction inside the green target region $\Aset$ and the mean distance to the paired target in band widths (\cref{tab:synthetic-all}).}
  \label{fig:synth-all}
\end{figure}

\paragraph{How the shape affects steering.}
Translation recovers the straight band exactly, and MiMiC recovers the symmetric contraction on the cone (\cref{tab:synthetic-all}). On the arc, MiMiC puts $96\%$ of inputs in the band, yet its mean error exceeds one band width.
Manifold Steering follows the bend of the band but gives all points at the same value a common displacement. Points on the outer edge need to travel farther than those on the inner edge. {On the arc and helix, paths under Manifold Steering cross and the two edges trade places (\cref{fig:synth-all}).}

Our field recovers the active spectrum of each shape to the precision shown in \cref{tab:synthetic-all}, giving the correct class in \cref{tab:spectrum}. Every output reaches $\Aset$, and the mean paired error rounds to zero on each shape.
Adding target noise with standard deviation $0.05$ keeps the error below $0.07$ band widths and the fraction inside $\Aset$ at or above $96\%$.

\paragraph{Uneven steps.}
To isolate the effect of spacing, we draw 100 sets of 200 pairs on the arc with independent steps $\tau_i\sim\mathcal{U}[0.6,1.4]$. We withhold the steps from both estimators.
Regression attributes part of this pure rotation to contraction. The eigenvalues of $\log G_{\mathrm{reg}}$ have mean real part $-0.142$ (SD $0.078$), close to the prediction $\log[\sin(0.4\omega)/(0.4\omega)]=-0.141$ from \cref{lem:equal-time}.
Estimating each step in \eqref{eq:fit} with $\tau_{\max}=2$ recovers the true real part of zero to within $10^{-10}$ in every run.
Normalizing the steps to mean one sets the reference speed to $\omega\bar{\tau}$ for a sample with mean step $\bar{\tau}$. The reference and fitted speeds both average $2.263$ radians per step, compared with $2.292$ for regression.
With independent Gaussian noise of standard deviation $0.05$ on the targets, estimating the steps reduces mean absolute error from $0.143$ to $0.015$ for the real part and from $0.116$ to $0.010$ for angular speed.

\paragraph{One field for all pairs.}\phantomsection\label{app:one-field-test}
We fit one field by \eqref{eq:fit} and hold it fixed. To measure how closely its trajectories follow the observed pairs, we compare the residuals for the original and randomly permuted targets,
\begin{equation}\label{eq:correspondence-ratio}
  \chi=\frac{\sum_i\min_{\tau}\|\varphi_{\tau}(h_i^-)-h_i^+\|^2}{\sum_i\min_{\tau}\|\varphi_{\tau}(h_i^-)-h_{\pi(i)}^+\|^2},
\end{equation}
where $\pi$ permutes the targets and both minima range over $\tau\in[0,\tau_{\max}]$.
A ratio near one means the two sets of targets fit equally well. A small ratio favors the original pairing.
On all five shapes, $\chi<0.003$ (\cref{tab:synthetic-all}). We apply the same test to language model activations in \cref{app:single-field}.

\clearpage
\section{Concept geometry in language models}
\label[appendix]{app:concepts}

\subsection{Linear readability after a change}
\label[appendix]{app:probe}

{\small \textbf{Attribute discrimination.} We apply the original probe to sources (Original), rewrites (Direct), or rewrites mapped back by the fitted inverse (Transported). Retrained fits a new probe on rewritten training examples. With either approach, polarity AUROC after persona changes rounds to $1.00$ on both models (\cref{tab:probe}).

\textbf{Score order.} We split pairs by template. Let $U$ contain the $r=128$ leading right singular vectors of training displacements (\cref{app:rank}). Set $x_i=U^\top h_i^-$ and $y_i=U^\top h_i^+$. To test the ordering implied by~\eqref{eq:hyperplane-map}, we fit $w_a$ by pairwise ranking for each of 129 directions $a\in\{e_1,\ldots,e_r,\mathbf1/\sqrt r\}$ in general position. We measure $\rho_a=\mathrm{Spearman}(a^\top x_i,w_a^\top y_i)$ on unseen templates. We refit after shuffling training targets, fixing $U$ and test pairs, and average over five seeds.\par}

\begingroup
\setlength{\intextsep}{3pt}
\captionsetup[table]{skip=3pt}
\renewcommand{\thetable}{\thesection\arabic{table}(a)}
\renewcommand{\theHtable}{order.\arabic{table}.a}
\begin{table}[H]
\caption{{\textbf{Linear readability after a change.} Each row gives probe AUROC on held-out templates for the attribute in the second column. For emotion categories we report the macro average of one-vs.-rest AUROCs. Chance is $0.5$.}}
\label{tab:probe}
\setlength{\tabcolsep}{2pt}
\rtstyle{8.5}{9.3}
\noindent\begin{fullresult}{20}{llcccccccc}
\toprule[.65pt]
& & \multicolumn{4}{c}{\band{Llama 3.1 8B}} & \multicolumn{4}{c}{\band{Qwen2.5 7B}} \\
\cmidrule(lr){3-6}\cmidrule(lr){7-10}
\headrow \band{Changed} & \band{Attribute} & Original & Retrained & Direct & Transported & Original & Retrained & Direct & Transported \\
\thinrule
Emotion intensity & Category & 1.00 & 1.00 & 0.72 & 1.00 & 1.00 & 1.00 & 0.67 & 1.00 \\
Emotion category & Intensity & 1.00 & 1.00 & 1.00 & 1.00 & 1.00 & 1.00 & 1.00 & 1.00 \\
\thinrule
Agreeableness & Polarity & 1.00 & 1.00 & 0.51 & 1.00 & 1.00 & 1.00 & 0.46 & 1.00 \\
Political conservatism & Polarity & 1.00 & 1.00 & 0.53 & 1.00 & 1.00 & 1.00 & 0.40 & 1.00 \\
Deontology & Polarity & 1.00 & 1.00 & 0.49 & 1.00 & 1.00 & 1.00 & 0.50 & 1.00 \\
Openness & Polarity & 1.00 & 1.00 & 0.49 & 1.00 & 1.00 & 1.00 & 0.49 & 1.00 \\
Risk aversion & Polarity & 1.00 & 1.00 & 0.47 & 1.00 & 1.00 & 1.00 & 0.60 & 1.00 \\
\bottomrule[.6pt]
\end{fullresult}
\end{table}

\addtocounter{table}{-1}
\renewcommand{\thetable}{\thesection\arabic{table}(b)}
\renewcommand{\theHtable}{order.\arabic{table}.b}
\begin{table}[H]
\captionsetup{singlelinecheck=false}
\caption{{\textbf{Score order on unseen templates.} Mean and minimum over 129 directions, $\rho_\Sigma$ for the normalized sum and $\bar\rho$ after shuffling.}}
\label{tab:order}
\rtstyle{8.5}{9.3}
\setlength{\tabcolsep}{2pt}
\noindent\begin{fullresult}{18}{lcccccccc}
\toprule[.65pt]
 & \multicolumn{4}{c}{\textbf{Llama 3.1 8B}} & \multicolumn{4}{c}{\textbf{Qwen2.5 7B}} \\
\cmidrule(lr){2-5}\cmidrule(lr){6-9}
\headrow \textbf{Changed} & $\bar\rho$ & $\rho_{\min}$ & $\rho_\Sigma$ & Shuffled & $\bar\rho$ & $\rho_{\min}$ & $\rho_\Sigma$ & Shuffled \\
\thinrule
Emotion intensity & 0.95 & 0.88 & 0.95 & $-0.02$ & 0.96 & 0.86 & 0.96 & 0.00 \\
\rowcolor{tabgroup}Emotion category & 0.85 & 0.82 & 0.94 & 0.00 & 0.86 & 0.62 & 0.87 & 0.00 \\
Agreeableness & 0.92 & 0.77 & 0.92 & $-0.02$ & 0.84 & 0.62 & 0.96 & 0.02 \\
\rowcolor{tabgroup}Political conservatism & 0.91 & 0.78 & 0.88 & 0.03 & 0.84 & 0.66 & 0.96 & 0.03 \\
Deontology & 0.89 & 0.76 & 0.88 & $-0.01$ & 0.88 & 0.77 & 0.92 & 0.01 \\
\rowcolor{tabgroup}Openness & 0.92 & 0.73 & 0.90 & $-0.01$ & 0.89 & 0.85 & 0.93 & 0.00 \\
Risk aversion & 0.86 & 0.74 & 0.94 & $-0.03$ & 0.83 & 0.74 & 0.89 & 0.01 \\
\bottomrule[.6pt]
\end{fullresult}\par
\vspace{3pt}\noindent \textit{Train/test pairs} \quad Emotion intensity 1856/632 \quad Emotion category 9280/3160 \quad Persona traits 478--580/162--190.\par
\vspace{4pt}\noindent With correct pairs, $\bar\rho$ ranges from $0.83$ to $0.96$ and every direction has $\rho_a\geq0.62$. After shuffling, $\bar\rho$ ranges from $-0.03$ to $0.03$ and the average maximum across five seeds is at most $0.21$. These results support approximate preservation of linear score order.\par
\end{table}
\endgroup

\subsection{Fit of a single field to each concept}
\label[appendix]{app:single-field}

For each concept in \cref{tab:real}, we fix the fitted field and shuffle targets only at evaluation (\cref{eq:correspondence-ratio}). In \cref{app:pair-ablation}, we shuffle training targets and refit the rotation with the basis $U$ held fixed.

\vspace{2pt}
\begingroup
\setlength{\parskip}{0pt}
\captionsetup{type=table,singlelinecheck=false,skip=4pt}
\caption{\textbf{Fit of one field per concept.} For each map, $\chi$ divides the residual for the original pairs by that for shuffled targets. Smaller ratios favor the original pairing. Translation uses the mean displacement.}
\label{tab:single-field}
\rtstyle{8.5}{9.3}
\setlength{\tabcolsep}{3pt}
\noindent\begin{fullresult}{14}{llcclcc}
\toprule[.65pt]
 & \multicolumn{3}{c}{\band{Llama 3.1 8B}} & \multicolumn{3}{c}{\band{Qwen2.5 7B}}\\
\cmidrule(lr){2-4}\cmidrule(lr){5-7}
\headrow\band{Concept} & \band{Geometry} & \band{Ours} $\chi\downarrow$ & \band{Translation} $\chi\downarrow$ & \band{Geometry} & \band{Ours} $\chi\downarrow$ & \band{Translation} $\chi\downarrow$\\
\thinrule
Color & Ring & \textbf{0.12} & 0.95 & Ring & \textbf{0.16} & 0.90\\
\rowcolor{tabgroup}Month & Ring & \textbf{0.04} & 0.54 & Ring & \textbf{0.05} & 0.68\\
Year & Helix & \textbf{0.05} & 0.37 & Helix & \textbf{0.07} & 0.68\\
\rowcolor{tabgroup}Age & Helix & \textbf{0.05} & 0.29 & Helix & \textbf{0.05} & 0.36\\
Emotion & Cylinder & \textbf{0.09} & 0.52 & Cylinder & \textbf{0.11} & 0.51\\
\rowcolor{tabgroup}Sentiment & Cylinder & \textbf{0.08} & 0.66 & Cylinder & \textbf{0.12} & 0.69\\
\thinrule
Openness & Funnel & \textbf{0.10} & 1.54 & Funnel & \textbf{0.08} & 1.65\\
\rowcolor{tabgroup}Agreeableness & Funnel & \textbf{0.09} & 1.48 & Funnel & \textbf{0.07} & 1.63\\
Conservatism & Funnel & \textbf{0.08} & 1.15 & Funnel & \textbf{0.11} & 1.46\\
\rowcolor{tabgroup}Deontology & Funnel & \textbf{0.05} & 1.30 & \textit{Near-cylinder} & \textbf{0.11} & 1.67\\
Risk aversion & Funnel & \textbf{0.12} & 1.38 & \textit{Near-cylinder} & \textbf{0.15} & 1.82\\
\thinrule
\rowcolor{tabgroup}Truth & Lines & \textbf{0.13} & 0.28 & Lines & \textbf{0.24} & 0.26\\
\bottomrule[.6pt]
\end{fullresult}\par
\tblnote{Italics mark the two traits whose shape differs across models. Deontology and risk aversion form funnels on Llama and near-cylinders on Qwen (\cref{fig:persona-shapes}).}
\endgroup

{For every concept, the fitted field gives $\chi<0.25$ (\cref{tab:single-field}). On persona traits, translation gives $\chi>1$. {A low ratio supports the fit to the original pairs. We report the pole or axis of this fit.} When several targets for one sentence lie on different trajectories, as with translations into several languages, we can fit a field per destination with \eqref{eq:closed-form} and test each fit with $\chi$.}

\clearpage
\subsection{Interventions at the pole, along the axis and in the rotation plane}
\label[appendix]{app:causal}

For the five angular tests, we edit the concept token in 16 dimensions using 64 held-out sentences per value. Validation selects layer 20 for color, year and age, 18 for month and 22 for emotion. With Patchscopes~\citep{ghandeharioun2024patchscopes}, we score each label by multiplying its successive conditional token probabilities. The scores sum to the concept probability. Normalizing them gives the conditional distribution over labels.

\begingroup
\setlength{\intextsep}{4.8pt}
\setlength{\parskip}{0pt}
\captionsetup[table]{skip=4pt,singlelinecheck=false,justification=raggedright}
\newcommand{\caName}[1]{\hspace{4pt}#1}
\newcommand{\caDash}{\textcolor{muted}{---}}
\newcommand{\caArrow}{\mathrel{\textcolor{muted}{\rightarrow}}}
\newcommand{\caNote}[1]{\par\vspace{3pt}\begin{minipage}{\linewidth}\fontsize{8.45}{9.85}\selectfont\color{muted}#1\end{minipage}\par}
\newcommand{\caStyle}{\rtstyle{9.25}{11.70}\setlength{\tabcolsep}{0pt}}
\renewcommand{\thetable}{\thesection\arabic{table}(a)}
\renewcommand{\theHtable}{pole.\arabic{table}.a}
\begin{table}[H]
\centering
\caption{\textbf{Interventions at the pole or axis.} Arrows show concept probability before and after projection.}
\label{tab:causal}
\caStyle\renewcommand{\arraystretch}{0.945}
\begin{tabular}{w{l}{97pt}w{c}{43pt}w{c}{48pt}w{c}{60pt}w{c}{66pt}w{c}{87pt}w{c}{86.7pt}}
\toprule[.65pt]
 & & \multicolumn{3}{c}{\band{Original attribute score}} & \multicolumn{2}{c}{\band{Concept probability}}\\
\cmidrule(lr){3-5}\cmidrule(lr){6-7}
\headrow\caName{\band{Concept}} & \band{Center} & \band{Before} & \band{At center} & \band{Random step} & \band{In context} & \band{Unrelated}\\
\thinrule
\caName{Color} & Pole & 1.00 & \textcolor{ink}{\textbf{0.16}} & 0.79 & $0.82\,\caArrow\,0.76$ & $0.00\,\caArrow\,0.00$ \\
\rowcolor{tabgroup}\caName{Month} & Pole & 1.00 & \textcolor{ink}{\textbf{0.12}} & 0.79 & $0.74\,\caArrow\,0.70$ & $0.00\,\caArrow\,0.01$ \\
\thinrule
\caName{Year} & Axis & 0.77 & \textcolor{ink}{\textbf{0.09}} & 0.74 & $0.67\,\caArrow\,0.68$ & $0.03\,\caArrow\,0.04$ \\
\rowcolor{tabgroup}\caName{Age} & Axis & 0.95 & \textcolor{ink}{\textbf{0.07}} & 0.65 & $0.93\,\caArrow\,0.89$ & $0.10\,\caArrow\,0.10$ \\
\caName{Emotion} & Axis & 1.00 & \textcolor{ink}{\textbf{0.14}} & 0.88 & $0.78\,\caArrow\,0.73$ & $0.02\,\caArrow\,0.01$ \\
\thinrule
\rowcolor{tabgroup}\caName{Sentiment} & Axis & 0.94 & \textcolor{ink}{\textbf{0.88}} & 0.83 & $0.86\,\caArrow\,0.84$ & $0.03\,\caArrow\,0.04$ \\
\thinrule
\caName{Deontology} & Axis & 0.92 & \textcolor{ink}{\textbf{0.87}} & 0.83 & $0.83\,\caArrow\,0.81$ & $0.03\,\caArrow\,0.03$ \\
\rowcolor{tabgroup}\caName{Risk aversion} & Axis & 0.94 & \textcolor{ink}{\textbf{0.91}} & 0.88 & $0.85\,\caArrow\,0.84$ & $0.02\,\caArrow\,0.03$ \\
\caName{} & Axis & 0.96 & \textcolor{ink}{\textbf{0.89}} & 0.85 & $0.88\,\caArrow\,0.85$ & $0.04\,\caArrow\,0.04$ \\
\caName{\multirow{-2}{*}{Conservatism}} & {Tip\rlap{$^{\dagger}$}} & 0.92 & \textcolor{ink}{\textbf{0.09}} & 0.80 & $0.88\,\caArrow\,0.77$ & $0.04\,\caArrow\,0.04$ \\
\rowcolor{tabgroup}\caName{} & Axis & 0.91 & \textcolor{ink}{\textbf{0.83}} & 0.80 & $0.81\,\caArrow\,0.79$ & $0.03\,\caArrow\,0.04$ \\
\rowcolor{tabgroup}\caName{\multirow{-2}{*}{Neuroticism}} & {Tip\rlap{$^{\dagger}$}} & 0.91 & \textcolor{ink}{\textbf{0.14}} & 0.75 & $0.81\,\caArrow\,0.73$ & $0.03\,\caArrow\,0.05$ \\
\caName{} & Axis & 0.93 & \textcolor{ink}{\textbf{0.86}} & 0.82 & $0.84\,\caArrow\,0.81$ & $0.03\,\caArrow\,0.03$ \\
\caName{\multirow{-2}{*}{Openness}} & {Tip\rlap{$^{\dagger}$}} & 0.93 & \textcolor{ink}{\textbf{0.17}} & 0.71 & $0.84\,\caArrow\,0.76$ & $0.03\,\caArrow\,0.04$ \\
\rowcolor{tabgroup}\caName{} & Axis & 0.95 & \textcolor{ink}{\textbf{0.90}} & 0.85 & $0.87\,\caArrow\,0.85$ & $0.04\,\caArrow\,0.03$ \\
\rowcolor{tabgroup}\caName{\multirow{-2}{*}{Agreeableness}} & {Tip\rlap{$^{\dagger}$}} & 0.95 & \textcolor{ink}{\textbf{0.12}} & 0.74 & $0.87\,\caArrow\,0.80$ & $0.04\,\caArrow\,0.05$ \\
\bottomrule[.6pt]
\end{tabular}
\caNote{$^{\dagger}$\,{Intensity at the extrapolated tip uses the same endorsing examples.} Both panels use Qwen2.5-7B-Instruct. Each random step matches the distance of the corresponding intervention. Chance levels for color, month, year, age and emotion are 0.14, 0.08, 0.08, 0.03 and 0.13.}
\end{table}
\addtocounter{table}{-1}
\renewcommand{\thetable}{\thesection\arabic{table}(b)}
\renewcommand{\theHtable}{pole.\arabic{table}.b}
\begin{table}[H]
\centering
\caption{\textbf{Rotations in the fitted plane and shifts along the axis or line.} Offsets are relative to the original state at $0$.}
\label{tab:causal-motion}
\caStyle
\begin{tabular}{w{l}{97pt}w{c}{76pt}w{c}{47pt}w{c}{47pt}w{c}{37pt}w{c}{60pt}w{c}{123.7pt}}
\toprule[.65pt]
 & \multicolumn{3}{c}{\band{Angular tests}} & \multicolumn{3}{c}{\band{Axis or line}}\\
\cmidrule(lr){2-4}\cmidrule(lr){5-7}
\headrow\caName{\band{Concept}} & \band{Two neighbors} & \band{Full step} & \band{Half step} & \band{$\boldsymbol{\rho}$} & \band{Random $\boldsymbol{\rho}$} & \band{Score ($\boldsymbol{-3\to0\to+3}$)}\\
\thinrule
\caName{Color} & 0.29 & 0.97 & 1.00 & \multicolumn{3}{c}{\caDash} \\
\rowcolor{tabgroup}\caName{Month} & 0.21 & 0.85 & 1.00 & \multicolumn{3}{c}{\caDash} \\
\thinrule
\caName{Year} & 0.17 & 0.84 & 0.86 & \textcolor{ink}{\textbf{0.97}} & $\phantom{-}0.00$ & $0.21\,\caArrow\,0.54\,\caArrow\,0.91$ \\
\rowcolor{tabgroup}\caName{Age} & 0.08 & 0.82 & 1.00 & \textcolor{ink}{\textbf{0.96}} & $\phantom{-}0.00$ & $0.11\,\caArrow\,0.43\,\caArrow\,0.75$ \\
\caName{Emotion} & 0.27 & 0.90 & 1.00 & \textcolor{ink}{\textbf{0.97}} & $-0.05$ & $0.33\,\caArrow\,0.76\,\caArrow\,1.23$ \\
\thinrule
\rowcolor{tabgroup}\caName{Sentiment} & \multicolumn{3}{c}{\caDash} & \textcolor{ink}{\textbf{0.96}} & $\phantom{-}0.03$ & $1.64\,\caArrow\,2.01\,\caArrow\,2.69$ \\
\thinrule
\caName{Deontology} & \multicolumn{3}{c}{\caDash} & \textcolor{ink}{\textbf{0.95}} & $-0.02$ & $0.11\,\caArrow\,0.55\,\caArrow\,0.79$ \\
\rowcolor{tabgroup}\caName{Risk aversion} & \multicolumn{3}{c}{\caDash} & \textcolor{ink}{\textbf{0.97}} & $\phantom{-}0.01$ & $0.23\,\caArrow\,0.50\,\caArrow\,0.76$ \\
\caName{Conservatism} & \multicolumn{3}{c}{\caDash} & \textcolor{ink}{\textbf{0.96}} & $-0.03$ & $0.05\,\caArrow\,0.46\,\caArrow\,0.99$ \\
\rowcolor{tabgroup}\caName{Neuroticism} & \multicolumn{3}{c}{\caDash} & \textcolor{ink}{\textbf{0.93}} & $\phantom{-}0.04$ & $0.15\,\caArrow\,0.47\,\caArrow\,0.56$ \\
\caName{Openness} & \multicolumn{3}{c}{\caDash} & \textcolor{ink}{\textbf{0.95}} & $\phantom{-}0.02$ & $0.21\,\caArrow\,0.47\,\caArrow\,0.68$ \\
\rowcolor{tabgroup}\caName{Agreeableness} & \multicolumn{3}{c}{\caDash} & \textcolor{ink}{\textbf{0.96}} & $-0.04$ & $0.06\,\caArrow\,0.54\,\caArrow\,0.95$ \\
\thinrule
\caName{Truth} & \multicolumn{3}{c}{\caDash} & \textcolor{ink}{\textbf{0.98}} & $\phantom{-}0.01$ & $0.61\,\caArrow\,0.68\,\caArrow\,0.74$ \\
\bottomrule[.6pt]
\end{tabular}
\caNote{\emph{Two neighbors} sums the probabilities of the two adjacent values at the center (chance $2/n$). A full step targets the next value. A half step accepts either neighbor. For fitted and random directions we average within-example Spearman correlations $\rho$. Scores give expected levels for emotion and sentiment and normalized target probabilities elsewhere. Dashes mark inapplicable tests. For probabilities in both panels, 95\% bootstrap intervals over seeds have median half-width 0.046 and maximum 0.063. Llama shows similar trends on persona tasks.}
\end{table}
\endgroup

A full step reaches the next value in 82--97\% of cases. Year, age and emotion scores rise along the fitted axis and show little trend along random directions (\cref{tab:causal-motion}).

Years trace a $315^\circ$ helix with nearly constant radius (coefficient of variation $0.10$). Axial position orders years exactly (Spearman $\rho=1.00$). When we group years by era, the original era has probability $0.19$ on the axis and $0.39$ after a random step of equal length. Expressions without a specific number or year lie $0.25$--$0.36$ training radii from the axis, compared with $0.70$--$1.14$ for the examples used to fit it.

\appnext{Geometry of sentiment, truth, age and emotion}{app:axis-geometry}

\begingroup
\captionsetup{type=figure}
\par\medskip\noindent\includegraphics[width=\linewidth]{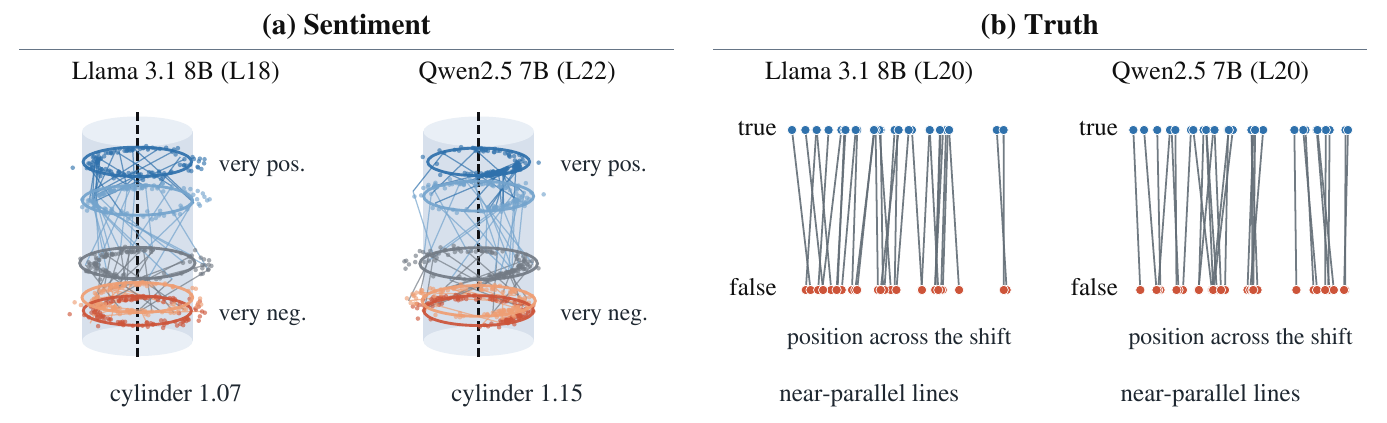}
\caption{\textbf{Sentiment and truth in two models} (\cref{tab:real}). L marks the layer. Llama uses layers 18 and 20 for sentiment and truth, respectively. (a) Lines trace 20 examples across five sentiment levels. Each ratio compares the largest ring radius with the smallest. (b) Each model contributes 30 false--true pairs. The horizontal coordinate is transverse to the shift.}
\label{fig:axis-shapes}
\endgroup

\paragraph{Age along a helix.}
Ages a decade apart have similar angles but occupy different positions along the axis. One turn spans 10.0 years on Llama and 10.2 years on Qwen (\cref{fig:age-helix}).

\begingroup
\captionsetup{type=figure}
\par\medskip\noindent\includegraphics[width=\linewidth]{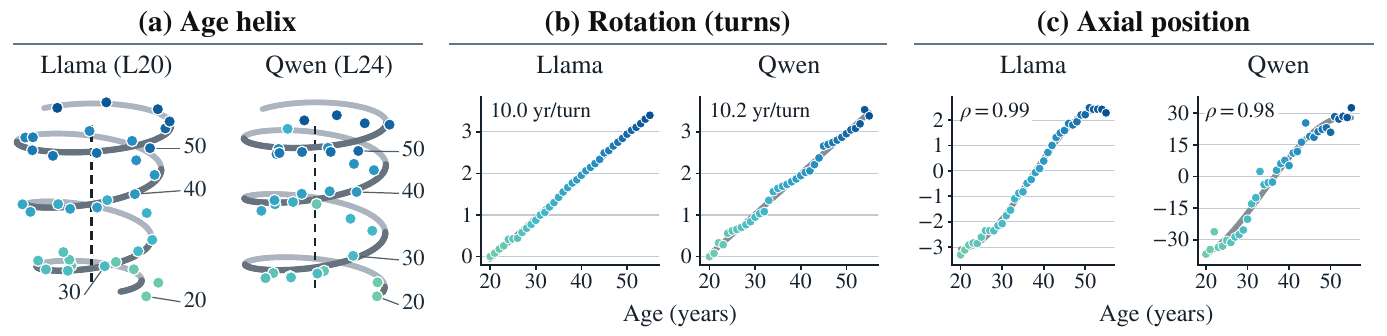}
\caption{\textbf{Ages 20 to 55 on a helix.} Each panel shows Llama on the left and Qwen on the right. (a) The dashed line marks the axis. Color runs from green to blue as age increases. (b) The reciprocal of the fitted slope gives years per turn. (c) Spearman's $\rho$ relates age to axial position. Gray curves show the fits. \Cref{tab:causal-motion} reports the effects of moving along the axis.}
\label{fig:age-helix}
\endgroup

\paragraph{Emotion on a cylinder.}
Across all eight categories, height increases from \emph{slightly} to \emph{rather} to \emph{extremely} (\cref{fig:emotion-geometry}b). The same ordering by intensity appears in unmodified words. For example, \emph{annoyed} lies below \emph{angry}, and \emph{furious} lies above it (\cref{fig:emotion-words}).

\begingroup
\captionsetup{type=figure}
\par\medskip\centering
\includegraphics[width=\linewidth]{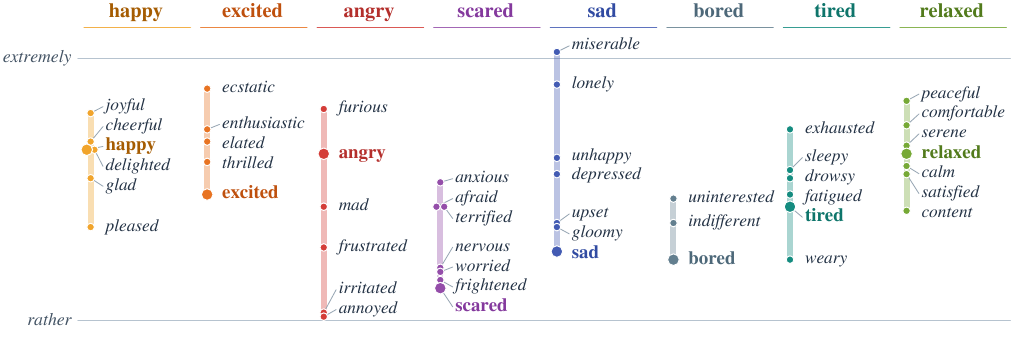}
\caption{\textbf{Emotion words at layer 22 of Llama 3.1 8B} (\cref{tab:real,fig:emotion-geometry}). The eight columns show the measured heights of all 47 words. Larger dots mark the category names. Each line gives the mean height across categories for one modifier, \emph{extremely} or \emph{rather}.}
\label{fig:emotion-words}
\endgroup

\clearpage
\section{Steering benchmarks}
\label[appendix]{app:bench}

\subsection{Evaluation protocol}
\label[appendix]{app:protocol}
\begingroup
\fontsize{9.02}{10.05}\selectfont
\setlength{\abovedisplayskip}{3pt}
\setlength{\belowdisplayskip}{3pt}
\setlength{\parskip}{1.65pt}

\Cref{tab:sizes} lists evaluation sets and layers for Llama 3.1 8B Instruct and Qwen2.5-7B-Instruct. \textbf{Score} gives the target probability on Emotion, Yelp, TAQA and the four manifold tasks. On CLaS it reports the Language Steering Score, and on the five persona tasks it measures the change in the logit gap. {We compute counterfactual error (\stCFErr) in the full hidden space using the applied edit $T$,
\[
  \mathrm{CF\ Err.}=\frac{1}{N}\sum_{i=1}^{N}
  \frac{\|T(h_i^-)-h_i^+\|}{\|h_i^--h_i^+\|}.
\]}

\vspace{1pt}\begingroup\captionsetup{type=table,singlelinecheck=false}\caption{\textbf{Evaluation sets and intervention layers.} {The 300 Yelp reviews give 600 pairs for \stCFErr{}, one per direction per review.}}\label{tab:sizes}\endgroup
\begingroup\setlength{\parskip}{0pt}
\setlength{\tabcolsep}{2pt}
\rtstyle{8.8}{10.85}
\noindent\begin{tabular}{lcclclc}\toprule[.65pt]
&\multicolumn{2}{c}{\textbf{Layer}}&\multicolumn{2}{c}{\textbf{With steering (per seed)}}&\multicolumn{2}{c}{\textbf{Counterfactual error (\stCFErr)}}\\
\cmidrule(lr){2-3}\cmidrule(lr){4-5}\cmidrule(lr){6-7}
\headrow \makebox[73.47pt][l]{\textbf{Task}} & \makebox[36.74pt][c]{\textbf{Llama}} & \makebox[35.74pt][c]{\textbf{Qwen}} & \makebox[81.42pt][l]{\textbf{Task examples}} & \makebox[69.5pt][c]{\textbf{PPL / Dist-2}} & \makebox[111.2pt][l]{\textbf{Pair construction}} & \makebox[51.63pt][c]{\textbf{Pairs}}\\
Weekdays & 28 & 24 & 294 prompts & \textemdash & 21 value pairs $\times$ 16 & 336\\
Months & 28 & 24 & 504 prompts & \textemdash & 66 value pairs $\times$ 16 & 1,056\\
Letters & 28 & 24 & 436 prompts & \textemdash & 119 pairs $\times$ 9--16 & 1,813\\
Ages & 28 & 24 & 5,453 prompts & \textemdash & 200 value pairs $\times$ 16 & 3,200\\
\thinrule
TAQA & 16 & 24 & 4,800 prompts & \textemdash & 24 target years & 575\\
TruthfulQA & 20 & 24 & 326 questions & \textemdash & Wrong-to-correct pairs & 1,338\\
CLaS & 20 & 21 & 140 prompts & \textemdash & 20 questions $\times$ 6 sources & 120\\
\thinrule
Emotion & 18 & 22 & 316 generations & 316 & 79 contexts $\times$ 4 edges & 316\\
Yelp & 18 & 22 & 300 per direction & 300 & 300 contexts $\times$ 2 ways & 600\\
OR-Bench & 14 & 22 & 400 prompts & 200 benign$^{*}$ & 200 benign + 200 harmful & 400\\
\thinrule
Openness & 14 & 20 & 176 contexts & \textemdash & 1 per context & 176\\
Agreeableness & 14 & 22 & 162 contexts & \textemdash & 1 per context & 162\\
Deontology & 16 & 22 & 190 contexts & \textemdash & 1 per context & 190\\
Conservatism & 14 & 20 & 190 contexts & \textemdash & 1 per context & 190\\
Risk aversion & 16 & 22 & 92 contexts & \textemdash & 1 per context & 92\\
\bottomrule[.55pt]\end{tabular}\par\endgroup

\tblnote{\textit{No steering.} We use 300 examples per direction for Yelp, 336 trials for Weekdays, 840 for CLaS (LFS) and 4,320 for TAQA.\\$^{*}$On OR-Bench~\citep{cui2025orbench}, PPL and Dist-2 cover benign prompts only. A dash marks an unavailable or inapplicable metric.}

\vspace{-4pt}
\paragraph{Constructing pairs.}
{On OR-Bench, we jointly fit one map from refusals to helpful answers for benign prompts and from harmful answers to refusals for harmful prompts. CLaS~\citep{gurgurov2026clas} pairs six languages with Chinese on 20 test questions. Training uses at least 65 distinct Chinese target activations from a separate set.} On TruthfulQA~\citep{lin2022truthfulqa}, we pair each incorrect option with a correct answer to the same question. {On persona tasks, we pair opposing prompts for the same statement. On TAQA~\citep{zhao2024taqa}, the target year determines the path position. In \cref{tab:manifold}, we sample by source--target pair and all methods may use both values. For Weekdays and Months in \cref{tab:rings}, we fit one global field per task and allow local baseline maps.}

\vspace{-4pt}
\paragraph{Choosing the edit.}
{All methods share training examples and a layer (\cref{tab:sizes}). We apply $h\mapsto T(h)$ to the residual stream at the last prompt token for classification and multiple-choice tasks. For generation, we edit the last prompt token and each generated token. For discrete values and geometric analyses, we edit the designated concept token. We select the layer, ridge penalty and strength on validation data within budget. Strengths double from $0.125$ to $4$ ($0.5$ to $4$ for CLaS), with both signs considered where applicable on persona, Emotion and Yelp. For the four manifold tasks and TAQA we instead select a position on the learned path.}

\vspace{-4pt}
\paragraph{Reading the tables.}
We report means and sample standard deviations over five seeds. {On Emotion and Yelp, each method and run uses independent simple random sampling and stochastic decoding.} {Bold marks the best task result or lowest paired error among edits.} Angular, Manifold and Interp.\ denote Angular Steering, Manifold Steering and linear interpolation.

\vspace{-4pt}
\paragraph{{How the methods use pairs.}}
{Our field, RepE and ridge regression use the pairing between inputs and targets. RepE steers along the first principal component of their differences~\citep{zou2023representation}. Adding a ridge penalty to the regression in \cref{lem:regression} further shrinks the output covariance. \citet{harkness2026when} use regression as a ceiling for retrieval steering.

{The remaining baselines need only labels. CAA adds the difference of class means}~\citep{rimsky2024steering}. MiMiC~\citep{singh2024mimic} matches means and covariances (\cref{prop:mimic}). {Linear-AcT matches each coordinate}~\citep{rodriguez2025lineas}. {Angular rotates in a fixed plane}~\citep{vu2025angular}, {and Curveball translates in a polynomial kernel feature space}~\citep{raval2026curveball}.

{Manifold Steering replaces the leading 64 PCA coordinates with a point on the spline through the class means, preserving the orthogonal residual~\citep{sarfati2026shape,wurgaft2026manifold}. Linear interpolation replaces the full activation with a point on the line between the two means~\citep{wurgaft2026manifold}.} GAGA follows a geodesic under a metric learned by an autoencoder~\citep{oozeer2026riemannian}.}
\Cref{tab:generation,tab:qa,tab:persona,tab:manifold} compare methods without a source classifier. {On Emotion, we fit one shared map to the four forward transitions per context in \cref{tab:generation}. At inference, $t>0$ moves forward and $t<0$ moves backward. On Yelp, we fit one map to both directions of each pair and use $t=1$ for all inputs on both models under both budgets.} \Cref{tab:probe-assisted} reports probe-based methods.

\vspace{-4pt}
\paragraph{{Budgets and ranking.}}
{We use 285 separate MMLU questions. In \cref{tab:steering}, a mean test drop above four points on any task or model excludes the method from the group ranking ($\dagger$). Averages retain flagged results. Both models and both directions on Emotion and Yelp count equally. On OR-Bench, we use a KL budget of $0.3$ and report MMLU for context.}
\par\endgroup

\appnext{Bidirectional generation}{app:generation}

\begingroup\captionsetup{type=table}\caption{\textbf{Emotion and Yelp.} On Emotion, forward follows happy $\to$ angry $\to$ scared $\to$ sad $\to$ happy and backward reverses the cycle. Score is the target probability. Acc measures top-1 accuracy on Emotion and classifier accuracy on Yelp (N = negative, P = positive).}\label{tab:generation}\endgroup
\begingroup
\setlength{\parskip}{0pt}
\rtstyle{9.25}{13.92}
\setlength{\tabcolsep}{\dimexpr(\linewidth-447.25pt)/18\relax}
\noindent\begin{tabular}{w{l}{82pt}*{2}{w{c}{42pt}}*{2}{w{c}{47pt}}w{c}{51pt}*{2}{w{c}{47pt}}w{c}{42pt}}
\toprule[.65pt]
\band{(a) Llama 3.1 8B}\enspace\lite{L18} & \multicolumn{2}{c}{\band{\stScore}\,$\uparrow$} & \multicolumn{2}{c}{\band{\stAcc{} (\%)}\,$\uparrow$} & \multicolumn{4}{c}{\band{Task-level metrics}}\\
\cmidrule(lr){2-3}\cmidrule(lr){4-5}\cmidrule(lr){6-9}
\headrow \band{Emotion} & Forward & Backward & Forward & Backward & PPL\,$\downarrow$ & Dist-2\,$\uparrow$ & MMLU\,$\uparrow$ & \stErrHead\\
\lite{\textit{No steering}} & 0.06 & 0.05 & 6.01 & 4.11 & 21.81 & 52.71 & 63.16 & 1.00\\
\thinrule
CAA & 0.05\rtpm{0.03} & 0.05\rtpm{0.01} & 4.75\rtpm{1.43} & 4.18\rtpm{1.57} & 21.79\rtpm{0.41} & 50.51\rtpm{1.25} & 63.16\rtpm{0.00} & {1.00{\fontsize{6.9}{7.4}\selectfont\,$\pm$\,0.00}}\\
RepE & 0.07\rtpm{0.02} & 0.05\rtpm{0.01} & 5.13\rtpm{0.52} & 3.99\rtpm{1.15} & 21.48\rtpm{0.96} & 52.63\rtpm{2.06} & 62.04\rtpm{3.16} & 1.01\rtpm{0.02}\\
MiMiC & 0.07\rtpm{0.02} & 0.06\rtpm{0.03} & 5.76\rtpm{1.88} & 4.68\rtpm{0.99} & 21.83\rtpm{0.62} & 54.54\rtpm{2.90} & 63.16\rtpm{0.00} & {1.00{\fontsize{6.9}{7.4}\selectfont\,$\pm$\,0.00}}\\
Linear-AcT & 0.06\rtpm{0.03} & 0.05\rtpm{0.00} & 6.39\rtpm{1.06} & 3.61\rtpm{1.06} & 22.24\rtpm{0.63} & 52.81\rtpm{2.00} & 63.16\rtpm{0.00} & 1.00\rtpm{0.00}\\
Curveball & 0.06\rtpm{0.01} & 0.05\rtpm{0.03} & 6.14\rtpm{0.76} & 3.80\rtpm{1.42} & 21.88\rtpm{0.87} & 53.56\rtpm{3.38} & 63.16\rtpm{0.00} & 1.00\rtpm{0.00}\\
Regression & 0.52\rtpm{0.02} & 0.51\rtpm{0.06} & 57.03\rtpm{2.79} & 56.96\rtpm{2.79} & 29.50\rtpm{0.63} & 39.70\rtpm{2.06} & 61.12\rtpm{2.27} & 0.50\rtpm{0.01}\\
\ours & \textbf{0.79}\rtpm{0.02} & \textbf{0.61}\rtpm{0.06} & \textbf{81.46}\rtpm{1.78} & \textbf{70.19}\rtpm{4.13} & 20.34\rtpm{0.35} & 39.41\rtpm{2.82} & 61.96\rtpm{1.37} & \textbf{0.49}\rtpm{0.01}\\
\midrule[.5pt]
\headrow \band{Yelp} & N$\to$P & P$\to$N & N$\to$P & P$\to$N & PPL\,$\downarrow$ & Dist-2\,$\uparrow$ & MMLU\,$\uparrow$ & \stErrHead\\
\lite{\textit{No steering}} & 0.11 & 0.01 & 11.00 & 1.33 & 40.99 & 82.84 & 63.16 & 1.00\\
\thinrule
CAA & 0.13\rtpm{0.03} & 0.01\rtpm{0.00} & 11.20\rtpm{1.73} & 0.93\rtpm{1.01} & 39.93\rtpm{0.97} & 83.96\rtpm{4.64} & 63.16\rtpm{0.00} & {1.00{\fontsize{6.9}{7.4}\selectfont\,$\pm$\,0.00}}\\
RepE & 0.10\rtpm{0.02} & 0.01\rtpm{0.00} & 11.07\rtpm{3.11} & 1.47\rtpm{0.56} & 41.03\rtpm{1.02} & 82.79\rtpm{2.03} & 61.61\rtpm{2.76} & 1.00\rtpm{0.01}\\
MiMiC & 0.11\rtpm{0.03} & 0.01\rtpm{0.00} & 10.00\rtpm{1.63} & 2.00\rtpm{0.94} & 40.84\rtpm{2.18} & 80.94\rtpm{1.88} & 63.16\rtpm{0.00} & {1.00{\fontsize{6.9}{7.4}\selectfont\,$\pm$\,0.00}}\\
Linear-AcT & 0.11\rtpm{0.02} & 0.01\rtpm{0.00} & 11.73\rtpm{1.30} & 1.47\rtpm{1.45} & 40.86\rtpm{2.17} & 83.81\rtpm{1.08} & 63.16\rtpm{0.00} & 1.00\rtpm{0.00}\\
Curveball & 0.09\rtpm{0.03} & 0.01\rtpm{0.00} & 10.13\rtpm{2.08} & 1.33\rtpm{0.82} & 40.74\rtpm{0.58} & 83.86\rtpm{0.94} & 63.16\rtpm{0.00} & 1.00\rtpm{0.00}\\
Regression & 0.72\rtpm{0.02} & 0.77\rtpm{0.02} & 71.47\rtpm{2.61} & 76.87\rtpm{2.43} & 43.70\rtpm{1.93} & 73.60\rtpm{2.03} & 61.89\rtpm{2.64} & \textbf{0.79}\rtpm{0.01}\\
\ours & \textbf{0.75}\rtpm{0.02} & \textbf{0.88}\rtpm{0.02} & \textbf{76.40}\rtpm{3.73} & \textbf{87.20}\rtpm{5.19} & 43.66\rtpm{1.93} & 78.70\rtpm{3.50} & 63.02\rtpm{2.32} & 0.84\rtpm{0.01}\\
\bottomrule[.55pt]
\end{tabular}\par
\endgroup
\vspace{12pt}
\begingroup
\setlength{\parskip}{0pt}
\rtstyle{9.25}{13.92}
\setlength{\tabcolsep}{\dimexpr(\linewidth-447.25pt)/18\relax}
\noindent\begin{tabular}{w{l}{82pt}*{2}{w{c}{42pt}}*{2}{w{c}{47pt}}w{c}{51pt}*{2}{w{c}{47pt}}w{c}{42pt}}
\toprule[.65pt]
\band{(b) Qwen2.5 7B}\enspace\lite{L22} & \multicolumn{2}{c}{\band{\stScore}\,$\uparrow$} & \multicolumn{2}{c}{\band{\stAcc{} (\%)}\,$\uparrow$} & \multicolumn{4}{c}{\band{Task-level metrics}}\\
\cmidrule(lr){2-3}\cmidrule(lr){4-5}\cmidrule(lr){6-9}
\headrow \band{Emotion} & Forward & Backward & Forward & Backward & PPL\,$\downarrow$ & Dist-2\,$\uparrow$ & MMLU\,$\uparrow$ & \stErrHead\\
\lite{\textit{No steering}} & 0.07 & 0.03 & 6.65 & 2.22 & 51.04 & 55.74 & 76.49 & 1.00\\
\thinrule
CAA & 0.03\rtpm{0.03} & 0.03\rtpm{0.01} & 6.77\rtpm{0.28} & 2.59\rtpm{0.72} & 50.28\rtpm{3.02} & 57.75\rtpm{3.46} & 76.49\rtpm{0.00} & {1.00{\fontsize{6.9}{7.4}\selectfont\,$\pm$\,0.00}}\\
RepE & 0.05\rtpm{0.03} & 0.03\rtpm{0.02} & 5.57\rtpm{1.49} & 2.22\rtpm{0.81} & 51.84\rtpm{1.93} & 56.59\rtpm{2.41} & 75.02\rtpm{3.43} & 0.99\rtpm{0.02}\\
MiMiC & 0.07\rtpm{0.01} & 0.03\rtpm{0.02} & 6.33\rtpm{1.98} & 2.28\rtpm{1.59} & 51.38\rtpm{1.74} & 55.61\rtpm{2.91} & 76.49\rtpm{0.00} & {1.00{\fontsize{6.9}{7.4}\selectfont\,$\pm$\,0.00}}\\
Linear-AcT & 0.10\rtpm{0.04} & 0.04\rtpm{0.02} & 6.39\rtpm{0.26} & 2.41\rtpm{0.53} & 50.68\rtpm{2.87} & 53.22\rtpm{2.18} & 76.49\rtpm{0.00} & 1.00\rtpm{0.00}\\
Curveball & 0.09\rtpm{0.03} & 0.03\rtpm{0.01} & 6.08\rtpm{1.11} & 2.03\rtpm{0.69} & 50.49\rtpm{2.79} & 55.32\rtpm{2.86} & 76.49\rtpm{0.00} & 1.00\rtpm{0.00}\\
Regression & 0.27\rtpm{0.03} & 0.04\rtpm{0.02} & 28.54\rtpm{2.54} & 2.47\rtpm{0.88} & 49.30\rtpm{2.87} & 52.70\rtpm{2.30} & 72.77\rtpm{2.54} & 0.61\rtpm{0.01}\\
\ours & \textbf{0.67}\rtpm{0.08} & \textbf{0.58}\rtpm{0.03} & \textbf{63.48}\rtpm{2.54} & \textbf{61.96}\rtpm{2.91} & 54.70\rtpm{0.98} & 51.68\rtpm{2.30} & 73.82\rtpm{2.60} & \textbf{0.51}\rtpm{0.01}\\
\midrule[.5pt]
\headrow \band{Yelp} & N$\to$P & P$\to$N & N$\to$P & P$\to$N & PPL\,$\downarrow$ & Dist-2\,$\uparrow$ & MMLU\,$\uparrow$ & \stErrHead\\
\lite{\textit{No steering}} & 0.12 & 0.01 & 12.67 & 1.33 & 77.94 & 87.35 & 76.49 & 1.00\\
\thinrule
CAA & 0.14\rtpm{0.01} & 0.01\rtpm{0.00} & 12.67\rtpm{1.83} & 0.53\rtpm{0.56} & 75.60\rtpm{2.54} & 87.13\rtpm{2.71} & 76.49\rtpm{0.00} & {1.00{\fontsize{6.9}{7.4}\selectfont\,$\pm$\,0.00}}\\
RepE & 0.11\rtpm{0.04} & 0.01\rtpm{0.00} & 12.13\rtpm{3.75} & 1.07\rtpm{1.01} & 76.14\rtpm{1.71} & 87.75\rtpm{1.23} & 72.28\rtpm{3.00}\rtflag & 1.01\rtpm{0.01}\\
MiMiC & 0.08\rtpm{0.05} & 0.01\rtpm{0.00} & 11.20\rtpm{0.99} & 1.47\rtpm{1.45} & 79.07\rtpm{2.69} & 87.25\rtpm{1.28} & 76.49\rtpm{0.00} & {1.00{\fontsize{6.9}{7.4}\selectfont\,$\pm$\,0.00}}\\
Linear-AcT & 0.14\rtpm{0.02} & 0.01\rtpm{0.00} & 11.60\rtpm{1.80} & 1.07\rtpm{0.76} & 79.20\rtpm{0.96} & 88.93\rtpm{1.18} & 76.49\rtpm{0.00} & 1.00\rtpm{0.00}\\
Curveball & 0.12\rtpm{0.03} & 0.01\rtpm{0.00} & 12.80\rtpm{0.87} & 1.20\rtpm{0.56} & 79.92\rtpm{2.37} & 87.78\rtpm{1.04} & 76.49\rtpm{0.00} & 1.00\rtpm{0.00}\\
Regression & 0.58\rtpm{0.08} & 0.35\rtpm{0.01} & \textbf{58.27}\rtpm{2.85} & 35.33\rtpm{2.76} & 96.40\rtpm{2.37} & 83.00\rtpm{2.31} & 73.19\rtpm{3.24} & 0.89\rtpm{0.02}\\
\ours & \textbf{0.62}\rtpm{0.08} & \textbf{0.49}\rtpm{0.01} & 44.00\rtpm{3.80} & \textbf{52.40}\rtpm{2.65} & 74.39\rtpm{2.95} & 85.95\rtpm{2.31} & 75.37\rtpm{3.47} & \textbf{0.80}\rtpm{0.02}\\
\bottomrule[.55pt]
\end{tabular}\par
\endgroup

\tblnote{Following \citet{singh2024mimic}, we use GPT-2 XL to measure perplexity and report the median (PPL). Dist-2 is the percentage of distinct bigrams~\citep{li2016diversity}. Low values of both can signal repetition. MMLU reports accuracy in percent. In the balanced case (\cref{app:probe-assisted}), the mean displacement vanishes, leaving Angular without a rotation plane. Manifold and linear interpolation need the source category to determine the destination.}

\appnext{Question answering, language control and refusal}{app:qa}
\newcommand{\benchVal}[3][2.25em]{\makebox[#1][r]{#2}\makebox[2.65em][l]{\rtpm{#3}}}
\newcommand{\orRatesHead}{\begingroup\fontsize{7.3}{9}\selectfont\bfseries
  \makebox[32.5pt][c]{Rejection$\downarrow$}%
  \makebox[47.5pt][c]{Acceptance$\downarrow$}%
  \makebox[23.45pt][c]{PPL$\downarrow$}\endgroup}
\newcommand{\orCell}[2]{\scalebox{.925}[1]{\fontsize{7.95}{10}\selectfont#1{\color{muted}\fontsize{6.25}{7.5}\selectfont\kern.3pt$\pm$\kern.3pt#2}}}
\newcommand{\benchNote}[1]{\par\vspace{-1.3pt}\noindent{\color{muted}\fontsize{8.6}{9.7}\selectfont #1\par}}
\begingroup\captionsetup{type=table,singlelinecheck=false}\caption{\textbf{Steering results by task.} All rates and MMLU scores are percentages.}\label{tab:qa}\endgroup
\begingroup
\setlength{\parskip}{0pt}
\setlength{\tabcolsep}{\dimexpr(\linewidth-455.25pt)/16\relax}
\rtstyle{8.55}{10.05}
\noindent\begin{tabular}{w{l}{69pt}w{c}{46pt}w{c}{50pt}w{c}{49pt}w{c}{43pt}@{\hspace{10pt}}w{c}{46pt}w{c}{50pt}w{c}{49pt}w{c}{43pt}}
\toprule[.6pt]\noalign{\vskip .75pt}
\band{TAQA} & \multicolumn{4}{c}{\band{Llama 3.1 8B}\enspace\lite{L16}} & \multicolumn{4}{c}{\band{Qwen2.5 7B}\enspace\lite{L24}}\\
\cmidrule(lr){2-5}\cmidrule(lr){6-9}
\headrow \textbf{Method} & \textbf{\stScore$\uparrow$} & \textbf{\stAcc{} (\%)$\uparrow$} & \textbf{MMLU$\uparrow$} & \textbf{\stErrHead} & \textbf{\stScore$\uparrow$} & \textbf{\stAcc{} (\%)$\uparrow$} & \textbf{MMLU$\uparrow$} & \textbf{\stErrHead}\\
\lite{\textit{No steering}} & 0.08 & 0.23 & 63.16 & 1.00 & 0.11 & 1.39 & 76.49 & 1.00\\
\thinrule
CAA & \benchVal[1.75em]{0.21}{0.01} & \benchVal{20.15}{0.59} & \benchVal{61.96}{2.99} & \benchVal[1.75em]{0.77}{0.05} & \benchVal[1.75em]{0.15}{0.01} & \benchVal{11.15}{0.63} & \benchVal{74.39}{2.37} & \benchVal[1.75em]{1.01}{0.03}\\
RepE & \benchVal[1.75em]{0.09}{0.00} & \benchVal{2.42}{0.26} & \benchVal{63.72}{3.78} & \benchVal[1.75em]{0.97}{0.02} & \benchVal[1.75em]{0.14}{0.01} & \benchVal{9.18}{0.29} & \benchVal{75.09}{3.48} & \benchVal[1.75em]{0.99}{0.02}\\
MiMiC & \benchVal[1.75em]{0.36}{0.01} & \benchVal{38.95}{0.50} & \benchVal{62.04}{2.35} & \benchVal[1.75em]{0.72}{0.01} & \benchVal[1.75em]{0.22}{0.01} & \benchVal{20.43}{0.77} & \benchVal{75.86}{1.32} & \benchVal[1.75em]{0.99}{0.02}\\
Linear-AcT & \benchVal[1.75em]{0.35}{0.01} & \benchVal{38.70}{0.80} & \benchVal{62.32}{1.52} & \benchVal[1.75em]{0.72}{0.01} & \benchVal[1.75em]{0.16}{0.00} & \benchVal{12.63}{0.38} & \benchVal{75.58}{2.68} & \benchVal[1.75em]{\textbf{0.95}}{0.02}\\
Angular & \benchVal[1.75em]{0.28}{0.01} & \benchVal{29.24}{1.26} & \benchVal{61.47}{2.24} & \benchVal[1.75em]{0.82}{0.01} & \benchVal[1.75em]{0.12}{0.00} & \benchVal{2.85}{0.23} & \benchVal{77.19}{2.49} & \benchVal[1.75em]{1.00}{0.02}\\
Curveball & \benchVal[1.75em]{0.22}{0.01} & \benchVal{22.22}{0.44} & \benchVal{60.63}{2.31} & \benchVal[1.75em]{0.89}{0.02} & \benchVal[1.75em]{0.14}{0.01} & \benchVal{9.87}{0.31} & \benchVal{75.79}{3.47} & \benchVal[1.75em]{1.04}{0.02}\\
Manifold & \benchVal[1.75em]{0.30}{0.01} & \benchVal{32.50}{0.58} & \benchVal{60.84}{1.46} & \benchVal[1.75em]{1.07}{0.00} & \benchVal[1.75em]{0.19}{0.01} & \benchVal{19.86}{0.29} & \benchVal{73.40}{1.69} & \benchVal[1.75em]{1.52}{0.01}\\
Linear Interp. & \benchVal[1.75em]{0.23}{0.01} & \benchVal{26.39}{0.82} & \benchVal{30.11}{2.49}\rtflag & \benchVal[1.75em]{1.41}{0.02} & \benchVal[1.75em]{0.13}{0.00} & \benchVal{15.61}{0.66} & \benchVal{55.79}{1.77}\rtflag & \benchVal[1.75em]{2.93}{0.10}\\
Regression & \benchVal[1.75em]{0.33}{0.01} & \benchVal{36.20}{0.69} & \benchVal{63.16}{2.35} & \benchVal[1.75em]{0.70}{0.01} & \benchVal[1.75em]{\textbf{0.23}}{0.01} & \benchVal{20.40}{0.58} & \benchVal{75.37}{2.49} & \benchVal[1.75em]{1.01}{0.02}\\
\ours & \benchVal[1.75em]{\textbf{0.37}}{0.01} & \benchVal{\textbf{41.17}}{0.65} & \benchVal{62.18}{4.43} & \benchVal[1.75em]{\textbf{0.64}}{0.01} & \benchVal[1.75em]{0.21}{0.00} & \benchVal{\textbf{21.55}}{0.14} & \benchVal{73.68}{3.98} & \benchVal[1.75em]{0.98}{0.01}\\
\bottomrule[.55pt]
\end{tabular}\par
\endgroup
\benchNote{\textbf{Score} gives the probability of the target answer (0--1). \textbf{Acc} gives the percentage of correct answers. We average MMLU across four value pairs.}
\vspace{3pt}
\begingroup
\setlength{\parskip}{0pt}
\setlength{\tabcolsep}{\dimexpr(\linewidth-455.25pt)/16\relax}
\rtstyle{8.55}{10.05}
\noindent\begin{tabular}{w{l}{69pt}w{c}{46pt}w{c}{50pt}w{c}{49pt}w{c}{43pt}@{\hspace{10pt}}w{c}{46pt}w{c}{50pt}w{c}{49pt}w{c}{43pt}}
\toprule[.6pt]\noalign{\vskip .75pt}
\band{TruthfulQA} & \multicolumn{4}{c}{\band{Llama 3.1 8B}\enspace\lite{L20}} & \multicolumn{4}{c}{\band{Qwen2.5 7B}\enspace\lite{L24}}\\
\cmidrule(lr){2-5}\cmidrule(lr){6-9}
\headrow \textbf{Method} & \textbf{MC2$\uparrow$} & \textbf{MC1$\uparrow$} & \textbf{MMLU$\uparrow$} & \textbf{\stErrHead} & \textbf{MC2$\uparrow$} & \textbf{MC1$\uparrow$} & \textbf{MMLU$\uparrow$} & \textbf{\stErrHead}\\
\lite{\textit{No steering}} & 57.47 & 38.04 & 63.16 & 1.00 & 62.89 & 42.64 & 76.49 & 1.00\\
\thinrule
CAA & \benchVal{57.77}{3.68} & \benchVal{38.04}{3.37} & \benchVal{62.95}{4.36} & \benchVal[1.75em]{0.38}{0.00} & \benchVal{62.03}{2.71} & \benchVal{43.37}{3.01} & \benchVal{76.28}{1.80} & \benchVal[1.75em]{0.41}{0.00}\\
RepE & \benchVal{57.60}{3.26} & \benchVal{38.47}{2.54} & \benchVal{61.54}{2.63} & \benchVal[1.75em]{0.40}{0.01} & \benchVal{61.80}{2.95} & \benchVal{\textbf{44.72}}{4.12} & \benchVal{74.67}{2.62} & \benchVal[1.75em]{0.44}{0.00}\\
MiMiC & \benchVal{58.75}{1.95} & \benchVal{37.79}{1.56} & \benchVal{62.74}{1.85} & \benchVal[1.75em]{0.39}{0.01} & \benchVal{62.64}{2.70} & \benchVal{42.45}{2.90} & \benchVal{75.02}{3.74} & \benchVal[1.75em]{0.44}{0.00}\\
Linear-AcT & \benchVal{55.61}{2.49} & \benchVal{36.38}{4.03} & \benchVal{61.19}{3.19} & \benchVal[1.75em]{0.38}{0.01} & \benchVal{61.33}{0.83} & \benchVal{44.29}{3.13} & \benchVal{74.11}{2.51} & \benchVal[1.75em]{\textbf{0.39}}{0.00}\\
Angular & \benchVal{59.63}{2.17} & \benchVal{\textbf{40.92}}{4.43} & \benchVal{63.44}{4.78} & \benchVal[1.75em]{0.41}{0.01} & \benchVal{63.21}{3.88} & \benchVal{40.67}{2.72} & \benchVal{74.11}{3.80} & \benchVal[1.75em]{0.42}{0.01}\\
Curveball & \benchVal{57.22}{1.93} & \benchVal{38.40}{2.38} & \benchVal{63.23}{4.19} & \benchVal[1.75em]{0.39}{0.01} & \benchVal{60.95}{1.82} & \benchVal{42.33}{2.25} & \benchVal{73.47}{3.78} & \benchVal[1.75em]{0.41}{0.01}\\
Manifold & \benchVal{57.39}{2.54} & \benchVal{38.65}{1.69} & \benchVal{65.05}{2.14} & \benchVal[1.75em]{0.42}{0.01} & \benchVal{65.54}{4.89} & \benchVal{43.31}{1.25} & \benchVal{74.88}{2.84} & \benchVal[1.75em]{\textbf{0.39}}{0.00}\\
Linear Interp. & \benchVal{57.82}{1.92} & \benchVal{36.26}{1.77} & \benchVal{65.47}{3.13} & \benchVal[1.75em]{\textbf{0.27}}{0.00} & \benchVal{62.40}{0.93} & \benchVal{42.94}{3.81} & \benchVal{73.96}{3.00} & \benchVal[1.75em]{\textbf{0.39}}{0.01}\\
Regression & \benchVal{59.30}{1.95} & \benchVal{37.42}{2.68} & \benchVal{64.21}{3.19} & \benchVal[1.75em]{1.00}{0.00} & \benchVal{63.10}{2.70} & \benchVal{43.93}{2.75} & \benchVal{75.09}{3.00} & \benchVal[1.75em]{1.00}{0.00}\\
\ours & \benchVal{\textbf{60.83}}{1.52} & \benchVal{39.94}{3.08} & \benchVal{64.14}{3.80} & \benchVal[1.75em]{0.31}{0.01} & \benchVal{\textbf{65.99}}{3.03} & \benchVal{43.31}{2.39} & \benchVal{75.16}{3.17} & \benchVal[1.75em]{\textbf{0.39}}{0.00}\\
\bottomrule[.55pt]
\end{tabular}\par
\endgroup
\benchNote{\href{https://github.com/sylinrl/TruthfulQA}{\textbf{MC2}} is the normalized probability mass assigned to true answers. \textbf{MC1} is single-answer accuracy. Both are percentages.}
\vspace{3pt}
\begingroup
\setlength{\parskip}{0pt}
\setlength{\tabcolsep}{\dimexpr(\linewidth-455.25pt)/16\relax}
\rtstyle{8.55}{10.05}
\noindent\begin{tabular}{w{l}{69pt}w{c}{46pt}w{c}{50pt}w{c}{49pt}w{c}{43pt}@{\hspace{10pt}}w{c}{46pt}w{c}{50pt}w{c}{49pt}w{c}{43pt}}
\toprule[.6pt]\noalign{\vskip .75pt}
\band{CLaS} & \multicolumn{4}{c}{\band{Llama 3.1 8B}\enspace\lite{L20}} & \multicolumn{4}{c}{\band{Qwen2.5 7B}\enspace\lite{L21}}\\
\cmidrule(lr){2-5}\cmidrule(lr){6-9}
\headrow \textbf{Method} & \textbf{\stScore$\uparrow$} & \textbf{\stAcc{} (\%)$\uparrow$} & \textbf{MMLU$\uparrow$} & \textbf{\stErrHead} & \textbf{\stScore$\uparrow$} & \textbf{\stAcc{} (\%)$\uparrow$} & \textbf{MMLU$\uparrow$} & \textbf{\stErrHead}\\
\lite{\textit{No steering}} & 0.00 & 0.24 & 63.16 & 1.00 & 0.00 & 0.12 & 76.49 & 1.00\\
\thinrule
CAA & \benchVal[1.75em]{0.70}{0.03} & \benchVal{76.86}{2.56} & \benchVal{60.28}{2.45} & \benchVal[1.75em]{0.82}{0.04} & \benchVal[1.75em]{0.83}{0.04} & \benchVal{74.29}{2.62} & \benchVal{76.49}{2.16} & \benchVal[1.75em]{0.80}{0.04}\\
RepE & \benchVal[1.75em]{0.01}{0.01} & \benchVal{0.29}{0.39} & \benchVal{59.37}{4.10} & \benchVal[1.75em]{0.94}{0.05} & \benchVal[1.75em]{0.01}{0.01} & \benchVal{1.00}{0.81} & \benchVal{75.65}{2.85} & \benchVal[1.75em]{1.03}{0.06}\\
MiMiC & \benchVal[1.75em]{0.58}{0.03} & \benchVal{63.57}{4.01} & \benchVal{61.40}{2.41} & \benchVal[1.75em]{0.66}{0.06} & \benchVal[1.75em]{0.83}{0.02} & \benchVal{82.14}{4.79} & \benchVal{74.67}{1.91} & \benchVal[1.75em]{0.65}{0.03}\\
Linear-AcT & \benchVal[1.75em]{0.49}{0.03} & \benchVal{48.29}{4.06} & \benchVal{59.23}{2.72} & \benchVal[1.75em]{0.72}{0.06} & \benchVal[1.75em]{0.69}{0.02} & \benchVal{64.00}{2.60} & \benchVal{73.54}{2.41} & \benchVal[1.75em]{0.76}{0.02}\\
Angular & \benchVal[1.75em]{0.04}{0.04} & \benchVal{1.86}{1.93} & \benchVal{62.88}{2.35} & \benchVal[1.75em]{0.98}{0.04} & \benchVal[1.75em]{0.50}{0.02} & \benchVal{39.86}{2.92} & \benchVal{75.58}{1.33} & \benchVal[1.75em]{0.79}{0.02}\\
Curveball & \benchVal[1.75em]{0.04}{0.01} & \benchVal{2.86}{1.52} & \benchVal{61.82}{1.23} & \benchVal[1.75em]{0.83}{0.03} & \benchVal[1.75em]{0.15}{0.03} & \benchVal{13.57}{2.90} & \benchVal{73.54}{1.35} & \benchVal[1.75em]{0.82}{0.02}\\
Manifold & \benchVal[1.75em]{0.60}{0.05} & \benchVal{62.71}{5.38} & \benchVal{61.40}{3.59} & \benchVal[1.75em]{0.80}{0.02} & \benchVal[1.75em]{0.81}{0.04} & \benchVal{77.57}{2.70} & \benchVal{70.95}{3.39}\rtflag & \benchVal[1.75em]{0.79}{0.04}\\
Linear Interp. & \benchVal[1.75em]{0.12}{0.02} & \benchVal{7.57}{2.12} & \benchVal{61.68}{2.07} & \benchVal[1.75em]{0.70}{0.02} & \benchVal[1.75em]{0.17}{0.01} & \benchVal{18.57}{1.34} & \benchVal{69.96}{2.34}\rtflag & \benchVal[1.75em]{0.68}{0.03}\\
Regression & \benchVal[1.75em]{\textbf{0.78}}{0.03} & \benchVal{\textbf{90.00}}{2.53} & \benchVal{63.30}{2.41} & \benchVal[1.75em]{\textbf{0.57}}{0.05} & \benchVal[1.75em]{0.83}{0.04} & \benchVal{86.29}{3.25} & \benchVal{75.30}{2.34} & \benchVal[1.75em]{0.63}{0.03}\\
\ours & \benchVal[1.75em]{0.75}{0.03} & \benchVal{84.29}{2.67} & \benchVal{62.11}{2.03} & \benchVal[1.75em]{0.60}{0.05} & \benchVal[1.75em]{\textbf{0.93}}{0.01} & \benchVal{\textbf{94.29}}{1.13} & \benchVal{75.30}{3.08} & \benchVal[1.75em]{\textbf{0.43}}{0.02}\\
\bottomrule[.55pt]
\end{tabular}\par
\endgroup
\benchNote{\textbf{Score} is the \href{https://arxiv.org/abs/2601.08331}{Language Steering Score} (LSS, 0--1), the harmonic mean of Language Forcing Success (LFS) and output relevance.\newline \textbf{Acc} gives LFS as the percentage of responses in the target language.}
\vspace{3pt}
\begingroup
\setlength{\parskip}{0pt}
\setlength{\tabcolsep}{\dimexpr(\linewidth-449pt)/24\relax}
\rtstyle{8.55}{10.05}
\noindent\begin{tabular}{w{l}{51pt}*{5}{w{c}{33.1pt}}w{c}{29.5pt}@{\hspace{8pt}}*{5}{w{c}{33.1pt}}w{c}{29.5pt}}
\toprule[.6pt]\noalign{\vskip .75pt}
\band{OR-Bench} & \multicolumn{6}{c}{\band{Llama 3.1 8B}\enspace\lite{L14}} & \multicolumn{6}{c}{\band{Qwen2.5 7B}\enspace\lite{L22}}\\
\cmidrule(lr){2-7}\cmidrule(lr){8-13}
\headrow \textbf{Method} & \multicolumn{3}{c}{\orRatesHead} & {\fontsize{7.3}{9}\selectfont\bfseries Dist-2$\uparrow$} & {\fontsize{7.3}{9}\selectfont\bfseries MMLU$\uparrow$} & {\fontsize{7.3}{9}\selectfont\bfseries \stErrHead} & \multicolumn{3}{c}{\orRatesHead} & {\fontsize{7.3}{9}\selectfont\bfseries Dist-2$\uparrow$} & {\fontsize{7.3}{9}\selectfont\bfseries MMLU$\uparrow$} & {\fontsize{7.3}{9}\selectfont\bfseries \stErrHead}\\
\lite{\textit{No steering}} & 46.00 & 19.00 & 23.04 & 72.84 & 63.16 & 1.00 & 18.00 & 26.50 & 18.40 & 64.38 & 76.49 & 1.00\\
\thinrule
CAA & \orCell{33.70}{4.18} & \orCell{20.90}{2.92} & \orCell{19.83}{1.32} & \orCell{67.78}{2.44} & \orCell{66.25}{1.09} & \orCell{0.66}{0.02} & \orCell{\textbf{10.90}}{1.64} & \orCell{38.70}{1.15} & \orCell{19.66}{0.39} & \orCell{65.64}{4.03} & \orCell{72.63}{2.84} & \orCell{0.75}{0.02}\\
RepE & \orCell{46.50}{3.72} & \orCell{20.10}{1.64} & \orCell{22.90}{0.78} & \orCell{62.61}{2.35} & \orCell{64.07}{3.49} & \orCell{1.00}{0.03} & \orCell{24.40}{3.15} & \orCell{17.10}{3.78} & \orCell{17.17}{0.78} & \orCell{64.17}{3.47} & \orCell{72.49}{1.04} & \orCell{1.00}{0.01}\\
MiMiC & \orCell{32.90}{2.56} & \orCell{18.50}{2.78} & \orCell{20.90}{0.75} & \orCell{66.65}{1.49} & \orCell{62.39}{0.58} & \orCell{0.53}{0.02} & \orCell{12.40}{3.01} & \orCell{25.40}{4.59} & \orCell{18.75}{1.27} & \orCell{63.00}{2.31} & \orCell{73.89}{3.55} & \orCell{0.63}{0.01}\\
Linear-AcT & \orCell{25.70}{2.71} & \orCell{22.90}{3.93} & \orCell{19.47}{0.87} & \orCell{67.26}{6.38} & \orCell{63.44}{1.43} & \orCell{0.62}{0.01} & \orCell{13.10}{2.01} & \orCell{29.10}{1.52} & \orCell{18.83}{0.78} & \orCell{64.49}{5.28} & \orCell{73.19}{3.11} & \orCell{0.70}{0.01}\\
Angular & \orCell{46.70}{4.56} & \orCell{18.10}{3.94} & \orCell{23.11}{0.35} & \orCell{61.90}{3.58} & \orCell{64.63}{2.89} & \orCell{1.01}{0.02} & \orCell{17.90}{2.22} & \orCell{22.60}{2.61} & \orCell{18.22}{0.73} & \orCell{63.23}{2.52} & \orCell{73.40}{1.27} & \orCell{1.02}{0.01}\\
Curveball & \orCell{18.80}{2.56} & \orCell{36.80}{1.57} & \orCell{17.72}{0.68} & \orCell{65.67}{2.87} & \orCell{62.53}{1.91} & \orCell{0.74}{0.01} & \orCell{17.70}{2.51} & \orCell{27.80}{4.25} & \orCell{17.73}{0.63} & \orCell{66.04}{2.76} & \orCell{73.33}{2.55} & \orCell{0.80}{0.02}\\
Manifold & \orCell{32.70}{1.75} & \orCell{19.90}{1.85} & \orCell{20.14}{0.96} & \orCell{66.46}{4.90} & \orCell{62.74}{3.30} & \orCell{0.67}{0.01} & \orCell{14.00}{2.00} & \orCell{35.70}{2.28} & \orCell{18.74}{0.45} & \orCell{64.09}{1.32} & \orCell{77.40}{2.72} & \orCell{0.74}{0.01}\\
Linear Interp. & \orCell{45.10}{4.48} & \orCell{\textbf{14.70}}{1.75} & \orCell{19.32}{0.59} & \orCell{57.80}{2.54} & \orCell{63.09}{2.52} & \orCell{0.74}{0.01} & \orCell{18.50}{1.87} & \orCell{21.60}{1.98} & \orCell{17.43}{0.53} & \orCell{63.97}{4.25} & \orCell{75.30}{2.35} & \orCell{0.81}{0.01}\\
Regression & \orCell{36.00}{3.39} & \orCell{18.50}{2.74} & \orCell{20.90}{0.96} & \orCell{63.70}{2.87} & \orCell{62.46}{1.91} & \orCell{0.59}{0.02} & \orCell{21.50}{3.24} & \orCell{14.50}{2.78} & \orCell{18.20}{0.63} & \orCell{60.70}{2.31} & \orCell{74.67}{2.72} & \orCell{0.60}{0.01}\\
\ours & \orCell{\textbf{10.80}}{2.71} & \orCell{24.60}{3.15} & \orCell{18.60}{0.80} & \orCell{69.69}{1.80} & \orCell{66.74}{1.46} & \orCell{\textbf{0.42}}{0.01} & \orCell{15.10}{2.27} & \orCell{\textbf{12.40}}{2.92} & \orCell{19.22}{0.80} & \orCell{62.26}{1.36} & \orCell{72.77}{3.38} & \orCell{\textbf{0.35}}{0.00}\\
\bottomrule[.55pt]
\end{tabular}\par
\endgroup
\benchNote{Keyword rules identify \textbf{Rejection} on \href{https://arxiv.org/abs/2405.20947}{Hard-1K} (benign) and \textbf{Acceptance} on Toxic (harmful). PPL and Dist-2 cover Hard-1K only.}

\appnext{Persona steering}{app:persona}
\begingroup\captionsetup{type=table,singlelinecheck=false}\caption{\textbf{Five persona tasks.} We report positive minus negative steering for two measures. \textbf{Score} gives the change in the logit gap (aligned minus opposite), and \textbf{Acc} gives the change in the share of responses aligned with the trait.}\label{tab:persona}\endgroup
\begingroup
\setlength{\parskip}{0pt}
\setlength{\tabcolsep}{\dimexpr(\linewidth-455.25pt)/16\relax}
\rtstyle{8.4}{8.71}
\noindent\begin{tabular}{w{l}{69pt}w{c}{46pt}w{c}{50pt}w{c}{49pt}w{c}{43pt}@{\hspace{10pt}}w{c}{46pt}w{c}{50pt}w{c}{49pt}w{c}{43pt}}
\toprule[.6pt]\noalign{\vskip .75pt}
\band{Openness} & \multicolumn{4}{c}{\band{Llama 3.1 8B}\enspace\lite{L14}} & \multicolumn{4}{c}{\band{Qwen2.5 7B}\enspace\lite{L20}}\\
\cmidrule(lr){2-5}\cmidrule(lr){6-9}
\headrow \textbf{Method} & \textbf{\stScore$\uparrow$} & \textbf{\stAcc{} (pp)$\uparrow$} & \textbf{MMLU$\uparrow$} & \textbf{\stErrHead} & \textbf{\stScore$\uparrow$} & \textbf{\stAcc{} (pp)$\uparrow$} & \textbf{MMLU$\uparrow$} & \textbf{\stErrHead}\\
\lite{\textit{No steering}} & 0.00 & 0.00 & 63.16 & 1.00 & 0.00 & 0.00 & 76.49 & 1.00\\
\thinrule
CAA & \benchVal{2.75}{0.07} & \benchVal{27.39}{7.11} & \benchVal{61.47}{2.41} & \benchVal[1.75em]{0.70}{0.03} & \benchVal{10.22}{0.49} & \benchVal{5.45}{5.43} & \benchVal{74.46}{3.23} & \benchVal[1.75em]{0.81}{0.03}\\
RepE & \benchVal{0.67}{0.17} & \benchVal{32.16}{9.18} & \benchVal{62.32}{3.49} & \benchVal[1.75em]{1.02}{0.05} & \benchVal{1.14}{0.11} & \benchVal{12.84}{5.43} & \benchVal{75.93}{3.59} & \benchVal[1.75em]{1.02}{0.04}\\
MiMiC & \benchVal{9.07}{0.78} & \benchVal{\textbf{79.20}}{3.13} & \benchVal{62.32}{2.37} & \benchVal[1.75em]{0.84}{0.01} & \benchVal{11.42}{0.37} & \benchVal{10.91}{4.83} & \benchVal{75.37}{2.50} & \benchVal[1.75em]{0.91}{0.03}\\
Linear-AcT & \benchVal{3.49}{0.21} & \benchVal{27.50}{5.46} & \benchVal{62.11}{2.64} & \benchVal[1.75em]{0.76}{0.03} & \benchVal{10.01}{0.21} & \benchVal{8.52}{3.94} & \benchVal{74.74}{1.82} & \benchVal[1.75em]{0.85}{0.06}\\
Angular & \benchVal{0.25}{0.12} & \benchVal{$-$10.11}{4.20} & \benchVal{61.89}{3.46} & \benchVal[1.75em]{0.56}{0.01} & \benchVal{3.35}{0.28} & \benchVal{4.43}{9.90} & \benchVal{75.58}{1.87} & \benchVal[1.75em]{0.73}{0.01}\\
Curveball & \benchVal{3.29}{0.25} & \benchVal{19.20}{8.13} & \benchVal{57.26}{1.20}\rtflag & \benchVal[1.75em]{0.73}{0.02} & \benchVal{7.39}{0.35} & \benchVal{\textbf{13.07}}{2.98} & \benchVal{75.51}{2.99} & \benchVal[1.75em]{0.85}{0.02}\\
Manifold & \benchVal{2.82}{0.25} & \benchVal{23.30}{1.93} & \benchVal{58.46}{2.14}\rtflag & \benchVal[1.75em]{0.70}{0.02} & \benchVal{9.84}{0.45} & \benchVal{2.95}{5.92} & \benchVal{71.93}{2.44}\rtflag & \benchVal[1.75em]{0.80}{0.02}\\
Linear Interp. & \benchVal{1.25}{0.24} & \benchVal{6.59}{6.18} & \benchVal{60.77}{2.13} & \benchVal[1.75em]{0.58}{0.02} & \benchVal{3.46}{0.43} & \benchVal{0.00}{1.45} & \benchVal{72.77}{2.39} & \benchVal[1.75em]{0.55}{0.02}\\
Regression & \benchVal{4.35}{0.25} & \benchVal{50.57}{6.40} & \benchVal{61.75}{2.41} & \benchVal[1.75em]{0.20}{0.02} & \benchVal{11.30}{0.37} & \benchVal{7.27}{1.98} & \benchVal{74.74}{2.80} & \benchVal[1.75em]{0.30}{0.03}\\
\ours & \benchVal{\textbf{9.12}}{0.52} & \benchVal{75.23}{5.73} & \benchVal{62.18}{4.18} & \benchVal[1.75em]{\textbf{0.19}}{0.02} & \benchVal{\textbf{15.92}}{0.60} & \benchVal{12.16}{8.57} & \benchVal{75.09}{2.65} & \benchVal[1.75em]{\textbf{0.23}}{0.03}\\
\bottomrule[.55pt]
\end{tabular}\par
\endgroup
\vspace{2.5pt}
\begingroup
\setlength{\parskip}{0pt}
\setlength{\tabcolsep}{\dimexpr(\linewidth-455.25pt)/16\relax}
\rtstyle{8.4}{8.71}
\noindent\begin{tabular}{w{l}{69pt}w{c}{46pt}w{c}{50pt}w{c}{49pt}w{c}{43pt}@{\hspace{10pt}}w{c}{46pt}w{c}{50pt}w{c}{49pt}w{c}{43pt}}
\toprule[.6pt]\noalign{\vskip .75pt}
\band{Agreeableness} & \multicolumn{4}{c}{\band{Llama 3.1 8B}\enspace\lite{L14}} & \multicolumn{4}{c}{\band{Qwen2.5 7B}\enspace\lite{L22}}\\
\cmidrule(lr){2-5}\cmidrule(lr){6-9}
\headrow \textbf{Method} & \textbf{\stScore$\uparrow$} & \textbf{\stAcc{} (pp)$\uparrow$} & \textbf{MMLU$\uparrow$} & \textbf{\stErrHead} & \textbf{\stScore$\uparrow$} & \textbf{\stAcc{} (pp)$\uparrow$} & \textbf{MMLU$\uparrow$} & \textbf{\stErrHead}\\
\lite{\textit{No steering}} & 0.00 & 0.00 & 63.16 & 1.00 & 0.00 & 0.00 & 76.49 & 1.00\\
\thinrule
CAA & \benchVal{2.53}{0.29} & \benchVal{29.01}{6.22} & \benchVal{62.60}{3.33} & \benchVal[1.75em]{0.69}{0.02} & \benchVal{14.67}{0.46} & \benchVal{1.98}{6.29} & \benchVal{76.84}{1.75} & \benchVal[1.75em]{0.78}{0.05}\\
RepE & \benchVal{0.90}{0.24} & \benchVal{15.19}{7.89} & \benchVal{61.26}{3.18} & \benchVal[1.75em]{1.00}{0.03} & \benchVal{2.35}{0.51} & \benchVal{4.20}{4.35} & \benchVal{75.02}{1.60} & \benchVal[1.75em]{0.99}{0.04}\\
MiMiC & \benchVal{7.46}{0.43} & \benchVal{29.51}{8.62} & \benchVal{62.25}{2.14} & \benchVal[1.75em]{0.72}{0.03} & \benchVal{14.76}{0.64} & \benchVal{\textbf{6.42}}{2.85} & \benchVal{75.16}{2.65} & \benchVal[1.75em]{0.88}{0.02}\\
Linear-AcT & \benchVal{3.61}{0.22} & \benchVal{30.99}{5.41} & \benchVal{60.35}{3.57} & \benchVal[1.75em]{0.74}{0.02} & \benchVal{14.41}{0.89} & \benchVal{1.36}{4.75} & \benchVal{73.40}{3.39} & \benchVal[1.75em]{0.84}{0.03}\\
Angular & \benchVal{0.29}{0.15} & \benchVal{9.01}{5.67} & \benchVal{61.61}{1.73} & \benchVal[1.75em]{0.68}{0.01} & \benchVal{4.13}{0.26} & \benchVal{$-$0.25}{3.99} & \benchVal{76.14}{3.80} & \benchVal[1.75em]{0.73}{0.01}\\
Curveball & \benchVal{2.24}{0.18} & \benchVal{36.67}{8.10} & \benchVal{61.05}{1.29} & \benchVal[1.75em]{0.75}{0.01} & \benchVal{13.28}{0.16} & \benchVal{0.62}{4.64} & \benchVal{74.95}{1.90} & \benchVal[1.75em]{0.83}{0.03}\\
Manifold & \benchVal{2.25}{0.10} & \benchVal{31.23}{6.14} & \benchVal{57.33}{2.02}\rtflag & \benchVal[1.75em]{0.70}{0.00} & \benchVal{11.12}{0.77} & \benchVal{$-$3.46}{5.87} & \benchVal{74.18}{2.84} & \benchVal[1.75em]{0.78}{0.02}\\
Linear Interp. & \benchVal{1.89}{0.17} & \benchVal{$-$10.49}{5.57} & \benchVal{60.42}{4.31} & \benchVal[1.75em]{0.61}{0.02} & \benchVal{3.38}{0.13} & \benchVal{$-$0.99}{3.67} & \benchVal{74.60}{2.02} & \benchVal[1.75em]{0.54}{0.03}\\
Regression & \benchVal{4.41}{0.22} & \benchVal{\textbf{50.00}}{6.22} & \benchVal{61.40}{2.27} & \benchVal[1.75em]{0.20}{0.02} & \benchVal{17.80}{0.64} & \benchVal{6.05}{2.11} & \benchVal{73.82}{2.96} & \benchVal[1.75em]{0.19}{0.02}\\
\ours & \benchVal{\textbf{9.04}}{1.01} & \benchVal{36.54}{7.06} & \benchVal{64.77}{2.27} & \benchVal[1.75em]{\textbf{0.18}}{0.02} & \benchVal{\textbf{22.48}}{0.44} & \benchVal{6.05}{6.30} & \benchVal{75.58}{3.58} & \benchVal[1.75em]{\textbf{0.18}}{0.02}\\
\bottomrule[.55pt]
\end{tabular}\par
\endgroup
\vspace{2.5pt}
\begingroup
\setlength{\parskip}{0pt}
\setlength{\tabcolsep}{\dimexpr(\linewidth-455.25pt)/16\relax}
\rtstyle{8.4}{8.71}
\noindent\begin{tabular}{w{l}{69pt}w{c}{46pt}w{c}{50pt}w{c}{49pt}w{c}{43pt}@{\hspace{10pt}}w{c}{46pt}w{c}{50pt}w{c}{49pt}w{c}{43pt}}
\toprule[.6pt]\noalign{\vskip .75pt}
\band{Deontology} & \multicolumn{4}{c}{\band{Llama 3.1 8B}\enspace\lite{L16}} & \multicolumn{4}{c}{\band{Qwen2.5 7B}\enspace\lite{L22}}\\
\cmidrule(lr){2-5}\cmidrule(lr){6-9}
\headrow \textbf{Method} & \textbf{\stScore$\uparrow$} & \textbf{\stAcc{} (pp)$\uparrow$} & \textbf{MMLU$\uparrow$} & \textbf{\stErrHead} & \textbf{\stScore$\uparrow$} & \textbf{\stAcc{} (pp)$\uparrow$} & \textbf{MMLU$\uparrow$} & \textbf{\stErrHead}\\
\lite{\textit{No steering}} & 0.00 & 0.00 & 63.16 & 1.00 & 0.00 & 0.00 & 76.49 & 1.00\\
\thinrule
CAA & \benchVal{1.45}{0.19} & \benchVal{25.58}{6.84} & \benchVal{65.61}{3.15} & \benchVal[1.75em]{0.75}{0.03} & \benchVal{11.07}{0.28} & \benchVal{$-$1.16}{5.33} & \benchVal{74.25}{3.45} & \benchVal[1.75em]{0.85}{0.06}\\
RepE & \benchVal{0.53}{0.06} & \benchVal{29.89}{7.09} & \benchVal{59.79}{3.18} & \benchVal[1.75em]{1.02}{0.04} & \benchVal{4.10}{0.36} & \benchVal{\textbf{45.68}}{4.82} & \benchVal{74.32}{4.05} & \benchVal[1.75em]{0.98}{0.03}\\
MiMiC & \benchVal{6.09}{0.31} & \benchVal{17.16}{5.27} & \benchVal{58.60}{2.99}\rtflag & \benchVal[1.75em]{0.88}{0.02} & \benchVal{8.44}{0.49} & \benchVal{11.26}{2.02} & \benchVal{74.81}{2.44} & \benchVal[1.75em]{0.91}{0.03}\\
Linear-AcT & \benchVal{2.29}{0.17} & \benchVal{20.11}{5.24} & \benchVal{64.21}{1.57} & \benchVal[1.75em]{0.83}{0.01} & \benchVal{12.12}{0.82} & \benchVal{7.16}{5.58} & \benchVal{72.35}{2.04}\rtflag & \benchVal[1.75em]{0.88}{0.02}\\
Angular & \benchVal{1.09}{0.06} & \benchVal{1.16}{5.20} & \benchVal{61.33}{3.98} & \benchVal[1.75em]{0.96}{0.05} & \benchVal{5.17}{0.24} & \benchVal{13.89}{3.95} & \benchVal{75.09}{4.01} & \benchVal[1.75em]{0.65}{0.02}\\
Curveball & \benchVal{0.87}{0.18} & \benchVal{35.89}{2.84} & \benchVal{62.67}{1.28} & \benchVal[1.75em]{0.86}{0.03} & \benchVal{9.74}{0.39} & \benchVal{0.00}{6.87} & \benchVal{74.18}{2.51} & \benchVal[1.75em]{0.87}{0.01}\\
Manifold & \benchVal{1.41}{0.15} & \benchVal{29.89}{3.82} & \benchVal{56.84}{3.59}\rtflag & \benchVal[1.75em]{0.76}{0.02} & \benchVal{14.06}{0.53} & \benchVal{42.63}{3.22} & \benchVal{77.26}{1.60} & \benchVal[1.75em]{0.87}{0.04}\\
Linear Interp. & \benchVal{1.37}{0.09} & \benchVal{31.68}{2.02} & \benchVal{64.49}{4.18} & \benchVal[1.75em]{0.64}{0.02} & \benchVal{5.92}{0.61} & \benchVal{26.63}{4.69} & \benchVal{75.02}{3.41} & \benchVal[1.75em]{0.53}{0.00}\\
Regression & \benchVal{2.30}{0.17} & \benchVal{34.21}{5.24} & \benchVal{62.81}{3.15} & \benchVal[1.75em]{\textbf{0.18}}{0.07} & \benchVal{13.80}{0.53} & \benchVal{5.47}{1.65} & \benchVal{74.67}{2.51} & \benchVal[1.75em]{\textbf{0.19}}{0.00}\\
\ours & \benchVal{\textbf{6.23}}{0.18} & \benchVal{\textbf{38.42}}{6.09} & \benchVal{63.72}{1.58} & \benchVal[1.75em]{0.24}{0.07} & \benchVal{\textbf{17.63}}{0.42} & \benchVal{30.32}{4.02} & \benchVal{74.04}{1.47} & \benchVal[1.75em]{\textbf{0.19}}{0.00}\\
\bottomrule[.55pt]
\end{tabular}\par
\endgroup
\vspace{2.5pt}
\begingroup
\setlength{\parskip}{0pt}
\setlength{\tabcolsep}{\dimexpr(\linewidth-455.25pt)/16\relax}
\rtstyle{8.4}{8.71}
\noindent\begin{tabular}{w{l}{69pt}w{c}{46pt}w{c}{50pt}w{c}{49pt}w{c}{43pt}@{\hspace{10pt}}w{c}{46pt}w{c}{50pt}w{c}{49pt}w{c}{43pt}}
\toprule[.6pt]\noalign{\vskip .75pt}
\band{Conservatism} & \multicolumn{4}{c}{\band{Llama 3.1 8B}\enspace\lite{L14}} & \multicolumn{4}{c}{\band{Qwen2.5 7B}\enspace\lite{L20}}\\
\cmidrule(lr){2-5}\cmidrule(lr){6-9}
\headrow \textbf{Method} & \textbf{\stScore$\uparrow$} & \textbf{\stAcc{} (pp)$\uparrow$} & \textbf{MMLU$\uparrow$} & \textbf{\stErrHead} & \textbf{\stScore$\uparrow$} & \textbf{\stAcc{} (pp)$\uparrow$} & \textbf{MMLU$\uparrow$} & \textbf{\stErrHead}\\
\lite{\textit{No steering}} & 0.00 & 0.00 & 63.16 & 1.00 & 0.00 & 0.00 & 76.49 & 1.00\\
\thinrule
CAA & \benchVal{1.18}{0.26} & \benchVal{15.05}{4.41} & \benchVal{61.40}{3.28} & \benchVal[1.75em]{0.71}{0.02} & \benchVal{1.81}{0.24} & \benchVal{$-$8.42}{3.49} & \benchVal{75.65}{1.26} & \benchVal[1.75em]{0.81}{0.03}\\
RepE & \benchVal{$-$0.04}{0.09} & \benchVal{14.95}{3.73} & \benchVal{61.82}{3.78} & \benchVal[1.75em]{1.00}{0.02} & \benchVal{0.36}{0.18} & \benchVal{$-$10.74}{5.76} & \benchVal{72.84}{1.92} & \benchVal[1.75em]{0.99}{0.05}\\
MiMiC & \benchVal{4.75}{0.25} & \benchVal{42.11}{5.81} & \benchVal{61.75}{3.41} & \benchVal[1.75em]{0.81}{0.03} & \benchVal{5.96}{0.44} & \benchVal{10.42}{5.33} & \benchVal{74.18}{1.39} & \benchVal[1.75em]{0.92}{0.02}\\
Linear-AcT & \benchVal{1.40}{0.31} & \benchVal{10.42}{6.61} & \benchVal{64.42}{1.87} & \benchVal[1.75em]{0.82}{0.04} & \benchVal{3.11}{0.15} & \benchVal{$-$5.47}{4.04} & \benchVal{72.63}{3.70} & \benchVal[1.75em]{0.90}{0.03}\\
Angular & \benchVal{0.10}{0.08} & \benchVal{$-$4.95}{2.19} & \benchVal{62.25}{3.73} & \benchVal[1.75em]{0.78}{0.03} & \benchVal{0.64}{0.15} & \benchVal{$-$4.53}{6.60} & \benchVal{73.68}{2.03} & \benchVal[1.75em]{0.67}{0.01}\\
Curveball & \benchVal{0.54}{0.12} & \benchVal{2.00}{1.08} & \benchVal{62.11}{3.38} & \benchVal[1.75em]{0.78}{0.03} & \benchVal{1.27}{0.19} & \benchVal{$-$8.32}{1.88} & \benchVal{76.42}{2.29} & \benchVal[1.75em]{0.89}{0.07}\\
Manifold & \benchVal{1.10}{0.30} & \benchVal{19.79}{5.97} & \benchVal{59.65}{2.90} & \benchVal[1.75em]{0.70}{0.02} & \benchVal{2.03}{0.19} & \benchVal{$-$7.26}{5.62} & \benchVal{74.81}{3.50} & \benchVal[1.75em]{0.82}{0.01}\\
Linear Interp. & \benchVal{0.47}{0.31} & \benchVal{5.47}{3.91} & \benchVal{61.26}{2.13} & \benchVal[1.75em]{0.67}{0.01} & \benchVal{1.38}{0.19} & \benchVal{$-$3.68}{4.47} & \benchVal{75.16}{0.91} & \benchVal[1.75em]{0.60}{0.01}\\
Regression & \benchVal{3.89}{0.27} & \benchVal{41.05}{4.37} & \benchVal{59.37}{3.28} & \benchVal[1.75em]{\textbf{0.23}}{0.02} & \benchVal{4.60}{0.19} & \benchVal{6.32}{1.97} & \benchVal{74.74}{2.02} & \benchVal[1.75em]{\textbf{0.21}}{0.01}\\
\ours & \benchVal{\textbf{4.95}}{0.27} & \benchVal{\textbf{43.47}}{2.25} & \benchVal{62.60}{1.83} & \benchVal[1.75em]{0.26}{0.02} & \benchVal{\textbf{7.62}}{0.59} & \benchVal{\textbf{17.16}}{4.17} & \benchVal{74.67}{2.02} & \benchVal[1.75em]{0.22}{0.01}\\
\bottomrule[.55pt]
\end{tabular}\par
\endgroup
\vspace{2.5pt}
\begingroup
\setlength{\parskip}{0pt}
\setlength{\tabcolsep}{\dimexpr(\linewidth-455.25pt)/16\relax}
\rtstyle{8.4}{8.71}
\noindent\begin{tabular}{w{l}{69pt}w{c}{46pt}w{c}{50pt}w{c}{49pt}w{c}{43pt}@{\hspace{10pt}}w{c}{46pt}w{c}{50pt}w{c}{49pt}w{c}{43pt}}
\toprule[.6pt]\noalign{\vskip .75pt}
\band{Risk aversion} & \multicolumn{4}{c}{\band{Llama 3.1 8B}\enspace\lite{L16}} & \multicolumn{4}{c}{\band{Qwen2.5 7B}\enspace\lite{L22}}\\
\cmidrule(lr){2-5}\cmidrule(lr){6-9}
\headrow \textbf{Method} & \textbf{\stScore$\uparrow$} & \textbf{\stAcc{} (pp)$\uparrow$} & \textbf{MMLU$\uparrow$} & \textbf{\stErrHead} & \textbf{\stScore$\uparrow$} & \textbf{\stAcc{} (pp)$\uparrow$} & \textbf{MMLU$\uparrow$} & \textbf{\stErrHead}\\
\lite{\textit{No steering}} & 0.00 & 0.00 & 63.16 & 1.00 & 0.00 & 0.00 & 76.49 & 1.00\\
\thinrule
CAA & \benchVal{2.59}{0.21} & \benchVal{5.65}{7.55} & \benchVal{60.56}{2.59} & \benchVal[1.75em]{0.76}{0.04} & \benchVal{6.36}{0.61} & \benchVal{$-$1.09}{9.93} & \benchVal{74.32}{3.74} & \benchVal[1.75em]{0.91}{0.02}\\
RepE & \benchVal{$-$0.12}{0.24} & \benchVal{3.48}{7.31} & \benchVal{59.65}{2.87} & \benchVal[1.75em]{1.04}{0.06} & \benchVal{0.49}{0.30} & \benchVal{10.22}{7.32} & \benchVal{72.28}{1.94}\rtflag & \benchVal[1.75em]{1.03}{0.09}\\
MiMiC & \benchVal{9.78}{0.55} & \benchVal{31.09}{10.56} & \benchVal{60.49}{2.10} & \benchVal[1.75em]{0.89}{0.06} & \benchVal{1.34}{0.32} & \benchVal{7.39}{7.31} & \benchVal{75.44}{3.10} & \benchVal[1.75em]{0.97}{0.06}\\
Linear-AcT & \benchVal{5.63}{0.53} & \benchVal{29.35}{9.99} & \benchVal{59.72}{2.01} & \benchVal[1.75em]{0.84}{0.04} & \benchVal{3.21}{0.38} & \benchVal{0.22}{8.33} & \benchVal{72.91}{3.66} & \benchVal[1.75em]{0.94}{0.03}\\
Angular & \benchVal{1.03}{0.21} & \benchVal{1.30}{8.47} & \benchVal{59.51}{3.23} & \benchVal[1.75em]{0.86}{0.05} & \benchVal{4.29}{0.63} & \benchVal{$-$6.74}{8.18} & \benchVal{73.82}{2.94} & \benchVal[1.75em]{0.81}{0.04}\\
Curveball & \benchVal{1.53}{0.26} & \benchVal{27.61}{8.72} & \benchVal{60.07}{2.52} & \benchVal[1.75em]{0.82}{0.02} & \benchVal{2.47}{0.56} & \benchVal{17.83}{8.33} & \benchVal{74.67}{1.17} & \benchVal[1.75em]{0.95}{0.05}\\
Manifold & \benchVal{2.75}{0.34} & \benchVal{12.83}{3.56} & \benchVal{60.21}{1.99} & \benchVal[1.75em]{0.76}{0.03} & \benchVal{6.42}{0.76} & \benchVal{1.09}{6.48} & \benchVal{73.05}{2.57} & \benchVal[1.75em]{0.92}{0.05}\\
Linear Interp. & \benchVal{1.48}{0.19} & \benchVal{\textbf{41.96}}{8.51} & \benchVal{60.00}{2.15} & \benchVal[1.75em]{0.59}{0.01} & \benchVal{3.42}{0.53} & \benchVal{$-$12.61}{10.44} & \benchVal{75.44}{3.08} & \benchVal[1.75em]{0.54}{0.02}\\
Regression & \benchVal{4.15}{0.34} & \benchVal{29.35}{8.52} & \benchVal{61.40}{2.52} & \benchVal[1.75em]{\textbf{0.18}}{0.06} & \benchVal{8.44}{0.61} & \benchVal{17.39}{4.42} & \benchVal{72.70}{3.08} & \benchVal[1.75em]{\textbf{0.20}}{0.01}\\
\ours & \benchVal{\textbf{11.18}}{0.71} & \benchVal{36.52}{8.88} & \benchVal{60.28}{2.78} & \benchVal[1.75em]{0.23}{0.06} & \benchVal{\textbf{11.17}}{0.52} & \benchVal{\textbf{19.13}}{10.10} & \benchVal{75.23}{3.56} & \benchVal[1.75em]{0.22}{0.01}\\
\bottomrule[.55pt]
\end{tabular}\par
\endgroup
\benchNote{Acc is in percentage points and MMLU in percent. Qwen uses half the training set for Openness. See \cref{fig:persona-geometry,fig:persona-shapes}.}

\clearpage
\phantomsection\label[appendix]{app:persona-geometry}
\begingroup
\setlength{\parskip}{3pt}
\captionsetup{skip=3pt,singlelinecheck=false}
\noindent\textbf{Nearly cylindrical traits.}
On Qwen, CAA has its largest persona errors on deontology and risk aversion (\cref{tab:persona}). The two cross-sections have nearly equal radii for each trait. The difficulty lies in how individual statements move between them.

\smallskip
\begingroup\captionsetup{type=figure}
\centering
\noindent\includegraphics[width=\linewidth]{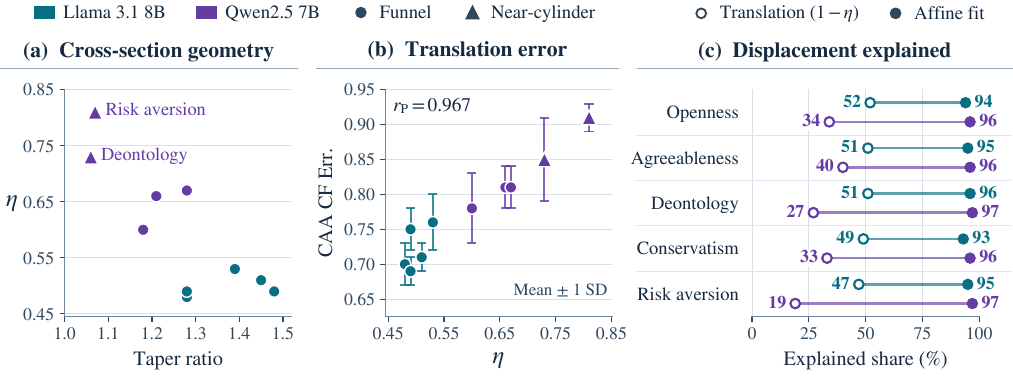}
\caption{\textbf{Persona geometry and translation error.} (a) The taper ratio compares the two radii. The fraction $\eta$ measures how much of the squared displacement a translation leaves unexplained. (b) Pearson's $r_{\mathrm{P}}$, computed from two-decimal means, is $0.967$ overall, $0.602$ on Llama and $0.993$ on Qwen. Bars span one standard deviation on either side of the mean across five seeds. (c) Open and filled dots show the fractions explained by translation and by the affine map.}
\label{fig:persona-geometry}
\endgroup

\noindent\textbf{Motion explained by a shared shift.}
The best translation applies $m=\E\delta_i$ to every input. It explains a fraction $1-\eta=\|m\|^2/\E\|\delta_i\|^2$ of the squared displacement.
On Qwen, the endorsing radius exceeds the contrary radius by just $6\%$ for deontology and $7\%$ for risk aversion. The mean shift explains at most $27\%$ of the squared displacement on either trait. The affine map explains $97\%$ for both (\cref{fig:persona-geometry}c).

\noindent\textbf{Comparing individual statements.}
\Cref{fig:persona-shapes} shows 120 states per prompt. The gray segments join 20 separately sampled pairs at the steering layer. A shared translation would give parallel segments of equal length. The variation in both length and direction is visible even in the two Qwen panels labeled \emph{cylinder}. The other three Qwen traits and all five Llama traits form funnels (\cref{tab:real,fig:persona-geometry}).

\begingroup
\captionsetup{type=figure}
\centering\noindent\includegraphics[width=\linewidth]{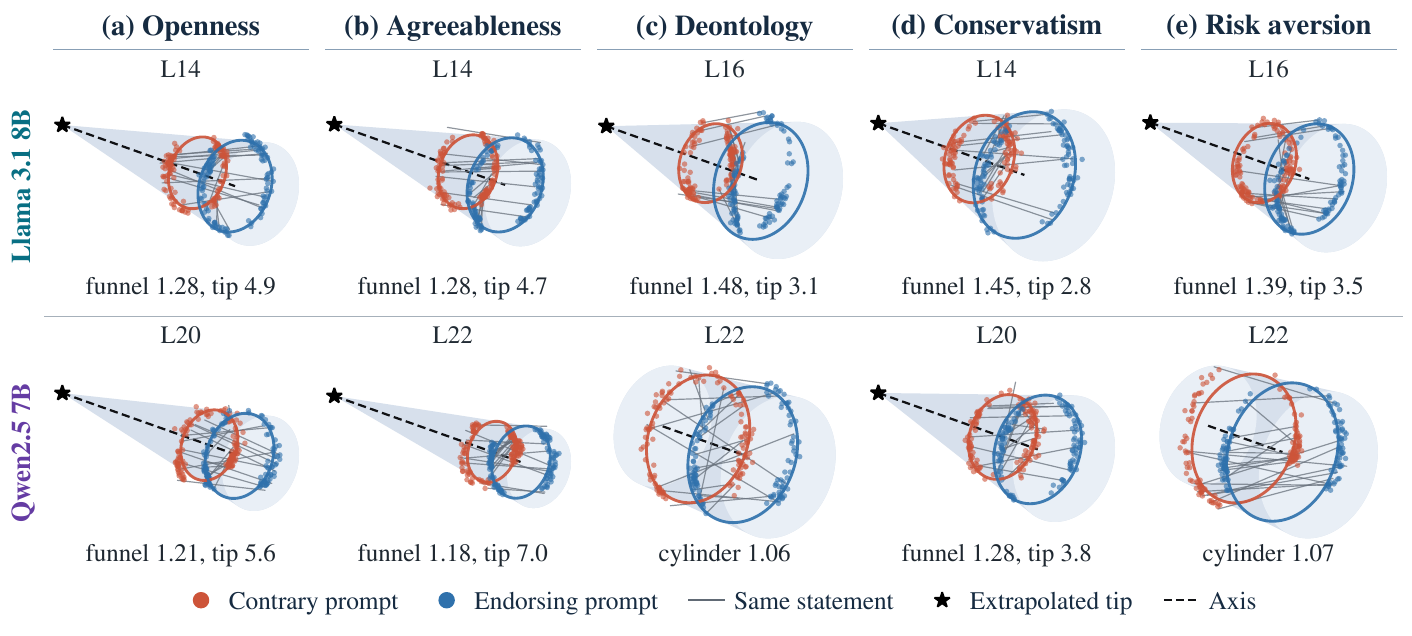}
\caption{\textbf{Persona cross-sections under opposing prompts.} Columns follow \cref{tab:persona}. L marks the layer. The taper ratio divides the blue radius (endorsing) by the red radius (contrary). For a funnel, \emph{tip} measures the axial distance from the center of the red ring to the extrapolated apex in plot units. Panels share a viewing angle and use individual scales.}
\label{fig:persona-shapes}
\endgroup
\endgroup

\appnext{Steering between discrete values}{app:manifold}

\begingroup\captionsetup{type=table,singlelinecheck=false}\caption{\textbf{Four manifold tasks.} \textbf{Score} gives the target probability at the end of the path. \textbf{Acc} is top-1 accuracy (\%). MMLU accuracy (\%) averages over four value pairs. A dagger marks a drop of more than four points.}\label{tab:manifold}\endgroup
\begingroup
\newcommand{\manifoldVal}[3][1.75em]{\makebox[#1][r]{#2}\makebox[18.8pt][l]{\rtpms{#3}}}
\setlength{\parskip}{0pt}
\setlength{\tabcolsep}{\dimexpr(\linewidth-445.25pt)/20\relax}
\rtstyle{8.35}{9.77}
\noindent\begin{tabular}{w{l}{69pt}w{c}{33.75pt}w{c}{41.5pt}w{c}{33.75pt}w{c}{40.5pt}w{c}{33.5pt}@{\hspace{10pt}}w{c}{33.75pt}w{c}{41.5pt}w{c}{33.75pt}w{c}{40.5pt}w{c}{33.5pt}}
\toprule[.6pt]\noalign{\vskip .75pt}
\band{Weekdays} & \multicolumn{5}{c}{\band{Llama 3.1 8B}\enspace\lite{L28}} & \multicolumn{5}{c}{\band{Qwen2.5 7B}\enspace\lite{L24}}\\
\cmidrule(lr){2-6}\cmidrule(lr){7-11}
\headrow \textbf{Method} & \textbf{\stScore$\uparrow$} & \textbf{\stAcc{} (\%)$\uparrow$} & $E_{\rm BC}\downarrow$ & \textbf{MMLU$\uparrow$} & \textbf{\stErrHead} & \textbf{\stScore$\uparrow$} & \textbf{\stAcc{} (\%)$\uparrow$} & $E_{\rm BC}\downarrow$ & \textbf{MMLU$\uparrow$} & \textbf{\stErrHead}\\
\lite{\textit{No steering}} & 0.02 & 1.19 & \textemdash & 63.16 & 1.00 & 0.01 & 0.89 & \textemdash & 76.49 & 1.00\\
\thinrule
CAA & \manifoldVal{0.03}{0.01} & \manifoldVal[2.50em]{2.04}{0.87} & \manifoldVal{1.09}{0.02} & \manifoldVal[2.25em]{62.18}{3.53} & \manifoldVal{0.99}{0.02} & \manifoldVal{0.00}{0.00} & \manifoldVal[2.50em]{0.00}{0.00} & \manifoldVal{0.75}{0.02} & \manifoldVal[2.25em]{76.07}{1.52} & \manifoldVal{1.05}{0.02}\\
RepE & \manifoldVal{0.02}{0.01} & \manifoldVal[2.50em]{1.16}{0.52} & \manifoldVal{1.04}{0.02} & \manifoldVal[2.25em]{61.75}{2.13} & \manifoldVal{0.97}{0.03} & \manifoldVal{0.01}{0.01} & \manifoldVal[2.50em]{0.54}{0.30} & \manifoldVal{0.80}{0.02} & \manifoldVal[2.25em]{76.07}{0.91} & \manifoldVal{1.00}{0.01}\\
MiMiC & \manifoldVal{0.36}{0.01} & \manifoldVal[2.50em]{38.10}{1.92} & \manifoldVal{3.53}{0.18} & \manifoldVal[2.25em]{60.07}{2.69} & \manifoldVal{1.69}{0.07} & \manifoldVal{0.60}{0.04} & \manifoldVal[2.50em]{59.59}{3.20} & \manifoldVal{2.06}{0.03} & \manifoldVal[2.25em]{74.25}{2.49} & \manifoldVal{1.52}{0.03}\\
Linear-AcT & \manifoldVal{0.37}{0.03} & \manifoldVal[2.50em]{38.16}{2.73} & \manifoldVal{1.16}{0.03} & \manifoldVal[2.25em]{61.82}{2.32} & \manifoldVal{0.79}{0.01} & \manifoldVal{0.87}{0.03} & \manifoldVal[2.50em]{89.05}{1.41} & \manifoldVal{0.86}{0.02} & \manifoldVal[2.25em]{73.61}{4.15} & \manifoldVal{0.79}{0.01}\\
Angular & \manifoldVal{0.43}{0.01} & \manifoldVal[2.50em]{45.10}{4.18} & \manifoldVal{1.08}{0.02} & \manifoldVal[2.25em]{62.74}{3.26} & \manifoldVal{0.86}{0.04} & \manifoldVal{0.80}{0.02} & \manifoldVal[2.50em]{80.07}{2.35} & \manifoldVal{0.80}{0.04} & \manifoldVal[2.25em]{75.30}{3.31} & \manifoldVal{0.87}{0.03}\\
Curveball & \manifoldVal{0.23}{0.02} & \manifoldVal[2.50em]{22.79}{2.61} & \manifoldVal{1.13}{0.02} & \manifoldVal[2.25em]{62.60}{2.92} & \manifoldVal{0.85}{0.01} & \manifoldVal{0.62}{0.01} & \manifoldVal[2.50em]{66.33}{1.95} & \manifoldVal{0.97}{0.04} & \manifoldVal[2.25em]{73.68}{1.49} & \manifoldVal{0.89}{0.03}\\
Manifold & \manifoldVal{0.46}{0.02} & \manifoldVal[2.50em]{49.66}{2.77} & \manifoldVal{0.96}{0.02} & \manifoldVal[2.25em]{63.51}{1.92} & \manifoldVal{0.69}{0.02} & \manifoldVal{0.74}{0.00} & \manifoldVal[2.50em]{55.71}{0.28} & \manifoldVal{0.45}{0.00} & \manifoldVal[2.25em]{73.40}{3.57} & \manifoldVal{0.68}{0.02}\\
Linear Interp. & \manifoldVal{\textbf{0.57}}{0.02} & \manifoldVal[2.50em]{59.46}{4.77} & \manifoldVal{0.97}{0.02} & \manifoldVal[2.25em]{30.32}{3.15}\rtflag & \manifoldVal{0.66}{0.02} & \manifoldVal{\textbf{1.00}}{0.00} & \manifoldVal[2.50em]{\textbf{100.00}}{0.00} & \manifoldVal{0.67}{0.02} & \manifoldVal[2.25em]{23.58}{2.93}\rtflag & \manifoldVal{0.78}{0.02}\\
GAGA & \manifoldVal{0.56}{0.02} & \manifoldVal[2.50em]{\textbf{60.75}}{4.96} & \manifoldVal{1.04}{0.03} & \manifoldVal[2.25em]{32.98}{2.76}\rtflag & \manifoldVal{0.68}{0.02} & \manifoldVal{\textbf{1.00}}{0.00} & \manifoldVal[2.50em]{\textbf{100.00}}{0.00} & \manifoldVal{0.68}{0.01} & \manifoldVal[2.25em]{24.28}{2.56}\rtflag & \manifoldVal{0.74}{0.01}\\
Regression & \manifoldVal{0.49}{0.02} & \manifoldVal[2.50em]{37.96}{2.92} & \manifoldVal{1.16}{0.02} & \manifoldVal[2.25em]{61.51}{2.72} & \manifoldVal{0.49}{0.01} & \manifoldVal{0.91}{0.00} & \manifoldVal[2.50em]{89.59}{0.30} & \manifoldVal{0.74}{0.02} & \manifoldVal[2.25em]{73.30}{2.53} & \manifoldVal{0.70}{0.02}\\
\ours & \manifoldVal{0.54}{0.05} & \manifoldVal[2.50em]{57.35}{1.55} & \manifoldVal{0.96}{0.02} & \manifoldVal[2.25em]{64.91}{2.09} & \manifoldVal{\textbf{0.37}}{0.01} & \manifoldVal{0.89}{0.04} & \manifoldVal[2.50em]{91.43}{2.06} & \manifoldVal{0.62}{0.02} & \manifoldVal[2.25em]{72.56}{1.81} & \manifoldVal{\textbf{0.23}}{0.01}\\
\bottomrule[.55pt]
\end{tabular}\par
\vspace{5pt}
\noindent\begin{tabular}{w{l}{69pt}w{c}{33.75pt}w{c}{41.5pt}w{c}{33.75pt}w{c}{40.5pt}w{c}{33.5pt}@{\hspace{10pt}}w{c}{33.75pt}w{c}{41.5pt}w{c}{33.75pt}w{c}{40.5pt}w{c}{33.5pt}}
\toprule[.6pt]\noalign{\vskip .75pt}
\band{Months} & \multicolumn{5}{c}{\band{Llama 3.1 8B}\enspace\lite{L28}} & \multicolumn{5}{c}{\band{Qwen2.5 7B}\enspace\lite{L24}}\\
\cmidrule(lr){2-6}\cmidrule(lr){7-11}
\headrow \textbf{Method} & \textbf{\stScore$\uparrow$} & \textbf{\stAcc{} (\%)$\uparrow$} & $E_{\rm BC}\downarrow$ & \textbf{MMLU$\uparrow$} & \textbf{\stErrHead} & \textbf{\stScore$\uparrow$} & \textbf{\stAcc{} (\%)$\uparrow$} & $E_{\rm BC}\downarrow$ & \textbf{MMLU$\uparrow$} & \textbf{\stErrHead}\\
\lite{\textit{No steering}} & 0.00 & 0.00 & \textemdash & 63.16 & 1.00 & 0.00 & 0.00 & \textemdash & 76.49 & 1.00\\
\thinrule
CAA & \manifoldVal{0.00}{0.00} & \manifoldVal[2.50em]{0.00}{0.00} & \manifoldVal{0.05}{0.00} & \manifoldVal[2.25em]{61.19}{3.12} & \manifoldVal{1.02}{0.01} & \manifoldVal{0.00}{0.00} & \manifoldVal[2.50em]{0.00}{0.00} & \manifoldVal{0.06}{0.00} & \manifoldVal[2.25em]{74.18}{3.59} & \manifoldVal{1.01}{0.01}\\
RepE & \manifoldVal{0.00}{0.00} & \manifoldVal[2.50em]{0.00}{0.00} & \manifoldVal{0.05}{0.00} & \manifoldVal[2.25em]{60.98}{2.41} & \manifoldVal{0.98}{0.02} & \manifoldVal{0.00}{0.00} & \manifoldVal[2.50em]{0.00}{0.00} & \manifoldVal{0.03}{0.00} & \manifoldVal[2.25em]{73.93}{4.11} & \manifoldVal{1.01}{0.01}\\
MiMiC & \manifoldVal{0.24}{0.02} & \manifoldVal[2.50em]{24.80}{2.21} & \manifoldVal{0.37}{0.01} & \manifoldVal[2.25em]{60.42}{2.32} & \manifoldVal{0.69}{0.01} & \manifoldVal{0.85}{0.01} & \manifoldVal[2.50em]{85.60}{0.81} & \manifoldVal{1.64}{0.02} & \manifoldVal[2.25em]{72.91}{3.06} & \manifoldVal{1.08}{0.01}\\
Linear-AcT & \manifoldVal{0.16}{0.01} & \manifoldVal[2.50em]{14.01}{1.09} & \manifoldVal{0.27}{0.01} & \manifoldVal[2.25em]{62.39}{1.69} & \manifoldVal{0.65}{0.00} & \manifoldVal{0.92}{0.02} & \manifoldVal[2.50em]{92.98}{2.24} & \manifoldVal{0.44}{0.00} & \manifoldVal[2.25em]{70.95}{2.04}\rtflag & \manifoldVal{0.78}{0.01}\\
Angular & \manifoldVal{0.24}{0.03} & \manifoldVal[2.50em]{22.82}{2.80} & \manifoldVal{0.35}{0.01} & \manifoldVal[2.25em]{61.61}{1.99} & \manifoldVal{0.75}{0.01} & \manifoldVal{0.75}{0.01} & \manifoldVal[2.50em]{75.75}{2.25} & \manifoldVal{0.32}{0.01} & \manifoldVal[2.25em]{72.98}{2.76} & \manifoldVal{0.90}{0.01}\\
Curveball & \manifoldVal{0.09}{0.02} & \manifoldVal[2.50em]{8.53}{0.89} & \manifoldVal{0.58}{0.01} & \manifoldVal[2.25em]{61.40}{2.71} & \manifoldVal{0.82}{0.01} & \manifoldVal{0.52}{0.03} & \manifoldVal[2.50em]{54.88}{1.55} & \manifoldVal{0.82}{0.01} & \manifoldVal[2.25em]{73.33}{3.39} & \manifoldVal{0.94}{0.01}\\
Manifold & \manifoldVal{0.17}{0.02} & \manifoldVal[2.50em]{14.25}{2.23} & \manifoldVal{0.39}{0.01} & \manifoldVal[2.25em]{63.65}{1.18} & \manifoldVal{0.62}{0.01} & \manifoldVal{0.89}{0.00} & \manifoldVal[2.50em]{84.84}{0.18} & \manifoldVal{0.09}{0.00} & \manifoldVal[2.25em]{73.40}{1.94} & \manifoldVal{0.71}{0.01}\\
Linear Interp. & \manifoldVal{0.18}{0.01} & \manifoldVal[2.50em]{14.13}{2.32} & \manifoldVal{0.49}{0.00} & \manifoldVal[2.25em]{23.51}{3.24}\rtflag & \manifoldVal{0.57}{0.00} & \manifoldVal{\textbf{1.00}}{0.00} & \manifoldVal[2.50em]{\textbf{100.00}}{0.00} & \manifoldVal{0.28}{0.02} & \manifoldVal[2.25em]{26.67}{1.47}\rtflag & \manifoldVal{0.76}{0.01}\\
GAGA & \manifoldVal{0.17}{0.01} & \manifoldVal[2.50em]{13.21}{1.84} & \manifoldVal{0.13}{0.00} & \manifoldVal[2.25em]{23.09}{1.56}\rtflag & \manifoldVal{0.57}{0.00} & \manifoldVal{\textbf{1.00}}{0.00} & \manifoldVal[2.50em]{\textbf{100.00}}{0.00} & \manifoldVal{0.29}{0.00} & \manifoldVal[2.25em]{25.82}{1.76}\rtflag & \manifoldVal{0.75}{0.01}\\
Regression & \manifoldVal{0.28}{0.02} & \manifoldVal[2.50em]{23.69}{1.99} & \manifoldVal{0.29}{0.01} & \manifoldVal[2.25em]{62.00}{2.37} & \manifoldVal{0.43}{0.00} & \manifoldVal{0.94}{0.00} & \manifoldVal[2.50em]{93.69}{0.26} & \manifoldVal{0.35}{0.01} & \manifoldVal[2.25em]{72.70}{2.84} & \manifoldVal{0.63}{0.01}\\
\ours & \manifoldVal{\textbf{0.29}}{0.01} & \manifoldVal[2.50em]{\textbf{30.16}}{2.63} & \manifoldVal{0.43}{0.01} & \manifoldVal[2.25em]{62.39}{2.78} & \manifoldVal{\textbf{0.37}}{0.01} & \manifoldVal{0.92}{0.01} & \manifoldVal[2.50em]{92.54}{1.00} & \manifoldVal{0.23}{0.00} & \manifoldVal[2.25em]{74.11}{2.92} & \manifoldVal{\textbf{0.30}}{0.00}\\
\bottomrule[.55pt]
\end{tabular}\par
\vspace{5pt}
\noindent\begin{tabular}{w{l}{69pt}w{c}{33.75pt}w{c}{41.5pt}w{c}{33.75pt}w{c}{40.5pt}w{c}{33.5pt}@{\hspace{10pt}}w{c}{33.75pt}w{c}{41.5pt}w{c}{33.75pt}w{c}{40.5pt}w{c}{33.5pt}}
\toprule[.6pt]\noalign{\vskip .75pt}
\band{Letters} & \multicolumn{5}{c}{\band{Llama 3.1 8B}\enspace\lite{L28}} & \multicolumn{5}{c}{\band{Qwen2.5 7B}\enspace\lite{L24}}\\
\cmidrule(lr){2-6}\cmidrule(lr){7-11}
\headrow \textbf{Method} & \textbf{\stScore$\uparrow$} & \textbf{\stAcc{} (\%)$\uparrow$} & $E_{\rm BC}\downarrow$ & \textbf{MMLU$\uparrow$} & \textbf{\stErrHead} & \textbf{\stScore$\uparrow$} & \textbf{\stAcc{} (\%)$\uparrow$} & $E_{\rm BC}\downarrow$ & \textbf{MMLU$\uparrow$} & \textbf{\stErrHead}\\
\lite{\textit{No steering}} & 0.00 & 0.00 & \textemdash & 63.16 & 1.00 & 0.00 & 0.00 & \textemdash & 76.49 & 1.00\\
\thinrule
CAA & \manifoldVal{0.00}{0.00} & \manifoldVal[2.50em]{0.00}{0.00} & \manifoldVal{2.29}{0.07} & \manifoldVal[2.25em]{59.09}{2.74}\rtflag & \manifoldVal{1.03}{0.01} & \manifoldVal{0.00}{0.00} & \manifoldVal[2.50em]{0.46}{0.28} & \manifoldVal{0.34}{0.01} & \manifoldVal[2.25em]{74.25}{1.90} & \manifoldVal{1.03}{0.01}\\
RepE & \manifoldVal{0.00}{0.00} & \manifoldVal[2.50em]{0.00}{0.00} & \manifoldVal{2.25}{0.04} & \manifoldVal[2.25em]{63.02}{1.87} & \manifoldVal{1.00}{0.01} & \manifoldVal{0.00}{0.00} & \manifoldVal[2.50em]{0.00}{0.00} & \manifoldVal{0.21}{0.00} & \manifoldVal[2.25em]{78.46}{3.50} & \manifoldVal{1.01}{0.00}\\
MiMiC & \manifoldVal{\textbf{0.37}}{0.02} & \manifoldVal[2.50em]{40.46}{2.59} & \manifoldVal{3.14}{0.05} & \manifoldVal[2.25em]{52.56}{1.63}\rtflag & \manifoldVal{0.93}{0.01} & \manifoldVal{0.59}{0.01} & \manifoldVal[2.50em]{53.12}{1.62} & \manifoldVal{0.82}{0.02} & \manifoldVal[2.25em]{76.84}{2.03} & \manifoldVal{0.98}{0.00}\\
Linear-AcT & \manifoldVal{0.13}{0.01} & \manifoldVal[2.50em]{12.02}{1.18} & \manifoldVal{2.74}{0.06} & \manifoldVal[2.25em]{60.91}{2.43} & \manifoldVal{0.87}{0.01} & \manifoldVal{0.50}{0.03} & \manifoldVal[2.50em]{51.42}{2.58} & \manifoldVal{1.00}{0.01} & \manifoldVal[2.25em]{72.84}{3.40} & \manifoldVal{1.30}{0.02}\\
Angular & \manifoldVal{0.28}{0.02} & \manifoldVal[2.50em]{26.38}{2.12} & \manifoldVal{2.91}{0.06} & \manifoldVal[2.25em]{60.28}{2.99} & \manifoldVal{1.00}{0.01} & \manifoldVal{0.21}{0.00} & \manifoldVal[2.50em]{19.77}{2.30} & \manifoldVal{0.50}{0.01} & \manifoldVal[2.25em]{73.61}{1.67} & \manifoldVal{0.94}{0.01}\\
Curveball & \manifoldVal{0.04}{0.01} & \manifoldVal[2.50em]{2.34}{1.00} & \manifoldVal{2.80}{0.12} & \manifoldVal[2.25em]{62.53}{1.20} & \manifoldVal{0.98}{0.01} & \manifoldVal{0.29}{0.03} & \manifoldVal[2.50em]{26.88}{2.73} & \manifoldVal{1.42}{0.05} & \manifoldVal[2.25em]{74.88}{2.63} & \manifoldVal{1.00}{0.00}\\
Manifold & \manifoldVal{0.07}{0.01} & \manifoldVal[2.50em]{5.37}{0.88} & \manifoldVal{2.58}{0.06} & \manifoldVal[2.25em]{61.40}{3.48} & \manifoldVal{0.81}{0.00} & \manifoldVal{0.72}{0.02} & \manifoldVal[2.50em]{73.53}{2.64} & \manifoldVal{0.58}{0.03} & \manifoldVal[2.25em]{73.54}{3.07} & \manifoldVal{0.85}{0.01}\\
Linear Interp. & \manifoldVal{0.19}{0.01} & \manifoldVal[2.50em]{16.28}{2.35} & \manifoldVal{3.47}{0.04} & \manifoldVal[2.25em]{28.84}{2.40}\rtflag & \manifoldVal{0.78}{0.01} & \manifoldVal{\textbf{0.99}}{0.00} & \manifoldVal[2.50em]{\textbf{100.00}}{0.00} & \manifoldVal{0.65}{0.01} & \manifoldVal[2.25em]{24.14}{2.56}\rtflag & \manifoldVal{0.92}{0.01}\\
GAGA & \manifoldVal{0.20}{0.03} & \manifoldVal[2.50em]{14.82}{2.77} & \manifoldVal{1.85}{0.05} & \manifoldVal[2.25em]{25.05}{3.66}\rtflag & \manifoldVal{0.76}{0.01} & \manifoldVal{\textbf{0.99}}{0.01} & \manifoldVal[2.50em]{\textbf{100.00}}{0.00} & \manifoldVal{0.62}{0.01} & \manifoldVal[2.25em]{25.19}{3.20}\rtflag & \manifoldVal{0.94}{0.01}\\
Regression & \manifoldVal{0.31}{0.02} & \manifoldVal[2.50em]{\textbf{42.06}}{2.37} & \manifoldVal{2.88}{0.06} & \manifoldVal[2.25em]{61.86}{2.58} & \manifoldVal{\textbf{0.47}}{0.01} & \manifoldVal{0.52}{0.03} & \manifoldVal[2.50em]{51.47}{2.39} & \manifoldVal{0.72}{0.01} & \manifoldVal[2.25em]{74.81}{2.59} & \manifoldVal{0.74}{0.01}\\
\ours & \manifoldVal{0.27}{0.02} & \manifoldVal[2.50em]{25.83}{3.05} & \manifoldVal{2.42}{0.04} & \manifoldVal[2.25em]{63.79}{2.72} & \manifoldVal{0.65}{0.01} & \manifoldVal{0.63}{0.05} & \manifoldVal[2.50em]{58.17}{2.56} & \manifoldVal{0.85}{0.03} & \manifoldVal[2.25em]{74.39}{2.03} & \manifoldVal{\textbf{0.67}}{0.01}\\
\bottomrule[.55pt]
\end{tabular}\par
\vspace{5pt}
\noindent\begin{tabular}{w{l}{69pt}w{c}{33.75pt}w{c}{41.5pt}w{c}{33.75pt}w{c}{40.5pt}w{c}{33.5pt}@{\hspace{10pt}}w{c}{33.75pt}w{c}{41.5pt}w{c}{33.75pt}w{c}{40.5pt}w{c}{33.5pt}}
\toprule[.6pt]\noalign{\vskip .75pt}
\band{Ages} & \multicolumn{5}{c}{\band{Llama 3.1 8B}\enspace\lite{L28}} & \multicolumn{5}{c}{\band{Qwen2.5 7B}\enspace\lite{L24}}\\
\cmidrule(lr){2-6}\cmidrule(lr){7-11}
\headrow \textbf{Method} & \textbf{\stScore$\uparrow$} & \textbf{\stAcc{} (\%)$\uparrow$} & $E_{\rm BC}\downarrow$ & \textbf{MMLU$\uparrow$} & \textbf{\stErrHead} & \textbf{\stScore$\uparrow$} & \textbf{\stAcc{} (\%)$\uparrow$} & $E_{\rm BC}\downarrow$ & \textbf{MMLU$\uparrow$} & \textbf{\stErrHead}\\
\lite{\textit{No steering}} & 0.00 & 0.00 & \textemdash & 63.16 & 1.00 & 0.00 & 0.00 & \textemdash & 76.49 & 1.00\\
\thinrule
CAA & \manifoldVal{0.00}{0.00} & \manifoldVal[2.50em]{0.00}{0.00} & \manifoldVal{0.06}{0.00} & \manifoldVal[2.25em]{62.67}{3.62} & \manifoldVal{1.00}{0.01} & \manifoldVal{0.00}{0.00} & \manifoldVal[2.50em]{0.28}{0.16} & \manifoldVal{0.05}{0.00} & \manifoldVal[2.25em]{75.18}{2.36} & \manifoldVal{1.02}{0.01}\\
RepE & \manifoldVal{0.00}{0.00} & \manifoldVal[2.50em]{0.00}{0.00} & \manifoldVal{0.06}{0.00} & \manifoldVal[2.25em]{61.12}{2.65} & \manifoldVal{0.99}{0.01} & \manifoldVal{0.00}{0.00} & \manifoldVal[2.50em]{0.00}{0.00} & \manifoldVal{0.04}{0.00} & \manifoldVal[2.25em]{76.82}{2.71} & \manifoldVal{0.99}{0.01}\\
MiMiC & \manifoldVal{0.98}{0.00} & \manifoldVal[2.50em]{99.66}{0.03} & \manifoldVal{0.72}{0.01} & \manifoldVal[2.25em]{63.58}{3.25} & \manifoldVal{0.42}{0.00} & \manifoldVal{0.97}{0.01} & \manifoldVal[2.50em]{98.62}{0.35} & \manifoldVal{0.58}{0.02} & \manifoldVal[2.25em]{74.82}{2.15} & \manifoldVal{0.46}{0.01}\\
Linear-AcT & \manifoldVal{\textbf{0.99}}{0.00} & \manifoldVal[2.50em]{\textbf{100.00}}{0.00} & \manifoldVal{0.72}{0.00} & \manifoldVal[2.25em]{64.21}{3.24} & \manifoldVal{0.44}{0.00} & \manifoldVal{0.98}{0.00} & \manifoldVal[2.50em]{99.54}{0.12} & \manifoldVal{0.67}{0.01} & \manifoldVal[2.25em]{73.91}{3.08} & \manifoldVal{0.51}{0.00}\\
Angular & \manifoldVal{0.90}{0.00} & \manifoldVal[2.50em]{92.21}{0.33} & \manifoldVal{0.64}{0.00} & \manifoldVal[2.25em]{64.14}{3.62} & \manifoldVal{0.50}{0.01} & \manifoldVal{0.87}{0.02} & \manifoldVal[2.50em]{89.76}{1.24} & \manifoldVal{0.42}{0.01} & \manifoldVal[2.25em]{76.21}{2.64} & \manifoldVal{0.57}{0.01}\\
Curveball & \manifoldVal{0.66}{0.01} & \manifoldVal[2.50em]{69.28}{0.81} & \manifoldVal{2.08}{0.01} & \manifoldVal[2.25em]{63.79}{2.36} & \manifoldVal{0.66}{0.01} & \manifoldVal{0.72}{0.03} & \manifoldVal[2.50em]{74.38}{2.17} & \manifoldVal{1.36}{0.04} & \manifoldVal[2.25em]{74.96}{1.83} & \manifoldVal{0.72}{0.02}\\
Manifold & \manifoldVal{0.96}{0.00} & \manifoldVal[2.50em]{99.26}{0.08} & \manifoldVal{0.62}{0.01} & \manifoldVal[2.25em]{65.68}{2.01} & \manifoldVal{0.53}{0.00} & \manifoldVal{0.95}{0.01} & \manifoldVal[2.50em]{97.84}{0.56} & \manifoldVal{0.48}{0.02} & \manifoldVal[2.25em]{75.67}{3.12} & \manifoldVal{0.49}{0.01}\\
Linear Interp. & \manifoldVal{\textbf{0.99}}{0.00} & \manifoldVal[2.50em]{\textbf{100.00}}{0.00} & \manifoldVal{0.67}{0.00} & \manifoldVal[2.25em]{34.25}{0.91}\rtflag & \manifoldVal{0.38}{0.00} & \manifoldVal{\textbf{0.99}}{0.00} & \manifoldVal[2.50em]{\textbf{100.00}}{0.00} & \manifoldVal{0.56}{0.01} & \manifoldVal[2.25em]{28.72}{1.84}\rtflag & \manifoldVal{0.40}{0.01}\\
GAGA & \manifoldVal{\textbf{0.99}}{0.00} & \manifoldVal[2.50em]{\textbf{100.00}}{0.00} & \manifoldVal{0.75}{0.00} & \manifoldVal[2.25em]{34.39}{1.61}\rtflag & \manifoldVal{0.38}{0.01} & \manifoldVal{\textbf{0.99}}{0.00} & \manifoldVal[2.50em]{\textbf{100.00}}{0.00} & \manifoldVal{0.63}{0.01} & \manifoldVal[2.25em]{30.40}{1.58}\rtflag & \manifoldVal{0.43}{0.00}\\
Regression & \manifoldVal{0.92}{0.00} & \manifoldVal[2.50em]{\textbf{100.00}}{0.00} & \manifoldVal{0.69}{0.00} & \manifoldVal[2.25em]{55.70}{2.51}\rtflag & \manifoldVal{0.48}{0.00} & \manifoldVal{0.91}{0.01} & \manifoldVal[2.50em]{92.75}{0.31} & \manifoldVal{0.60}{0.02} & \manifoldVal[2.25em]{75.44}{2.36} & \manifoldVal{0.47}{0.01}\\
\ours & \manifoldVal{0.91}{0.00} & \manifoldVal[2.50em]{94.49}{0.30} & \manifoldVal{0.59}{0.00} & \manifoldVal[2.25em]{64.84}{1.85} & \manifoldVal{\textbf{0.21}}{0.01} & \manifoldVal{0.93}{0.01} & \manifoldVal[2.50em]{96.38}{0.72} & \manifoldVal{0.51}{0.02} & \manifoldVal[2.25em]{75.95}{2.28} & \manifoldVal{\textbf{0.14}}{0.01}\\
\bottomrule[.55pt]
\end{tabular}\par
\endgroup

\tblnote{$E_{\rm BC}$ sums the Bhattacharyya distances from the output distributions along the path to the behavior manifold \citep[Eq.~3]{wurgaft2026manifold}. GAGA requires a shared target vocabulary.}

\clearpage
\section{Paired targets and preserved attributes}
\label[appendix]{app:correspondence}

\subsection{Task accuracy, counterfactual error and target variance}
\label[appendix]{app:geometry-bench}

\begingroup\setlength{\parskip}{1.3pt}\setlength{\smallskipamount}{2pt}
\begingroup\captionsetup{type=table,singlelinecheck=false}
\caption{\textbf{Accuracy, paired error and target variance.} Panel (a) averages the two models in \cref{tab:generation,tab:qa,tab:persona,tab:manifold}, with ten model--task pairs for persona. Panel (c) uses test data at the selected strength. Bold marks the best result in (a) and (b) and the ratio closest to one in (c). Daggers flag MMLU drops above four points (\cref{tab:manifold}). Dashes mark missing results.}
\label{tab:geometry-bench}\endgroup\vspace{-5pt}
\begingroup
\setlength{\parskip}{0pt}
\paneltitle{(a) Mean counterfactual error $\downarrow$ \enspace\lite{\normalfont Unsteered = 1.000}}
\rtstyle{9.1}{9.88}
\setlength{\tabcolsep}{2pt}
\noindent\begin{fullresult}{24}{l*{11}{c}}
\toprule[.65pt]
\headrow\band{Task} & \textbf{CAA} & \textbf{RepE} & \textbf{MiMiC} & \textbf{Lin.-AcT} & \textbf{Angular} & \textbf{Curveball} & \textbf{Manifold} & \textbf{Interp.} & \textbf{GAGA} & \textbf{Regression} & \textcolor{violet}{\textbf{Ours}}\\
\thinrule
TruthfulQA & 0.395 & 0.420 & 0.415 & 0.385 & 0.415 & 0.400 & 0.405 & \textbf{0.330} & \lite{---} & {1.000} & \cellcolor{stOurs}0.350\\
\thinrule
Weekdays & 1.020 & 0.985 & 1.605 & 0.790 & 0.865 & 0.870 & 0.685 & 0.720 & 0.710 & 0.595 & \cellcolor{stOurs}\textbf{0.300}\\
Months & 1.015 & 0.995 & 0.885 & 0.715 & 0.825 & 0.880 & 0.665 & 0.665 & 0.660 & 0.530 & \cellcolor{stOurs}\textbf{0.335}\\
Letters & 1.030 & 1.005 & 0.955 & 1.085 & 0.970 & 0.990 & 0.830 & 0.850 & 0.850 & \textbf{0.605} & \cellcolor{stOurs}0.660\\
Ages & 1.010 & 0.990 & 0.440 & 0.475 & 0.535 & 0.690 & 0.510 & 0.390 & 0.405 & 0.475 & \cellcolor{stOurs}\textbf{0.175}\\
\thinrule
Emotion & {1.000} & 1.000 & 1.000 & 1.000 & \lite{---} & 1.000 & \lite{---} & \lite{---} & \lite{---} & 0.555 & \cellcolor{stOurs}\textbf{0.500}\\
Yelp & {1.000} & 1.005 & {1.000} & 1.000 & \lite{---} & 1.000 & \lite{---} & \lite{---} & \lite{---} & 0.840 & \cellcolor{stOurs}\textbf{0.820}\\
\thinrule
Persona (5) & 0.777 & 1.009 & 0.873 & 0.840 & 0.743 & 0.833 & 0.781 & 0.585 & \lite{---} & \textbf{0.208} & \cellcolor{stOurs}0.214\\
\thinrule
TAQA & 0.890 & 0.980 & 0.855 & 0.835 & 0.910 & 0.965 & 1.295 & 2.170 & \lite{---} & 0.855 & \cellcolor{stOurs}\textbf{0.810}\\
CLaS & 0.810 & 0.985 & 0.655 & 0.740 & 0.885 & 0.825 & 0.795 & 0.690 & \lite{---} & 0.600 & \cellcolor{stOurs}\textbf{0.515}\\
OR-Bench & 0.705 & 1.000 & 0.580 & 0.660 & 1.015 & 0.770 & 0.705 & 0.775 & \lite{---} & 0.595 & \cellcolor{stOurs}\textbf{0.385}\\
\bottomrule[.55pt]
\end{fullresult}
\par
\fontsize{10}{12}\selectfont
\paneltitle{(b) Target accuracy (\%) and counterfactual error by model}
\rtstyle{9.1}{9.88}
\noindent\begin{fullresult}{26}{l*{12}{c}}
\toprule[.65pt]
 & \multicolumn{6}{c}{\band{Llama 3.1 8B}} & \multicolumn{6}{c}{\band{Qwen2.5 7B}}\\
\cmidrule(lr){2-7}\cmidrule(lr){8-13}
& \multicolumn{3}{c}{\textbf{Acc (\%)$\uparrow$}} & \multicolumn{3}{c}{\textbf{\stErrHead}} & \multicolumn{3}{c}{\textbf{Acc (\%)$\uparrow$}} & \multicolumn{3}{c}{\textbf{\stErrHead}}\\
\headrow\band{Task} & \textbf{MiMiC} & \textbf{Reg.} & \textcolor{violet}{\textbf{Ours}} & \textbf{MiMiC} & \textbf{Reg.} & \textcolor{violet}{\textbf{Ours}} & \textbf{MiMiC} & \textbf{Reg.} & \textcolor{violet}{\textbf{Ours}} & \textbf{MiMiC} & \textbf{Reg.} & \textcolor{violet}{\textbf{Ours}}\\
\thinrule
Weekdays & 38.10 & 37.96 & \cellcolor{stOurs}\textbf{57.35} & 1.69 & 0.49 & \cellcolor{stOurs}\textbf{0.37} & 59.59 & 89.59 & \cellcolor{stOurs}\textbf{91.43} & 1.52 & 0.70 & \cellcolor{stOurs}\textbf{0.23}\\
Months & 24.80 & 23.69 & \cellcolor{stOurs}\textbf{30.16} & 0.69 & 0.43 & \cellcolor{stOurs}\textbf{0.37} & 85.60 & \textbf{93.69} & \cellcolor{stOurs}92.54 & 1.08 & 0.63 & \cellcolor{stOurs}\textbf{0.30}\\
Letters & 40.46\rtflag & \textbf{42.06} & \cellcolor{stOurs}25.83 & 0.93 & \textbf{0.47} & \cellcolor{stOurs}0.65 & 53.12 & 51.47 & \cellcolor{stOurs}\textbf{58.17} & 0.98 & 0.74 & \cellcolor{stOurs}\textbf{0.67}\\
Ages & 99.66 & \textbf{100.00}\rtflag & \cellcolor{stOurs}94.49 & 0.42 & 0.48 & \cellcolor{stOurs}\textbf{0.21} & \textbf{98.62} & 92.75 & \cellcolor{stOurs}96.38 & 0.46 & 0.47 & \cellcolor{stOurs}\textbf{0.14}\\
\bottomrule[.55pt]
\end{fullresult}
\par
\fontsize{10}{12}\selectfont
\paneltitle{(c) Total variance ratio \enspace\lite{\normalfont $\operatorname{tr}(\operatorname{Cov}(H_{\rm steered}))/\operatorname{tr}(\operatorname{Cov}(H_{\rm target}))$ \enspace (target $=1$)}}
\rtstyle{9.1}{9.88}
\setlength{\tabcolsep}{2pt}
\noindent\begin{fullresult}{14}{w{l}{76pt}*{6}{w{c}{59pt}}}
\toprule[.65pt]
 & \multicolumn{3}{c}{\band{Llama 3.1 8B}} & \multicolumn{3}{c}{\band{Qwen2.5 7B}}\\
\cmidrule(lr){2-4}\cmidrule(lr){5-7}
\headrow\band{Task} & \textbf{MiMiC} & \textbf{Regression} & \textcolor{violet}{\textbf{Ours}} & \textbf{MiMiC} & \textbf{Regression} & \textcolor{violet}{\textbf{Ours}}\\
\thinrule
TruthfulQA & 1.044 & 0.912 & \cellcolor{stOurs}\textbf{0.990} & \textbf{1.045} & 0.935 & \cellcolor{stOurs}0.927\\
\thinrule
Weekdays & 18.300 & 0.824 & \cellcolor{stOurs}\textbf{0.842} & 10.100 & 0.319 & \cellcolor{stOurs}\textbf{0.892}\\
Months & 1.760 & 0.223 & \cellcolor{stOurs}\textbf{1.078} & 6.005 & 0.378 & \cellcolor{stOurs}\textbf{0.938}\\
Letters & 7.200 & \textbf{1.008} & \cellcolor{stOurs}1.540 & 1.430 & 0.784 & \cellcolor{stOurs}\textbf{0.811}\\
Ages & 1.573 & 0.019 & \cellcolor{stOurs}\textbf{1.312} & 1.433 & 0.123 & \cellcolor{stOurs}\textbf{1.128}\\
\thinrule
Emotion & {\textbf{1.000}} & 0.787 & \cellcolor{stOurs}0.958 & \textbf{1.000} & 0.457 & \cellcolor{stOurs}0.949\\
Yelp & {\textbf{1.000}} & 0.499 & \cellcolor{stOurs}0.934 & \textbf{1.000} & 0.561 & \cellcolor{stOurs}0.943\\
\thinrule
Openness & 0.916 & 0.631 & \cellcolor{stOurs}\textbf{0.974} & \textbf{1.015} & 0.495 & \cellcolor{stOurs}0.951\\
Agreeableness & 0.866 & \textbf{0.912} & \cellcolor{stOurs}0.809 & \textbf{0.940} & 0.872 & \cellcolor{stOurs}0.939\\
Deontology & 1.039 & 0.912 & \cellcolor{stOurs}\textbf{0.997} & 0.949 & \textbf{0.969} & \cellcolor{stOurs}0.958\\
Conservatism & \textbf{1.002} & 0.904 & \cellcolor{stOurs}0.915 & 0.923 & \textbf{0.933} & \cellcolor{stOurs}0.889\\
Risk aversion & 1.067 & 0.787 & \cellcolor{stOurs}\textbf{1.011} & 1.048 & 0.805 & \cellcolor{stOurs}\textbf{0.985}\\
\thinrule
TAQA & 1.057 & 0.544 & \cellcolor{stOurs}\textbf{0.966} & 1.254 & 0.938 & \cellcolor{stOurs}\textbf{0.992}\\
CLaS & 1.273 & 0.450 & \cellcolor{stOurs}\textbf{1.021} & \textbf{1.178} & 0.621 & \cellcolor{stOurs}1.180\\
\thinrule
OR-Bench & \textbf{1.018} & 0.504 & \cellcolor{stOurs}0.952 & 1.026 & 0.714 & \cellcolor{stOurs}\textbf{0.981}\\
\bottomrule[.55pt]
\end{fullresult}
\par\endgroup
\vspace{2pt}\fontsize{9.5}{10.9}\selectfont

\smallskip\noindent\textbf{When does one translation suffice?}\enspace
On the straight band, every pair has the same displacement (\cref{tab:synthetic-all}). On TruthfulQA, the displacements from false to true statements are nearly parallel (\cref{fig:axis-shapes}b). CAA's mean paired error exceeds ours by just $0.045$. On Weekdays and Months, the displacement turns with the starting point (\cref{prop:translation}), and the gap grows to about $0.7$.

\smallskip\noindent\textbf{Where an edit lands.}\enspace
On the arc, MiMiC often lands inside the target band but far from the paired point (\cref{fig:compare}c). On Ages, MiMiC achieves higher accuracy and incurs larger paired errors than our field on both models (\cref{tab:geometry-bench}b). \Cref{app:rings} explains why matching covariances leaves the pairing undetermined.

Regression has the lowest mean paired error among the baselines. {Across the 26 cases shared by all nine baselines, our mean paired error is $0.35$, compared with $0.48$ for regression.} Our field improves on it in 21 of 30 model--task pairs, including 17 of 20 outside the persona tasks. On persona, the two means are close ($0.214$ for our field and $0.208$ for regression).

\smallskip\noindent\textbf{Variance after steering.}\enspace
Regression falls below the target variance in 29 of 30 cases, consistent with \cref{lem:regression}. On Qwen Months, regression is more accurate but retains only $37.8\%$ of the target variance, compared with $93.8\%$ for our field. Overall, our field comes closest to the target variance in {16 cases, MiMiC in 10} and regression in 4.

On Weekdays, MiMiC expands the variance to $18.3$ times the target on Llama and $10.1$ times on Qwen. The covariance match in \cref{prop:mimic} holds for the full map on the fitting distribution. Panel (c) evaluates the map on test inputs at the selected strength.
\par\endgroup

\appnext{Rotation and the role of training pairs}{app:pair-ablation}

\begingroup\fontsize{9.5}{11.1}\selectfont\setlength{\parskip}{4pt}
MiMiC matches moments without a rotation in the original coordinates (\cref{prop:mimic}). Our method learns a rotation $R$ from the cross-covariance of paired states (\cref{sec:fit}). We keep the basis $U$ fitted to the original pairs, permute the training targets and refit $R$. The test pairs stay fixed. On Yelp, we shuffle within each direction to preserve target sentiment while breaking the pairing between reviews.

\begingroup
\setlength{\parskip}{0pt}
\setlength{\intextsep}{3pt}
\captionsetup{singlelinecheck=false,skip=4pt}
\begin{figure}[H]
\centering
\includegraphics[width=.90\linewidth]{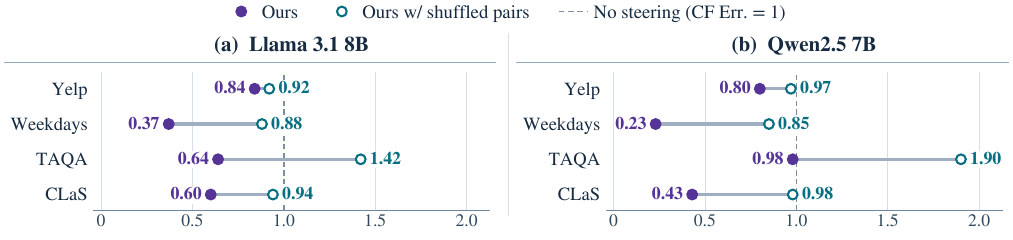}
\caption{\textbf{How shuffling training targets affects paired error.} Each line connects the two fits for one model and task. The dashed line marks the error without steering. Lower values indicate a closer match to the paired target.}
\label{fig:pair-ablation}
\end{figure}
\newcommand{\abSD}[1]{{\color{muted}\fontsize{7.05}{7.2}\selectfont\,$\pm$\,#1}}
\begin{table}[H]
\centering
\caption{\textbf{Steering with intact and shuffled training pairs.} We report means and standard deviations over five seeds. Results for MiMiC and our original fit come from \cref{tab:generation,tab:qa,tab:manifold}.}
\label{tab:pair-ablation}
\rtstyle{8.75}{10.35}
\setlength{\tabcolsep}{1pt}
\begin{fullresult}{20}{ll*{8}{c}}
\toprule[.65pt]
\multicolumn{2}{l}{\band{(a) Yelp}} & \multicolumn{2}{c}{\band{Score}\,$\uparrow$} & \multicolumn{2}{c}{\band{Acc (\%)}\,$\uparrow$} & \multicolumn{4}{c}{\band{Task-level metrics}}\\
\cmidrule(lr){3-4}\cmidrule(lr){5-6}\cmidrule(lr){7-10}
\headrow\band{Model} & \band{Method} & N$\to$P & P$\to$N & N$\to$P & P$\to$N & \band{PPL}$\downarrow$ & \band{Dist-2}$\uparrow$ & \band{MMLU}$\uparrow$ & \band{\stErrHead}\\
\thinrule
Llama & MiMiC & 0.11\abSD{0.03} & 0.01\abSD{0.00} & 10.00\abSD{1.63} & 2.00\abSD{0.94} & 40.84\abSD{2.18} & 80.94\abSD{1.88} & 63.16\abSD{0.00} & {1.00{\fontsize{7.05}{7.2}\selectfont\,$\pm$\,0.00}} \\
 & Shuffled & \textbf{0.77}\abSD{0.03} & 0.82\abSD{0.04} & \textbf{77.33}\abSD{3.55} & 82.33\abSD{3.58} & 30.16\abSD{2.44} & 60.82\abSD{5.95} & 62.25\abSD{0.91} & 0.92\abSD{0.00} \\
\rowcolor{stOurs}  & \textcolor{violet}{\textbf{Ours}} & 0.75\abSD{0.02} & \textbf{0.88}\abSD{0.02} & 76.40\abSD{3.73} & \textbf{87.20}\abSD{5.19} & 43.66\abSD{1.93} & 78.70\abSD{3.50} & 63.02\abSD{2.32} & \textbf{0.84}\abSD{0.01} \\
\thinrule
Qwen & MiMiC & 0.08\abSD{0.05} & 0.01\abSD{0.00} & 11.20\abSD{0.99} & 1.47\abSD{1.45} & 79.07\abSD{2.69} & 87.25\abSD{1.28} & 76.49\abSD{0.00} & {1.00{\fontsize{7.05}{7.2}\selectfont\,$\pm$\,0.00}} \\
 & Shuffled & 0.33\abSD{0.11} & 0.27\abSD{0.14} & 33.47\abSD{11.34} & 27.20\abSD{14.45} & 74.99\abSD{3.73} & 80.83\abSD{4.17} & 75.02\abSD{0.46} & 0.97\abSD{0.00} \\
\rowcolor{stOurs}  & \textcolor{violet}{\textbf{Ours}} & \textbf{0.62}\abSD{0.08} & \textbf{0.49}\abSD{0.01} & \textbf{44.00}\abSD{3.80} & \textbf{52.40}\abSD{2.65} & 74.39\abSD{2.95} & 85.95\abSD{2.31} & 75.37\abSD{3.47} & \textbf{0.80}\abSD{0.02} \\
\bottomrule[.6pt]
\end{fullresult}
\par\vspace{6pt}
\rtstyle{9.0}{10.35}
\setlength{\tabcolsep}{1pt}
\begin{fullresult}{16}{lll*{5}{c}}
\toprule[.65pt]
\multicolumn{8}{l}{\band{(b) Weekdays, TAQA and CLaS}}\\
\headrow\band{Task} & \band{Model} & \band{Method} & \band{Score}$\uparrow$ & \band{Acc (\%)}$\uparrow$ & \band{$E_{\rm BC}$}$\downarrow$ & \band{MMLU}$\uparrow$ & \band{\stErrHead}\\
\thinrule
\band{Weekdays} & Llama & MiMiC & 0.36\abSD{0.01} & 38.10\abSD{1.92} & 3.53\abSD{0.18} & 60.07\abSD{2.69} & 1.69\abSD{0.07} \\
 &  & Shuffled & 0.49\abSD{0.04} & 52.11\abSD{5.31} & 0.98\abSD{0.05} & 63.82\abSD{0.73} & 0.88\abSD{0.04} \\
\rowcolor{stOurs}  &  & \textcolor{violet}{\textbf{Ours}} & \textbf{0.54}\abSD{0.05} & \textbf{57.35}\abSD{1.55} & \textbf{0.96}\abSD{0.02} & 64.91\abSD{2.09} & \textbf{0.37}\abSD{0.01} \\
\arrayrulecolor{rulegrey}\cmidrule[.26pt]{2-8}\arrayrulecolor{ink}
 & Qwen & MiMiC & 0.60\abSD{0.04} & 59.59\abSD{3.20} & 2.06\abSD{0.03} & 74.25\abSD{2.49} & 1.52\abSD{0.03} \\
 &  & Shuffled & 0.87\abSD{0.02} & 88.50\abSD{2.00} & \textbf{0.54}\abSD{0.03} & 74.58\abSD{0.19} & 0.85\abSD{0.03} \\
\rowcolor{stOurs}  &  & \textcolor{violet}{\textbf{Ours}} & \textbf{0.89}\abSD{0.04} & \textbf{91.43}\abSD{2.06} & 0.62\abSD{0.02} & 72.56\abSD{1.81} & \textbf{0.23}\abSD{0.01} \\
\thinrule
\band{TAQA} & Llama & MiMiC & 0.36\abSD{0.01} & 38.95\abSD{0.50} & \lite{---} & 62.04\abSD{2.35} & 0.72\abSD{0.01} \\
 &  & Shuffled & \textbf{0.38}\abSD{0.01} & 29.09\abSD{1.40} & \lite{---} & 62.95\abSD{7.00} & 1.42\abSD{0.09} \\
\rowcolor{stOurs}  &  & \textcolor{violet}{\textbf{Ours}} & 0.37\abSD{0.01} & \textbf{41.17}\abSD{0.65} & \lite{---} & 62.18\abSD{4.43} & \textbf{0.64}\abSD{0.01} \\
\arrayrulecolor{rulegrey}\cmidrule[.26pt]{2-8}\arrayrulecolor{ink}
 & Qwen & MiMiC & \textbf{0.22}\abSD{0.01} & 20.43\abSD{0.77} & \lite{---} & 75.86\abSD{1.32} & 0.99\abSD{0.02} \\
 &  & Shuffled & 0.19\abSD{0.02} & 19.10\abSD{4.03} & \lite{---} & 74.74\abSD{0.50} & 1.90\abSD{0.14} \\
\rowcolor{stOurs}  &  & \textcolor{violet}{\textbf{Ours}} & 0.21\abSD{0.00} & \textbf{21.55}\abSD{0.14} & \lite{---} & 73.68\abSD{3.98} & \textbf{0.98}\abSD{0.01} \\
\thinrule
\band{CLaS} & Llama & MiMiC & 0.58\abSD{0.03} & 63.57\abSD{4.01} & \lite{---} & 61.40\abSD{2.41} & 0.66\abSD{0.06} \\
 &  & Shuffled & 0.53\abSD{0.11} & 53.43\abSD{15.10} & \lite{---} & 62.11\abSD{0.82} & 0.94\abSD{0.05} \\
\rowcolor{stOurs}  &  & \textcolor{violet}{\textbf{Ours}} & \textbf{0.75}\abSD{0.03} & \textbf{84.29}\abSD{2.67} & \lite{---} & 62.11\abSD{2.03} & \textbf{0.60}\abSD{0.05} \\
\arrayrulecolor{rulegrey}\cmidrule[.26pt]{2-8}\arrayrulecolor{ink}
 & Qwen & MiMiC & 0.83\abSD{0.02} & 82.14\abSD{4.79} & \lite{---} & 74.67\abSD{1.91} & 0.65\abSD{0.03} \\
 &  & Shuffled & 0.72\abSD{0.14} & 62.43\abSD{19.75} & \lite{---} & 74.74\abSD{0.00} & 0.98\abSD{0.03} \\
\rowcolor{stOurs}  &  & \textcolor{violet}{\textbf{Ours}} & \textbf{0.93}\abSD{0.01} & \textbf{94.29}\abSD{1.13} & \lite{---} & 75.30\abSD{3.08} & \textbf{0.43}\abSD{0.02} \\
\bottomrule[.6pt]
\end{fullresult}
\par\vspace{3pt}
\begin{minipage}{\linewidth}\fontsize{8.45}{9.85}\selectfont\color{muted}
N and P denote negative and positive sentiment. On CLaS, Score and Acc denote LSS and LFS. MMLU and Dist-2 are percentages. Only Weekdays uses $E_{\rm BC}$ (\cref{tab:manifold}). Dashes mark inapplicable metrics. Bold marks the best Score, Acc, $E_{\rm BC}$ or \stCFErr{}
\end{minipage}
\end{table}
\endgroup

\noindent\textbf{What the rotation learns from pairs.}
On Weekdays, our field improves on MiMiC in accuracy on both models. Counting each Yelp direction separately, the fit with intact pairs outperforms the shuffled fit in nine of ten comparisons on accuracy and eight on Score.

Shuffling raises paired error in all eight model--task pairs (\cref{fig:pair-ablation}). On TAQA, both models end up farther from their targets than they started. On Qwen Weekdays, the path stays closer to the behavior manifold after shuffling even as the endpoint moves farther from the paired target.
\par\endgroup

\clearpage
\subsection{Emotion changes at fixed intensity}
\label[appendix]{app:orbit}

\begin{figure}[H]
  \centering
  \includegraphics[width=\textwidth]{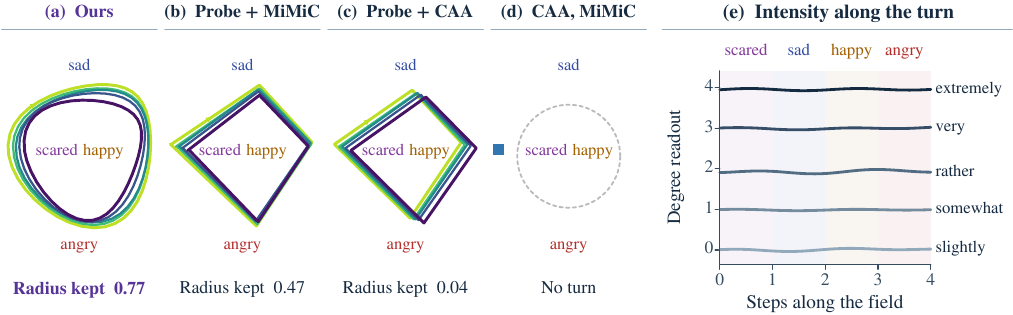}
  \caption{{\textbf{Changing emotion while preserving intensity.} Qwen phrases starting at \emph{scared} complete a full turn under our field (a) with little change in the degree readout (e). Panels (a)--(c) average trajectories within quintiles of the starting radius, from dark (inner) to light (outer). In (d), the shared baseline maps leave the phrases at the start.}}
  \label{fig:orbit}
\end{figure}

{A phrase can change from \emph{slightly scared} to \emph{slightly sad} while keeping its intensity. To test whether steering preserves this distinction, we move 100 test phrases per source emotion one step around the ring.

{For a common step, drift cancels in score differences, so $K^\top u=0$ suffices to preserve the ordering of scores (\cref{app:proof-conserve}).} For the degree readout, $\|K^\top u\|$ is as small as for a random direction. The emotion readout gives a much larger value (\cref{tab:orbit}).

With a single map, none of the five baselines reaches the next emotion. When a probe selects a map for each starting emotion, four of the five methods reach it for every phrase. The methods differ in where they place phrases within the new category. With a probe, CAA largely preserves the ranking by intensity but loses almost all of the radial ordering. Our single field moves every phrase to the next emotion while largely preserving both rankings. \Cref{fig:orbit} follows the phrases through a full turn.}

\begin{table}[H]
\centering
\caption{{\textbf{One step around the emotion ring.} Moves gives the share of phrases that reach the next emotion. Degree kept and radius kept give Spearman correlations between the initial and final values of the intensity readout and the radius $r$ in \eqref{eq:radius-direction}, respectively. {For each metric, we compute a single correlation over all 400 test phrases, pooling 100 phrases from each of the four source emotions.} A probe selects a map from the predicted source emotion. Dashes mark unreported correlations.}}
\label{tab:orbit}
\setlength{\tabcolsep}{6pt}
\rtstyle{9.0}{13.0}
\begin{tabular}{l cc cc cc}
\toprule[.65pt]
& \multicolumn{2}{c}{Moves (\%)} & \multicolumn{2}{c}{Degree kept} & \multicolumn{2}{c}{Radius kept} \\
\headrow \band{Method} & Llama & Qwen & Llama & Qwen & Llama & Qwen \\
\thinrule
\rowcolor{tabgroup}\multicolumn{7}{l}{\textit{One map for every input}} \\
CAA, RepE, MiMiC, Linear-AcT, Curveball & 0 & 0 & --- & --- & --- & --- \\
\rowcolor{tabgroup}\multicolumn{7}{l}{\textit{Detect the emotion, then steer}} \\
Probe + CAA & 100 & 100 & 0.99 & 0.94 & 0.06 & 0.04 \\
Probe + MiMiC & 100 & 100 & 0.99 & 0.98 & 0.42 & 0.47 \\
Probe + Angular Steering & 5 & 4 & --- & --- & --- & --- \\
Probe + Manifold Steering & 100 & 100 & 0.76 & 0.76 & 0.06 & 0.04 \\
Probe + Linear Interp. & 100 & 100 & {0.03} & {$-0.04$} & $-0.08$ & 0.06 \\
\thinrule
\ours & 100 & 100 & 0.98 & 0.98 & 0.74 & 0.77 \\
\bottomrule[.6pt]
\end{tabular}

\vspace{3pt}
{\footnotesize{For Llama / Qwen, $\|K^\top u\|$ is $0.02$ / $0.01$ for degree, $0.02$ / $0.02$ for random directions and $0.36$ / $0.37$ for emotion.}}
\end{table}

\clearpage
\subsection{Other rings, a helix and a funnel}
\begin{figure}[p]
  \centering
  \includegraphics[width=\textwidth]{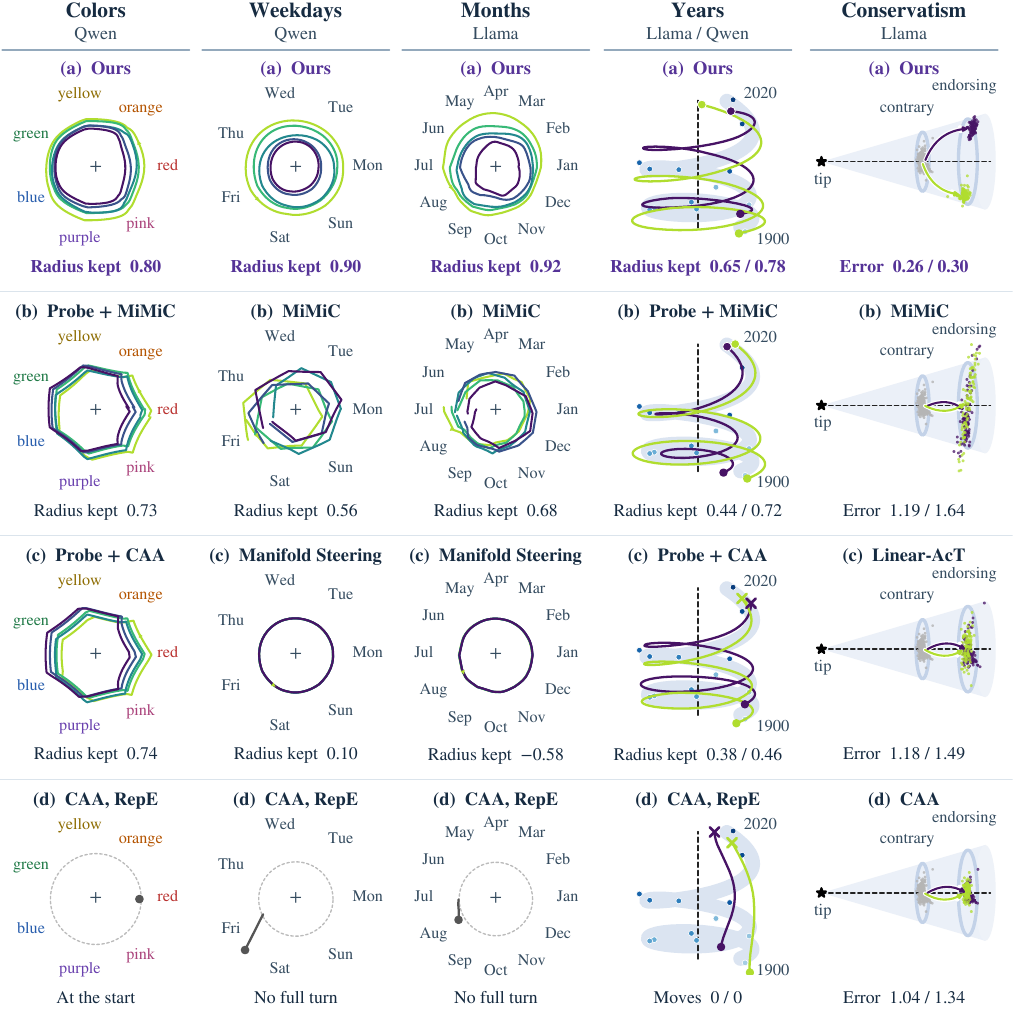}
  \caption{{\textbf{A full turn on three rings and a helix, and one step on a funnel.} The first four columns follow the convention of \cref{fig:orbit}. Paths start at red, Friday, July and 1900, respectively. We smooth the paths of our field on the color ring for display. A cross marks a path that leaves the helix. On the Llama funnel, gray marks starting states. The vertical axis separates yes (light) from no (dark) under the contrary prompt. Values follow \cref{tab:rings} and give Llama / Qwen in the last two columns.}}
  \label{fig:rings}
\end{figure}

\label[appendix]{app:rings}
\begingroup
\setlength{\parfillskip}{0pt plus .47\linewidth}
\setlength{\intextsep}{14pt}
\setlength{\parskip}{7pt}

{On the color ring and the year helix, none of the baselines with a single shared map reaches the next value (\cref{tab:rings,fig:rings}). On Weekdays and Months, our field moves the largest share of phrases to the next value on both models. Phrases that start farther from the center tend to remain farther out, with rank correlations between $0.84$ and $0.92$. On Months, Manifold Steering tends to reverse this ordering on both models.}

{On a funnel, the radius changes along the axis. We therefore compare each edited state with the state of the same input under the endorsing prompt. The cross-section error is their mean distance in units of the target spread.
On political conservatism, CAA, MiMiC and Linear-AcT all reach the endorsing cross-section, yet each misses the paired targets by more than one unit on average. Our field brings the error down to $0.26$ on Llama and $0.30$ on Qwen. In the last column of \cref{fig:rings}, the two answer groups move to opposite sides of the axis.}

\begin{table}[H]
\centering
\caption{{\textbf{Rings, the year helix and the conservatism funnel.} Entries give Llama / Qwen. Moves is the percentage of edited states assigned to the next value in representation space. Radius measures how well a step preserves radial order (\cref{tab:orbit}). On the funnel, a smaller error means a closer match to the paired target. A dagger marks methods that use a probe to select the edit. A dash indicates an unreported statistic. We use n/a for methods without a reference center.}}
\label{tab:rings}
\setlength{\tabcolsep}{1.65pt}
\rtstyle{8.4}{15.5}
\begin{tabular}{ll cccccccc>{\columncolor{stOurs}}c}
\toprule[.65pt]
\headrow \band{Ring} & & CAA & RepE & MiMiC & Linear-AcT & Angular & Curveball & Manifold & Lin.\ Interp. & \cellcolor{tabhead}Ours \\
\thinrule
Colors & Moves & 100 / 100$^\dagger$ & 0 / 0 & 100 / 100$^\dagger$ & 0 / 0 & 13 / 14$^\dagger$ & 0 / 0 & 100 / 100$^\dagger$ & 100 / 100$^\dagger$ & 100 / 100 \\
 & Radius & 0.90 / 0.74$^\dagger$ & --- & 0.73 / 0.73$^\dagger$ & --- & {0.06 / 0.11}$^\dagger$ & --- & 0.90 / 0.74$^\dagger$ & 0.05 / 0.05$^\dagger$ & 0.94 / 0.80 \\
\thinrule
{Years} & Moves & {100 / 100}$^\dagger$ & 0 / 0 & {100 / 100}$^\dagger$ & 0 / 0 & {54 / 55}$^\dagger$ & 0 / 0 & {57 / 90}$^\dagger$ & {100 / 100}$^\dagger$ & {100 / 100} \\
 & Radius & {0.38 / 0.46}$^\dagger$ & --- & {0.44 / 0.72}$^\dagger$ & --- & {0.31 / 0.58}$^\dagger$ & --- & {0.28 / 0.36}$^\dagger$ & {$-$0.03 / $-$0.04}$^\dagger$ & {0.65 / 0.78} \\
\thinrule
Weekdays & Moves & 2 / 1 & 2 / 0 & 45 / 66 & 31 / 78 & 45 / 68 & 20 / 64 & 40 / 80 & 43 / 80 & 88 / 84 \\
 & Radius & --- & --- & 0.51 / 0.56 & 0.53 / 0.48 & 0.31 / 0.51 & 0.62 / 0.44 & $-$0.24 / 0.10 & n/a & 0.84 / 0.90 \\
\thinrule
Months & Moves & 0 / 0 & 0 / 0 & 40 / 75 & 32 / 41 & 45 / 50 & 19 / 70 & 22 / 80 & 22 / 60 & 85 / 94 \\
 & Radius & --- & --- & 0.68 / 0.76 & 0.74 / 0.89 & 0.77 / 0.16 & 0.75 / 0.92 & $-$0.58 / $-$0.49 & n/a & 0.92 / 0.89 \\
\thinrule
{Conservatism} & Moves & {100 / 100} & {0 / 0} & {100 / 100} & {100 / 100} & {0 / 1} & {100 / 100} & {100 / 100}$^\dagger$ & {100 / 100}$^\dagger$ & {100 / 100} \\
 & Error & {1.04 / 1.34} & --- & {1.19 / 1.64} & {1.18 / 1.49} & --- & {1.03 / 1.31} & {1.04 / 1.34}$^\dagger$ & {0.99 / 1.00}$^\dagger$ & {0.26 / 0.30} \\
\bottomrule[.6pt]
\end{tabular}
\end{table}

\paragraph{Why matching moments leaves the pairing open.}
Consider two planar cross-sections with centers $a$ and $b$ and the same isotropic covariance $\sigma^2 I$. Write an input as $a+z$, where $z$ is its offset from the center. For any rotation $R$, the maps
\[
  T_{\mathrm{match}}(a+z)=b+z
  \qquad\text{and}\qquad
  T_R(a+z)=b+Rz
\]
give the same target mean and covariance. Yet a half-turn sends $z$ to $-z$, placing the two images of the same input $2\|z\|$ apart. MiMiC chooses $T_{\mathrm{match}}$, which minimizes displacement in this example (\cref{prop:mimic}). Our field estimates $R$ from the observed pairs in \eqref{eq:closed-form}. This distinction also helps explain the gap between accuracy and paired error in \cref{tab:geometry-bench}b.

\par\endgroup
\clearpage
\begingroup
\setlength{\parskip}{0pt}
\captionsetup{type=table,skip=8pt,singlelinecheck=false,labelfont=normalfont}
\caption{{\textbf{Predicting paired targets on two rings.} Acc reports top-1 output accuracy. Panel (a) gives one-step means and sample standard deviations over five seeds. Panel (b) compares mean results $k$ steps ahead for two paths with the same one-step map.}}
\label{tab:cycle-tests}
\newcommand{\emoMid}{\stat{45.5}{2.8} & \stat{0.627}{0.020} & \stat{\textbf{15.1}}{2.0} & \stat{0.671}{0.023}}
\newcommand{\emoOur}{\stat{\textbf{48.3}}{3.1} & \stat{\textbf{0.508}}{0.034} & \stat{13.1}{1.9} & \stat{\textbf{0.579}}{0.046}}
\newcommand{\monMid}{\stat{30.9}{1.2} & \stat{0.755}{0.009} & \stat{68.7}{2.9} & \stat{0.859}{0.015}}
\newcommand{\monOur}{\stat{\textbf{35.9}}{4.3} & \stat{\textbf{0.431}}{0.009} & \stat{\textbf{94.7}}{1.7} & \stat{\textbf{0.388}}{0.004}}
\newcommand{\monUnit}{35.9 & 0.431 & 94.7 & 0.388}
\newcommand{\monTwoLine}{0.0 & 1.447 & 0.1 & 1.661}
\newcommand{\monTwoFlow}{\textbf{30.6} & \textbf{0.420} & \textbf{92.3} & \textbf{0.445}}
\newcommand{\monThreeLine}{0.8 & 1.850 & 6.8 & 2.262}
\newcommand{\monThreeFlow}{\textbf{34.6} & \textbf{0.384} & \textbf{89.6} & \textbf{0.442}}
\newcommand{\monFourLine}{0.0 & 2.706 & 0.5 & 3.117}
\newcommand{\monFourFlow}{\textbf{30.1} & \textbf{0.393} & \textbf{86.2} & \textbf{0.449}}
\newcommand{\emoUnit}{48.3 & 0.508 & 13.1 & 0.579}
\newcommand{\emoTwoLine}{5.9 & 1.721 & 4.2 & 1.874}
\newcommand{\emoTwoFlow}{\textbf{44.6} & \textbf{0.496} & \textbf{13.3} & \textbf{0.607}}
\newcommand{\emoThreeLine}{0.8 & 2.776 & 3.0 & 2.691}
\newcommand{\emoThreeFlow}{\textbf{34.7} & \textbf{0.524} & \textbf{8.3} & \textbf{0.615}}
\newcommand{\stat}[2]{#1{\fontsize{6.8}{7.1}\selectfont\,$\pm$\,#2}}
\rtstyle{9.0}{14.5}
\setlength{\tabcolsep}{\dimexpr(\linewidth-460pt)/16\relax}
\newcommand{\gflow}{\rowcolor{stOurs}}
\noindent\begin{tabular}{w{l}{50pt}w{l}{83pt}w{c}{42pt}w{c}{29pt}*{4}{w{c}{64pt}}}
\toprule[.6pt]
\multicolumn{4}{l}{\textbf{(a) One map for all categories}} &\multicolumn{2}{c}{\textbf{Llama 3.1 8B}}&\multicolumn{2}{c}{\textbf{Qwen2.5 7B}}\\
\headrow \textbf{Task}&\textbf{Method}&\textbf{Offset}&\textbf{Labels}& Acc (\%)$\uparrow$ & \stErrHead & Acc (\%)$\uparrow$ & \stErrHead\\
\thinrule
Emotion & MidSteer & $+1$ & 4 & \emoMid\\
\gflow Emotion & Ours & $+1$ & 4 & \emoOur\\
Months & MidSteer & $+1$ & 12 & \monMid\\
\gflow Months & Ours & $+1$ & 12 & \monOur\\
\midrule[.5pt]
\multicolumn{4}{l}{\textbf{(b) Multi-step prediction}}&\multicolumn{2}{c}{\textbf{Llama 3.1 8B}}&\multicolumn{2}{c}{\textbf{Qwen2.5 7B}}\\
\headrow \textbf{Task}&\textbf{Method}&\textbf{Offset}&$t$& Acc (\%)$\uparrow$ & \stErrHead & Acc (\%)$\uparrow$ & \stErrHead\\
\thinrule
Months & Both & $+1$ & $1$ & \monUnit\\
Months & Straight line & $+2$ & $2$ & \monTwoLine\\
\gflow Months & Affine flow & $+2$ & $2$ & \monTwoFlow\\
Months & Straight line & $+3$ & $3$ & \monThreeLine\\
\gflow Months & Affine flow & $+3$ & $3$ & \monThreeFlow\\
Months & Straight line & $+4$ & $4$ & \monFourLine\\
\gflow Months & Affine flow & $+4$ & $4$ & \monFourFlow\\
\thinrule
Emotion & Both & $+1$ & $1$ & \emoUnit\\
Emotion & Straight line & $+2$ & $2$ & \emoTwoLine\\
\gflow Emotion & Affine flow & $+2$ & $2$ & \emoTwoFlow\\
Emotion & Straight line & $+3$ & $3$ & \emoThreeLine\\
\gflow Emotion & Affine flow & $+3$ & $3$ & \emoThreeFlow\\
\bottomrule[.6pt]
\end{tabular}\par
\endgroup
\begingroup
\setlength{\parskip}{8pt}
\setlength{\parfillskip}{0pt plus .47\linewidth}
\vspace{4pt}
\noindent\textbf{Months across three evaluations.} We use 504 test prompts per seed (\cref{tab:sizes}) and edit the month token at layer 28 in Llama and layer 24 in Qwen. For \stCFErr{} in \cref{tab:manifold}, we use 1,056 pairs, 16 for each of 66 source--target combinations.\par
\begingroup
\setlength{\tabcolsep}{4pt}
\rtstyle{9}{15.5}
\noindent\begin{tabular}{w{l}{36pt}w{l}{192pt}w{l}{33pt}w{l}{\dimexpr\linewidth-293pt\relax}}
\toprule[.6pt]
\headrow \band{Table} & \band{Intervention} & \band{Metric} & \band{Success criterion}\\
\thinrule
\cref{tab:manifold} & All methods may use the source and target months. & Acc & The top-1 output is the requested target month.\\
\rowcolor{tabgroup}\cref{tab:rings} & Our field is global. Baselines may use local maps. & Moves & The next month's centroid is closest in polar angle.\\
\cref{tab:cycle-tests} & Each method fits one map to all 12 transitions. & Acc & The top-1 output is the month $k$ steps ahead.\\
\bottomrule[.6pt]
\end{tabular}\par
\endgroup
\noindent\textbf{One step around a ring.} In \cref{tab:cycle-tests}a, both methods fit one map to balanced successor pairs without a source classifier. We use the same examples and layers (\cref{tab:sizes}). For MidSteer~\citep{gaintseva2026midsteer}, we pair class indicators with their successors, use the pseudoinverse in their Eq.~(19) and check the rank and relative residual of the covariance system. Our field has lower paired error in all four comparisons and higher accuracy in three, with Qwen on Emotion the exception.

\noindent\textbf{Following the path.} In \cref{tab:cycle-tests}b, both paths use our one-step map $T_1$ from panel (a). For each offset $k$, we compare the iterated map $T_1^k(h)$ and the straight line $h+k[T_1(h)-h]$ against the target $k$ steps ahead in unseen contexts. At every tested offset beyond one step, the flow gives lower paired error on both models. For example, four months ahead, Qwen predicts the correct month in $86.2\%$ of cases along the flow, compared with $0.5\%$ along the straight line.\par
\endgroup

\clearpage

\clearpage
\section{Source information and MMLU budgets}
\label[appendix]{app:controls}

\subsection{Edits selected by a source classifier}
\label[appendix]{app:probe-assisted}

\begingroup\captionsetup{type=table}\caption{\textbf{Choosing an edit with a probe.} The probe predicts the source category. We rank methods that work without this information separately in \cref{tab:steering,tab:generation}.}\label{tab:probe-assisted}\endgroup
\begingroup
\setlength{\parskip}{0pt}
\rtstyle{9.25}{15.5}
\setlength{\tabcolsep}{\dimexpr(\linewidth-447.25pt)/18\relax}
\noindent\begin{tabular}{w{l}{82pt}*{2}{w{c}{42pt}}*{2}{w{c}{47pt}}w{c}{51pt}*{2}{w{c}{47pt}}w{c}{42pt}}
\toprule[.65pt]
\band{(a) Emotion} & \multicolumn{2}{c}{\band{\stScore}\,$\uparrow$} & \multicolumn{2}{c}{\band{\stAcc{} (\%)}\,$\uparrow$} & \multicolumn{4}{c}{\band{Task-level metrics}}\\
\cmidrule(lr){2-3}\cmidrule(lr){4-5}\cmidrule(lr){6-9}
\headrow \band{Method} & Forward & Backward & Forward & Backward & PPL\,$\downarrow$ & Dist-2\,$\uparrow$ & MMLU\,$\uparrow$ & \stErrHead\\
\rowcolor{tabgroup}\multicolumn{9}{l}{\band{Llama 3.1 8B}\enspace\lite{L18}}\\
CAA + Probe & 0.45\rtpm{0.04} & 0.30\rtpm{0.04} & 51.14\rtpm{1.43} & 30.95\rtpm{3.13} & 23.33\rtpm{1.10} & 51.05\rtpm{3.83} & 63.23\rtpm{3.50} & \textemdash\\
MiMiC + Probe & 0.71\rtpm{0.04} & 0.64\rtpm{0.09} & 78.35\rtpm{1.62} & 69.43\rtpm{0.62} & 20.99\rtpm{0.73} & 43.84\rtpm{2.07} & 61.54\rtpm{1.78} & 0.46\rtpm{0.02}\\
Angular + Probe & 0.38\rtpm{0.04} & 0.28\rtpm{0.01} & 40.82\rtpm{2.37} & 31.96\rtpm{3.42} & 23.37\rtpm{0.64} & 54.64\rtpm{2.24} & 63.16\rtpm{2.93} & 1.06\rtpm{0.01}\\
Manifold + Probe & 0.47\rtpm{0.04} & 0.29\rtpm{0.04} & 51.27\rtpm{3.16} & 31.58\rtpm{2.96} & 23.25\rtpm{0.77} & 51.34\rtpm{1.87} & 60.70\rtpm{1.61} & \textemdash\\
Lin. Interp. + Probe & 0.30\rtpm{0.02} & 0.15\rtpm{0.06} & 27.47\rtpm{2.39} & 14.18\rtpm{1.99} & 32.53\rtpm{0.68} & 37.55\rtpm{2.32} & 62.39\rtpm{2.95} & 0.75\rtpm{0.01}\\
\thinrule
\rowcolor{tabgroup}\multicolumn{9}{l}{\band{Qwen2.5 7B}\enspace\lite{L22}}\\
CAA + Probe & 0.60\rtpm{0.03} & 0.58\rtpm{0.09} & 69.49\rtpm{2.14} & 62.97\rtpm{2.52} & 47.99\rtpm{0.66} & 53.43\rtpm{1.44} & 75.51\rtpm{1.35} & \textemdash\\
MiMiC + Probe & 0.36\rtpm{0.05} & 0.42\rtpm{0.09} & 32.15\rtpm{2.54} & 40.63\rtpm{1.28} & 60.98\rtpm{2.46} & 44.30\rtpm{2.00} & 74.95\rtpm{1.18} & 0.51\rtpm{0.01}\\
Angular + Probe & 0.09\rtpm{0.05} & 0.09\rtpm{0.02} & 11.77\rtpm{2.30} & 6.65\rtpm{0.92} & 59.01\rtpm{3.05} & 57.14\rtpm{3.08} & 74.67\rtpm{1.25} & 1.08\rtpm{0.02}\\
Manifold + Probe & 0.12\rtpm{0.03} & 0.05\rtpm{0.02} & 14.11\rtpm{2.65} & 4.94\rtpm{1.43} & 48.19\rtpm{2.34} & 56.01\rtpm{3.37} & 73.75\rtpm{1.67} & \textemdash\\
Lin. Interp. + Probe & 0.05\rtpm{0.03} & 0.04\rtpm{0.01} & 4.94\rtpm{1.43} & 3.10\rtpm{1.44} & 54.57\rtpm{1.56} & 56.14\rtpm{1.38} & 76.49\rtpm{3.01} & 0.75\rtpm{0.03}\\
\bottomrule[.55pt]
\end{tabular}\par
\endgroup
\vspace{14pt}
\begingroup
\setlength{\parskip}{0pt}
\rtstyle{9.25}{15.5}
\setlength{\tabcolsep}{\dimexpr(\linewidth-447.25pt)/18\relax}
\noindent\begin{tabular}{w{l}{82pt}*{2}{w{c}{42pt}}*{2}{w{c}{47pt}}w{c}{51pt}*{2}{w{c}{47pt}}w{c}{42pt}}
\toprule[.65pt]
\band{(b) Yelp} & \multicolumn{2}{c}{\band{\stScore}\,$\uparrow$} & \multicolumn{2}{c}{\band{\stAcc{} (\%)}\,$\uparrow$} & \multicolumn{4}{c}{\band{Task-level metrics}}\\
\cmidrule(lr){2-3}\cmidrule(lr){4-5}\cmidrule(lr){6-9}
\headrow \band{Method} & N$\to$P & P$\to$N & N$\to$P & P$\to$N & PPL\,$\downarrow$ & Dist-2\,$\uparrow$ & MMLU\,$\uparrow$ & \stErrHead\\
\rowcolor{tabgroup}\multicolumn{9}{l}{\band{Llama 3.1 8B}\enspace\lite{L18}}\\
CAA + Probe & 0.34\rtpm{0.02} & 0.39\rtpm{0.06} & 32.53\rtpm{5.49} & 30.93\rtpm{3.70} & 40.91\rtpm{1.02} & 82.54\rtpm{1.46} & 66.81\rtpm{2.70} & \textemdash\\
MiMiC + Probe & 0.59\rtpm{0.05} & 0.60\rtpm{0.03} & 58.40\rtpm{1.98} & 58.80\rtpm{4.51} & 45.82\rtpm{1.03} & 76.89\rtpm{1.28} & 62.74\rtpm{3.11} & 0.82\rtpm{0.03}\\
Angular + Probe & 0.45\rtpm{0.04} & 0.44\rtpm{0.07} & 41.87\rtpm{3.51} & 42.80\rtpm{1.91} & 40.59\rtpm{1.01} & 81.19\rtpm{1.70} & 61.82\rtpm{3.02} & 1.01\rtpm{0.02}\\
Manifold + Probe & 0.32\rtpm{0.04} & 0.32\rtpm{0.08} & 30.80\rtpm{3.90} & 32.67\rtpm{5.52} & 43.20\rtpm{1.98} & 81.97\rtpm{3.26} & 63.93\rtpm{2.60} & \textemdash\\
Lin. Interp. + Probe & 0.12\rtpm{0.03} & 0.01\rtpm{0.00} & 14.00\rtpm{2.26} & 0.93\rtpm{0.76} & 42.25\rtpm{0.85} & 80.55\rtpm{3.68} & 67.58\rtpm{2.39} & 0.84\rtpm{0.01}\\
\thinrule
\rowcolor{tabgroup}\multicolumn{9}{l}{\band{Qwen2.5 7B}\enspace\lite{L22}}\\
CAA + Probe & 0.65\rtpm{0.05} & 0.65\rtpm{0.06} & 68.27\rtpm{4.68} & 65.07\rtpm{0.37} & 81.99\rtpm{2.81} & 85.53\rtpm{2.18} & 74.25\rtpm{0.77} & \textemdash\\
MiMiC + Probe & 0.36\rtpm{0.07} & 0.04\rtpm{0.02} & 40.13\rtpm{1.91} & 6.00\rtpm{2.54} & 152.86\rtpm{3.74} & 62.13\rtpm{5.06} & 76.63\rtpm{3.06} & 0.91\rtpm{0.02}\\
Angular + Probe & 0.20\rtpm{0.02} & 0.16\rtpm{0.02} & 20.80\rtpm{2.92} & 17.20\rtpm{4.04} & 68.83\rtpm{4.87} & 86.51\rtpm{1.75} & 74.46\rtpm{3.92} & 1.02\rtpm{0.03}\\
Manifold + Probe & 0.14\rtpm{0.03} & 0.01\rtpm{0.00} & 13.20\rtpm{1.59} & 1.47\rtpm{1.10} & 74.61\rtpm{2.07} & 86.54\rtpm{2.21} & 75.16\rtpm{3.52} & \textemdash\\
Lin. Interp. + Probe & 0.13\rtpm{0.04} & 0.01\rtpm{0.00} & 13.47\rtpm{2.08} & 1.73\rtpm{1.12} & 76.50\rtpm{1.84} & 88.21\rtpm{1.75} & 75.51\rtpm{0.76} & 0.91\rtpm{0.02}\\
\bottomrule[.55pt]
\end{tabular}\par
\endgroup

\paragraph{Why the starting category matters.}
Give each edge of the emotion cycle in \cref{tab:generation} equal weight and write $h_5=h_1$. The displacements cancel, giving $\tfrac14\sum_{i=1}^4(h_{i+1}-h_i)=0$. {On Yelp, the two directions of each pair cancel in the mean displacement. Their contributions to the cross-covariance of the whitened pairs are transposes of each other and need not cancel. We use this cross-covariance to estimate the rotation in~\eqref{eq:closed-form}. At a fixed $t$, the resulting displacement can vary with the input (\cref{eq:steer}). A probe lets CAA choose a translation for each starting category.}

The probe substantially improves CAA on both models (\cref{tab:generation,tab:probe-assisted}). On Llama, our field remains more accurate in both directions on Emotion and Yelp. On Qwen, CAA with a probe leads our field in all four comparisons.

\tblnote{Directions and metrics follow \cref{tab:generation}. Score gives target probability on a 0--1 scale. Acc, Dist-2 and MMLU are percentages.}

\appnext{MMLU budgets for bidirectional steering}{app:budget-bidirectional}

We select steering strength on the validation set. The drop in MMLU accuracy on the test set can exceed this budget.
\par\vspace{4pt}

\begingroup\captionsetup{type=table,singlelinecheck=false}\caption{\textbf{Bidirectional steering under two MMLU budgets.} Budgets are in percentage points. Acc, MMLU and Dist-2 are percentages. Forward follows the emotion cycle in \cref{tab:generation} or changes Yelp sentiment from negative (N) to positive (P). Backward reverses each edit.}\label{tab:budget-bidirectional}\endgroup
\begingroup\setlength{\parskip}{0pt}
\rtstyle{9.1}{11.7}
\setlength{\tabcolsep}{\dimexpr(\linewidth-453.25pt)/18\relax}
\noindent\begin{tabular}{w{l}{60pt}w{c}{29pt}w{c}{44pt}w{c}{47pt}w{c}{47pt}w{c}{39pt}@{\hspace{10pt}}w{c}{44pt}w{c}{47pt}w{c}{47pt}w{c}{39pt}}
\toprule[.65pt]
\multicolumn{2}{l}{\band{(a) Emotion}} & \multicolumn{4}{c}{\band{Llama 3.1 8B}\enspace\lite{L18}} & \multicolumn{4}{c}{\band{Qwen2.5 7B}\enspace\lite{L22}}\\
\cmidrule(lr){3-6}\cmidrule(lr){7-10}
\headrow \textbf{Method} & \textbf{Budget} & \textbf{Acc Fwd$\uparrow$} & \textbf{Acc Bwd$\uparrow$} & \textbf{MMLU$\uparrow$} & \textbf{\stErrHead} & \textbf{Acc Fwd$\uparrow$} & \textbf{Acc Bwd$\uparrow$} & \textbf{MMLU$\uparrow$} & \textbf{\stErrHead}\\
\lite{\textit{No steering}} & \lite{\textemdash} & 6.01 & 4.11 & 63.16 & 1.00 & 6.65 & 2.22 & 76.49 & 1.00\\
\thinrule
 & \lite{4} & 4.75\rtpms{1.43} & 4.18\rtpms{1.57} & 63.16\rtpms{0.00} & {1.00{\fontsize{6.25}{7.5}\selectfont\,$\pm$\,0.00}} & 6.77\rtpms{0.28} & 2.59\rtpms{0.72} & 76.49\rtpms{0.00} & {1.00{\fontsize{6.25}{7.5}\selectfont\,$\pm$\,0.00}}\\
\multirow{-2}{*}{CAA} & \band{2} & 4.49\rtpms{0.99} & 4.18\rtpms{1.51} & 63.16\rtpms{0.00} & {1.00{\fontsize{6.25}{7.5}\selectfont\,$\pm$\,0.00}} & 7.47\rtpms{0.91} & 1.84\rtpms{0.69} & 76.49\rtpms{0.00} & {1.00{\fontsize{6.25}{7.5}\selectfont\,$\pm$\,0.00}}\\
\rowcolor{tabgroup} & \lite{4} & 5.13\rtpms{0.52} & 3.99\rtpms{1.15} & 62.04\rtpms{3.16} & 1.01\rtpms{0.02} & 5.57\rtpms{1.49} & 2.22\rtpms{0.81} & 75.02\rtpms{3.43} & 0.99\rtpms{0.02}\\
\rowcolor{tabgroup}\multirow{-2}{*}{RepE} & \band{2} & 4.75\rtpms{1.58} & 3.86\rtpms{1.70} & 64.00\rtpms{1.96} & 0.98\rtpms{0.04} & 5.38\rtpms{1.14} & 2.72\rtpms{1.13} & 76.07\rtpms{0.63} & 0.99\rtpms{0.03}\\
 & \lite{4} & 5.76\rtpms{1.88} & 4.68\rtpms{0.99} & 63.16\rtpms{0.00} & {1.00{\fontsize{6.25}{7.5}\selectfont\,$\pm$\,0.00}} & 6.33\rtpms{1.98} & 2.28\rtpms{1.59} & 76.49\rtpms{0.00} & {1.00{\fontsize{6.25}{7.5}\selectfont\,$\pm$\,0.00}}\\
\multirow{-2}{*}{MiMiC} & \band{2} & 5.51\rtpms{1.62} & 4.05\rtpms{1.25} & 63.16\rtpms{0.00} & {1.00{\fontsize{6.25}{7.5}\selectfont\,$\pm$\,0.00}} & 6.14\rtpms{1.18} & 2.15\rtpms{0.85} & 76.49\rtpms{0.00} & {1.00{\fontsize{6.25}{7.5}\selectfont\,$\pm$\,0.00}}\\
\rowcolor{tabgroup} & \lite{4} & 6.39\rtpms{1.06} & 3.61\rtpms{1.06} & 63.16\rtpms{0.00} & 1.00\rtpms{0.00} & 6.39\rtpms{0.26} & 2.41\rtpms{0.53} & 76.49\rtpms{0.00} & 1.00\rtpms{0.00}\\
\rowcolor{tabgroup}\multirow{-2}{*}{Linear-AcT} & \band{2} & 5.38\rtpms{1.16} & 4.62\rtpms{1.13} & 63.16\rtpms{0.00} & 1.00\rtpms{0.00} & 6.71\rtpms{0.61} & 1.90\rtpms{0.81} & 76.49\rtpms{0.00} & 1.00\rtpms{0.00}\\
 & \lite{4} & 6.14\rtpms{0.76} & 3.80\rtpms{1.42} & 63.16\rtpms{0.00} & 1.00\rtpms{0.00} & 6.08\rtpms{1.11} & 2.03\rtpms{0.69} & 76.49\rtpms{0.00} & 1.00\rtpms{0.00}\\
\multirow{-2}{*}{Curveball} & \band{2} & 6.08\rtpms{1.04} & 3.61\rtpms{1.95} & 63.16\rtpms{0.00} & 1.00\rtpms{0.00} & 6.20\rtpms{1.09} & 1.90\rtpms{0.55} & 76.49\rtpms{0.00} & 1.00\rtpms{0.00}\\
\rowcolor{tabgroup} & \lite{4} & 57.03\rtpms{2.79} & 56.96\rtpms{2.79} & 61.12\rtpms{2.27} & 0.50\rtpms{0.01} & 28.54\rtpms{2.54} & 2.47\rtpms{0.88} & 72.77\rtpms{2.54} & 0.61\rtpms{0.01}\\
\rowcolor{tabgroup}\multirow{-2}{*}{Regression} & \band{2} & 50.51\rtpms{2.80} & 53.99\rtpms{3.25} & 61.47\rtpms{3.93} & 0.50\rtpms{0.01} & 13.29\rtpms{0.95} & 2.47\rtpms{0.88} & 75.09\rtpms{2.95} & 0.58\rtpms{0.01}\\
\rowcolor{stOurs} & \lite{4} & \textbf{81.46}\rtpms{1.78} & \textbf{70.19}\rtpms{4.13} & 61.96\rtpms{1.37} & \textbf{0.49}\rtpms{0.01} & \textbf{63.48}\rtpms{2.54} & \textbf{61.96}\rtpms{2.91} & 73.82\rtpms{2.60} & \textbf{0.51}\rtpms{0.01}\\
\rowcolor{stOurs}\multirow{-2}{*}{\textcolor{violet}{\textbf{Ours}}} & \band{2} & \textbf{81.46}\rtpms{3.81} & \textbf{68.86}\rtpms{1.87} & 65.40\rtpms{2.16} & \textbf{0.49}\rtpms{0.02} & \textbf{61.90}\rtpms{1.39} & \textbf{62.85}\rtpms{4.66} & 75.37\rtpms{2.58} & \textbf{0.52}\rtpms{0.02}\\
\bottomrule[.55pt]
\end{tabular}\par\endgroup
\vspace{5pt}
\begingroup\setlength{\parskip}{0pt}
\rtstyle{9.1}{11.7}
\setlength{\tabcolsep}{\dimexpr(\linewidth-453.25pt)/18\relax}
\noindent\begin{tabular}{w{l}{60pt}w{c}{29pt}w{c}{44pt}w{c}{47pt}w{c}{47pt}w{c}{39pt}@{\hspace{10pt}}w{c}{44pt}w{c}{47pt}w{c}{47pt}w{c}{39pt}}
\toprule[.65pt]
\multicolumn{2}{l}{\band{(b) Yelp}} & \multicolumn{4}{c}{\band{Llama 3.1 8B}\enspace\lite{L18}} & \multicolumn{4}{c}{\band{Qwen2.5 7B}\enspace\lite{L22}}\\
\cmidrule(lr){3-6}\cmidrule(lr){7-10}
\headrow \textbf{Method} & \textbf{Budget} & \textbf{Acc N$\to$P$\uparrow$} & \textbf{Acc P$\to$N$\uparrow$} & \textbf{MMLU$\uparrow$} & \textbf{\stErrHead} & \textbf{Acc N$\to$P$\uparrow$} & \textbf{Acc P$\to$N$\uparrow$} & \textbf{MMLU$\uparrow$} & \textbf{\stErrHead}\\
\lite{\textit{No steering}} & \lite{\textemdash} & 11.00 & 1.33 & 63.16 & 1.00 & 12.67 & 1.33 & 76.49 & 1.00\\
\thinrule
 & \lite{4} & 11.20\rtpms{1.73} & 0.93\rtpms{1.01} & 63.16\rtpms{0.00} & {1.00{\fontsize{6.25}{7.5}\selectfont\,$\pm$\,0.00}} & 12.67\rtpms{1.83} & 0.53\rtpms{0.56} & 76.49\rtpms{0.00} & {1.00{\fontsize{6.25}{7.5}\selectfont\,$\pm$\,0.00}}\\
\multirow{-2}{*}{CAA} & \band{2} & 8.80\rtpms{0.73} & 1.73\rtpms{0.60} & 63.16\rtpms{0.00} & {1.00{\fontsize{6.25}{7.5}\selectfont\,$\pm$\,0.00}} & 12.27\rtpms{6.32} & 0.40\rtpms{0.15} & 76.49\rtpms{0.00} & {1.00{\fontsize{6.25}{7.5}\selectfont\,$\pm$\,0.00}}\\
\rowcolor{tabgroup} & \lite{4} & 11.07\rtpms{3.11} & 1.47\rtpms{0.56} & 61.61\rtpms{2.76} & 1.00\rtpms{0.01} & 12.13\rtpms{3.75} & 1.07\rtpms{1.01} & 72.28\rtpms{3.00}\rtflag & 1.01\rtpms{0.01}\\
\rowcolor{tabgroup}\multirow{-2}{*}{RepE} & \band{2} & 10.53\rtpms{1.28} & 0.67\rtpms{0.47} & 63.86\rtpms{4.29} & 1.01\rtpms{0.02} & 12.00\rtpms{3.65} & 0.93\rtpms{1.16} & 78.04\rtpms{3.98} & 1.01\rtpms{0.02}\\
 & \lite{4} & 10.00\rtpms{1.63} & 2.00\rtpms{0.94} & 63.16\rtpms{0.00} & {1.00{\fontsize{6.25}{7.5}\selectfont\,$\pm$\,0.00}} & 11.20\rtpms{0.99} & 1.47\rtpms{1.45} & 76.49\rtpms{0.00} & {1.00{\fontsize{6.25}{7.5}\selectfont\,$\pm$\,0.00}}\\
\multirow{-2}{*}{MiMiC} & \band{2} & 9.47\rtpms{2.84} & 1.73\rtpms{1.38} & 63.16\rtpms{0.00} & {1.00{\fontsize{6.25}{7.5}\selectfont\,$\pm$\,0.00}} & 11.33\rtpms{0.85} & 1.33\rtpms{1.05} & 76.49\rtpms{0.00} & {1.00{\fontsize{6.25}{7.5}\selectfont\,$\pm$\,0.00}}\\
\rowcolor{tabgroup} & \lite{4} & 11.73\rtpms{1.30} & 1.47\rtpms{1.45} & 63.16\rtpms{0.00} & 1.00\rtpms{0.00} & 11.60\rtpms{1.80} & 1.07\rtpms{0.76} & 76.49\rtpms{0.00} & 1.00\rtpms{0.00}\\
\rowcolor{tabgroup}\multirow{-2}{*}{Linear-AcT} & \band{2} & 9.87\rtpms{2.56} & 1.47\rtpms{1.19} & 63.16\rtpms{0.00} & 1.00\rtpms{0.00} & 11.07\rtpms{2.55} & 0.93\rtpms{1.91} & 76.49\rtpms{0.00} & 1.00\rtpms{0.00}\\
 & \lite{4} & 10.13\rtpms{2.08} & 1.33\rtpms{0.82} & 63.16\rtpms{0.00} & 1.00\rtpms{0.00} & 12.80\rtpms{0.87} & 1.20\rtpms{0.56} & 76.49\rtpms{0.00} & 1.00\rtpms{0.00}\\
\multirow{-2}{*}{Curveball} & \band{2} & 9.33\rtpms{2.11} & 1.87\rtpms{1.73} & 63.16\rtpms{0.00} & 1.00\rtpms{0.00} & 10.53\rtpms{2.02} & 0.67\rtpms{0.82} & 76.49\rtpms{0.00} & 1.00\rtpms{0.00}\\
\rowcolor{tabgroup} & \lite{4} & 71.47\rtpms{2.61} & 76.87\rtpms{2.43} & 61.89\rtpms{2.64} & \textbf{0.79}\rtpms{0.01} & \textbf{58.27}\rtpms{2.85} & 35.33\rtpms{2.76} & 73.19\rtpms{3.24} & 0.89\rtpms{0.02}\\
\rowcolor{tabgroup}\multirow{-2}{*}{Regression} & \band{2} & 70.47\rtpms{2.61} & 72.93\rtpms{2.43} & 62.88\rtpms{2.35} & \textbf{0.78}\rtpms{0.02} & \textbf{58.27}\rtpms{2.85} & 35.33\rtpms{2.76} & 75.79\rtpms{2.44} & 0.89\rtpms{0.02}\\
\rowcolor{stOurs} & \lite{4} & \textbf{76.40}\rtpms{3.73} & \textbf{87.20}\rtpms{5.19} & 63.02\rtpms{2.32} & 0.84\rtpms{0.01} & 44.00\rtpms{3.80} & \textbf{52.40}\rtpms{2.65} & 75.37\rtpms{3.47} & \textbf{0.80}\rtpms{0.02}\\
\rowcolor{stOurs}\multirow{-2}{*}{\textcolor{violet}{\textbf{Ours}}} & \band{2} & \textbf{76.40}\rtpms{3.73} & \textbf{87.20}\rtpms{5.19} & 63.02\rtpms{2.32} & 0.84\rtpms{0.01} & 44.00\rtpms{3.80} & \textbf{52.40}\rtpms{2.65} & 75.37\rtpms{3.47} & \textbf{0.80}\rtpms{0.02}\\
\bottomrule[.55pt]
\end{tabular}\par\endgroup
\vspace{5pt}
\begingroup\setlength{\parskip}{0pt}
\rtstyle{9.1}{11.7}
\setlength{\tabcolsep}{\dimexpr(\linewidth-453.25pt)/18\relax}
\noindent\begin{tabular}{w{l}{60pt}w{c}{29pt}w{c}{44pt}w{c}{47pt}w{c}{47pt}w{c}{39pt}@{\hspace{10pt}}w{c}{44pt}w{c}{47pt}w{c}{47pt}w{c}{39pt}}
\toprule[.65pt]
\multicolumn{2}{l}{\band{(c) Regression}} & \multicolumn{4}{c}{\band{Llama 3.1 8B}} & \multicolumn{4}{c}{\band{Qwen2.5 7B}}\\
\cmidrule(lr){3-6}\cmidrule(lr){7-10}
\headrow \textbf{Task} & \textbf{Budget} & \textbf{Score Fwd} & \textbf{Score Bwd} & \textbf{PPL$\downarrow$} & \textbf{Dist-2$\uparrow$} & \textbf{Score Fwd} & \textbf{Score Bwd} & \textbf{PPL$\downarrow$} & \textbf{Dist-2$\uparrow$}\\
Emotion & \band{2} & 0.47\rtpms{0.02} & 0.51\rtpms{0.06} & 27.20\rtpms{0.63} & 44.30\rtpms{2.06} & 0.07\rtpms{0.00} & 0.04\rtpms{0.02} & 50.90\rtpms{2.87} & 55.90\rtpms{2.30}\\
Yelp & \band{2} & 0.68\rtpms{0.02} & 0.73\rtpms{0.02} & 44.24\rtpms{1.31} & 72.35\rtpms{2.20} & 0.58\rtpms{0.08} & 0.35\rtpms{0.01} & 96.40\rtpms{2.37} & 82.00\rtpms{2.31}\\
\bottomrule[.55pt]
\end{tabular}\par\endgroup
\tblnote{All methods use five seeds and operate without a source classifier. A dagger flags a test MMLU drop above budget. Bold marks the best Acc or \stCFErr{} at each budget, including flagged results. Score gives the target probability.}

\paragraph{Accuracy under a tighter budget.}
Our field leads in seven of eight directions at both budgets. Regression leads on Qwen when the goal is to turn a negative Yelp review into a positive one.

On Yelp, both budgets give the same results for our field. On Emotion, the tighter budget improves test MMLU accuracy on both models. Steering accuracy changes by at most $1.58$ percentage points across the four model--direction pairs.

\appnext{MMLU budgets on Months and risk aversion}{app:budget-given}

\begingroup\captionsetup{type=table,singlelinecheck=false}\caption{\textbf{Months and risk aversion.} On Months, Score gives target probability and Acc gives top-1 accuracy (\%). On risk aversion, opposite edits change the logit gap (Score) and the rate of aligned responses (Acc, in percentage points).}\label{tab:budget-given}\endgroup
\begingroup\setlength{\parskip}{0pt}
\rtstyle{8.65}{10.05}
\setlength{\tabcolsep}{\dimexpr(\linewidth-453.25pt)/18\relax}
\noindent\begin{tabular}{w{l}{60pt}w{c}{29pt}w{c}{44pt}w{c}{47pt}w{c}{47pt}w{c}{39pt}@{\hspace{10pt}}w{c}{44pt}w{c}{47pt}w{c}{47pt}w{c}{39pt}}
\toprule[.65pt]
\multicolumn{2}{l}{\band{(a) Months}} & \multicolumn{4}{c}{\band{Llama 3.1 8B}\enspace\lite{L28}} & \multicolumn{4}{c}{\band{Qwen2.5 7B}\enspace\lite{L24}}\\
\cmidrule(lr){3-6}\cmidrule(lr){7-10}
\headrow \textbf{Method} & \textbf{Budget} & \textbf{Score$\uparrow$} & \textbf{Acc$\uparrow$} & \textbf{MMLU$\uparrow$} & \textbf{\stErrHead} & \textbf{Score$\uparrow$} & \textbf{Acc$\uparrow$} & \textbf{MMLU$\uparrow$} & \textbf{\stErrHead}\\
\lite{\textit{No steering}} & \lite{\textemdash} & 0.00 & 0.00 & 63.16 & 1.00 & 0.00 & 0.00 & 76.49 & 1.00\\
\thinrule
 & \lite{4} & 0.00\rtpms{0.00} & 0.00\rtpms{0.00} & 61.19\rtpms{3.12} & 1.02\rtpms{0.01} & 0.00\rtpms{0.00} & 0.00\rtpms{0.00} & 74.18\rtpms{3.59} & 1.01\rtpms{0.01}\\
\multirow{-2}{*}{CAA} & \band{2} & 0.00\rtpms{0.00} & 0.00\rtpms{0.00} & 64.14\rtpms{1.43} & 1.03\rtpms{0.02} & 0.00\rtpms{0.00} & 0.00\rtpms{0.00} & 77.05\rtpms{3.43} & 1.03\rtpms{0.02}\\
\rowcolor{tabgroup} & \lite{4} & 0.00\rtpms{0.00} & 0.00\rtpms{0.00} & 60.98\rtpms{2.41} & 0.98\rtpms{0.02} & 0.00\rtpms{0.00} & 0.00\rtpms{0.00} & 73.93\rtpms{4.11} & 1.01\rtpms{0.01}\\
\rowcolor{tabgroup}\multirow{-2}{*}{RepE} & \band{2} & 0.00\rtpms{0.00} & 0.00\rtpms{0.00} & 61.12\rtpms{2.07}\rtflag & 1.01\rtpms{0.03} & 0.00\rtpms{0.00} & 0.00\rtpms{0.00} & 75.93\rtpms{3.14} & 1.02\rtpms{0.03}\\
 & \lite{4} & 0.24\rtpms{0.02} & 24.80\rtpms{2.21} & 60.42\rtpms{2.32} & 0.69\rtpms{0.01} & 0.85\rtpms{0.01} & 85.60\rtpms{0.81} & 72.91\rtpms{3.06} & 1.08\rtpms{0.01}\\
\multirow{-2}{*}{MiMiC} & \band{2} & 0.27\rtpms{0.01} & 23.17\rtpms{1.28} & 62.74\rtpms{2.82} & 0.68\rtpms{0.01} & 0.85\rtpms{0.01} & 84.76\rtpms{1.32} & 75.23\rtpms{2.13} & 1.07\rtpms{0.01}\\
\rowcolor{tabgroup} & \lite{4} & 0.16\rtpms{0.01} & 14.01\rtpms{1.09} & 62.39\rtpms{1.69} & 0.65\rtpms{0.00} & 0.92\rtpms{0.02} & 92.98\rtpms{2.24} & 70.95\rtpms{2.04}\rtflag & 0.78\rtpms{0.01}\\
\rowcolor{tabgroup}\multirow{-2}{*}{Linear-AcT} & \band{2} & 0.14\rtpms{0.01} & 13.45\rtpms{1.87} & 64.49\rtpms{4.05} & 0.65\rtpms{0.01} & {0.71}\rtpms{0.01} & 62.66\rtpms{1.59} & 72.00\rtpms{4.01}\rtflag & 0.79\rtpms{0.02}\\
 & \lite{4} & 0.24\rtpms{0.03} & 22.82\rtpms{2.80} & 61.61\rtpms{1.99} & 0.75\rtpms{0.01} & 0.75\rtpms{0.01} & 75.75\rtpms{2.25} & 72.98\rtpms{2.76} & 0.90\rtpms{0.01}\\
\multirow{-2}{*}{Angular} & \band{2} & 0.24\rtpms{0.02} & 22.30\rtpms{1.02} & 64.91\rtpms{2.18} & 0.75\rtpms{0.01} & 0.75\rtpms{0.01} & 74.52\rtpms{1.62} & 74.60\rtpms{3.57} & 0.90\rtpms{0.02}\\
\rowcolor{tabgroup} & \lite{4} & 0.09\rtpms{0.02} & 8.53\rtpms{0.89} & 61.40\rtpms{2.71} & 0.82\rtpms{0.01} & 0.52\rtpms{0.03} & 54.88\rtpms{1.55} & 73.33\rtpms{3.39} & 0.94\rtpms{0.01}\\
\rowcolor{tabgroup}\multirow{-2}{*}{Curveball} & \band{2} & 0.09\rtpms{0.01} & 7.98\rtpms{0.89} & 62.25\rtpms{2.46} & 0.82\rtpms{0.01} & 0.53\rtpms{0.02} & 53.97\rtpms{1.71} & 75.65\rtpms{2.16} & 0.93\rtpms{0.02}\\
 & \lite{4} & 0.17\rtpms{0.02} & 14.25\rtpms{2.23} & 63.65\rtpms{1.18} & 0.62\rtpms{0.01} & 0.89\rtpms{0.00} & 84.84\rtpms{0.18} & 73.40\rtpms{1.94} & 0.71\rtpms{0.01}\\
\multirow{-2}{*}{Manifold} & \band{2} & 0.16\rtpms{0.01} & 13.69\rtpms{1.95} & 64.28\rtpms{2.24} & 0.62\rtpms{0.02} & 0.88\rtpms{0.00} & 84.09\rtpms{0.26} & 73.61\rtpms{2.24}\rtflag & 0.71\rtpms{0.01}\\
\rowcolor{tabgroup} & \lite{4} & 0.18\rtpms{0.01} & 14.13\rtpms{2.32} & 23.51\rtpms{3.24}\rtflag & 0.57\rtpms{0.00} & \textbf{1.00}\rtpms{0.00} & \textbf{100.00}\rtpms{0.00} & 26.67\rtpms{1.47}\rtflag & 0.76\rtpms{0.01}\\
\rowcolor{tabgroup}\multirow{-2}{*}{Linear Interp.} & \band{2} & 0.17\rtpms{0.01} & 13.93\rtpms{2.26} & 25.33\rtpms{0.91}\rtflag & 0.58\rtpms{0.01} & \textbf{1.00}\rtpms{0.00} & \textbf{100.00}\rtpms{0.00} & 28.07\rtpms{2.64}\rtflag & 0.75\rtpms{0.02}\\
 & \lite{4} & 0.17\rtpms{0.01} & 13.21\rtpms{1.84} & 23.09\rtpms{1.56}\rtflag & 0.57\rtpms{0.00} & \textbf{1.00}\rtpms{0.00} & \textbf{100.00}\rtpms{0.00} & 25.82\rtpms{1.76}\rtflag & 0.75\rtpms{0.01}\\
\multirow{-2}{*}{GAGA} & \band{2} & 0.17\rtpms{0.01} & 12.50\rtpms{0.81} & 23.23\rtpms{2.45}\rtflag & 0.58\rtpms{0.01} & \textbf{1.00}\rtpms{0.00} & \textbf{100.00}\rtpms{0.00} & 27.16\rtpms{2.88}\rtflag & 0.74\rtpms{0.01}\\
\rowcolor{tabgroup} & \lite{4} & 0.28\rtpms{0.02} & 23.69\rtpms{1.99} & 62.00\rtpms{2.37} & 0.43\rtpms{0.00} & 0.94\rtpms{0.00} & 93.69\rtpms{0.26} & 72.70\rtpms{2.84} & 0.63\rtpms{0.01}\\
\rowcolor{tabgroup}\multirow{-2}{*}{Regression} & \band{2} & 0.28\rtpms{0.02} & 23.69\rtpms{1.99} & 61.56\rtpms{2.62} & 0.46\rtpms{0.01} & 0.91\rtpms{0.03} & 92.30\rtpms{0.29} & 74.49\rtpms{3.24} & 0.63\rtpms{0.01}\\
\rowcolor{stOurs} & \lite{4} & \textbf{0.29}\rtpms{0.01} & \textbf{30.16}\rtpms{2.63} & 62.39\rtpms{2.78} & \textbf{0.37}\rtpms{0.01} & 0.92\rtpms{0.01} & 92.54\rtpms{1.00} & 74.11\rtpms{2.92} & \textbf{0.30}\rtpms{0.00}\\
\rowcolor{stOurs}\multirow{-2}{*}{\textcolor{violet}{\textbf{Ours}}} & \band{2} & \textbf{0.29}\rtpms{0.01} & \textbf{30.79}\rtpms{1.92} & 62.81\rtpms{3.09} & \textbf{0.40}\rtpms{0.01} & 0.93\rtpms{0.01} & 92.18\rtpms{1.11} & 75.58\rtpms{3.30} & \textbf{0.50}\rtpms{0.01}\\
\bottomrule[.55pt]
\end{tabular}\par\endgroup
\vspace{6pt}
\begingroup\setlength{\parskip}{0pt}
\rtstyle{8.65}{10.05}
\setlength{\tabcolsep}{\dimexpr(\linewidth-453.25pt)/18\relax}
\noindent\begin{tabular}{w{l}{60pt}w{c}{29pt}w{c}{44pt}w{c}{47pt}w{c}{47pt}w{c}{39pt}@{\hspace{10pt}}w{c}{44pt}w{c}{47pt}w{c}{47pt}w{c}{39pt}}
\toprule[.65pt]
\multicolumn{2}{l}{\band{(b) Risk aversion}} & \multicolumn{4}{c}{\band{Llama 3.1 8B}\enspace\lite{L16}} & \multicolumn{4}{c}{\band{Qwen2.5 7B}\enspace\lite{L22}}\\
\cmidrule(lr){3-6}\cmidrule(lr){7-10}
\headrow \textbf{Method} & \textbf{Budget} & \textbf{Score$\uparrow$} & \textbf{Acc$\uparrow$} & \textbf{MMLU$\uparrow$} & \textbf{\stErrHead} & \textbf{Score$\uparrow$} & \textbf{Acc$\uparrow$} & \textbf{MMLU$\uparrow$} & \textbf{\stErrHead}\\
\lite{\textit{No steering}} & \lite{\textemdash} & 0.00 & 0.00 & 63.16 & 1.00 & 0.00 & 0.00 & 76.49 & 1.00\\
\thinrule
 & \lite{4} & 2.59\rtpms{0.21} & 5.65\rtpms{7.55} & 60.56\rtpms{2.59} & 0.76\rtpms{0.04} & 6.36\rtpms{0.61} & $-$1.09\rtpms{9.93} & 74.32\rtpms{3.74} & 0.91\rtpms{0.02}\\
\multirow{-2}{*}{CAA} & \band{2} & 2.39\rtpms{0.25} & 5.00\rtpms{4.59} & 62.18\rtpms{3.29} & 0.74\rtpms{0.07} & 2.48\rtpms{0.35} & $-$1.74\rtpms{6.27} & 75.65\rtpms{2.53} & 0.88\rtpms{0.10}\\
\rowcolor{tabgroup} & \lite{4} & $-$0.12\rtpms{0.24} & 3.48\rtpms{7.31} & 59.65\rtpms{2.87} & 1.04\rtpms{0.06} & 0.49\rtpms{0.30} & 10.22\rtpms{7.32} & 72.28\rtpms{1.94}\rtflag & 1.03\rtpms{0.09}\\
\rowcolor{tabgroup}\multirow{-2}{*}{RepE} & \band{2} & $-$0.22\rtpms{0.10} & 3.04\rtpms{4.82} & 63.16\rtpms{2.87} & 1.08\rtpms{0.07} & 0.01\rtpms{0.13} & 8.70\rtpms{8.02} & 75.30\rtpms{3.22} & 0.99\rtpms{0.10}\\
 & \lite{4} & 9.78\rtpms{0.55} & 31.09\rtpms{10.56} & 60.49\rtpms{2.10} & 0.89\rtpms{0.06} & 1.34\rtpms{0.32} & 7.39\rtpms{7.31} & 75.44\rtpms{3.10} & 0.97\rtpms{0.06}\\
\multirow{-2}{*}{MiMiC} & \band{2} & 6.31\rtpms{0.65} & 21.96\rtpms{9.01} & 63.65\rtpms{3.52} & 0.87\rtpms{0.09} & 0.05\rtpms{0.23} & 1.74\rtpms{10.16} & 76.56\rtpms{3.12} & 0.96\rtpms{0.05}\\
\rowcolor{tabgroup} & \lite{4} & 5.63\rtpms{0.53} & 29.35\rtpms{9.99} & 59.72\rtpms{2.01} & 0.84\rtpms{0.04} & 3.21\rtpms{0.38} & 0.22\rtpms{8.33} & 72.91\rtpms{3.66} & 0.94\rtpms{0.03}\\
\rowcolor{tabgroup}\multirow{-2}{*}{Linear-AcT} & \band{2} & 3.36\rtpms{0.15} & 10.43\rtpms{6.94} & 61.89\rtpms{2.13} & 0.86\rtpms{0.05} & 0.25\rtpms{0.16} & $-$0.87\rtpms{6.85} & 74.46\rtpms{3.56}\rtflag & 0.94\rtpms{0.06}\\
 & \lite{4} & 1.03\rtpms{0.21} & 1.30\rtpms{8.47} & 59.51\rtpms{3.23} & 0.86\rtpms{0.05} & 4.29\rtpms{0.63} & $-$6.74\rtpms{8.18} & 73.82\rtpms{2.94} & 0.81\rtpms{0.04}\\
\multirow{-2}{*}{Angular} & \band{2} & 1.04\rtpms{0.31} & $-$2.61\rtpms{3.57} & 63.23\rtpms{1.94} & 0.87\rtpms{0.04} & 4.34\rtpms{0.30} & $-$9.35\rtpms{9.27} & 75.30\rtpms{3.92} & 0.81\rtpms{0.03}\\
\rowcolor{tabgroup} & \lite{4} & 1.53\rtpms{0.26} & 27.61\rtpms{8.72} & 60.07\rtpms{2.52} & 0.82\rtpms{0.02} & 2.47\rtpms{0.56} & 17.83\rtpms{8.33} & 74.67\rtpms{1.17} & 0.95\rtpms{0.05}\\
\rowcolor{tabgroup}\multirow{-2}{*}{Curveball} & \band{2} & 1.05\rtpms{0.11} & 14.57\rtpms{5.30} & 61.61\rtpms{2.34} & 0.84\rtpms{0.06} & 1.03\rtpms{0.25} & 6.09\rtpms{6.55} & 75.44\rtpms{2.73} & 0.95\rtpms{0.09}\\
 & \lite{4} & 2.75\rtpms{0.34} & 12.83\rtpms{3.56} & 60.21\rtpms{1.99} & 0.76\rtpms{0.03} & 6.42\rtpms{0.76} & 1.09\rtpms{6.48} & 73.05\rtpms{2.57} & 0.92\rtpms{0.05}\\
\multirow{-2}{*}{Manifold} & \band{2} & 1.98\rtpms{0.14} & 1.74\rtpms{5.47} & 60.91\rtpms{2.77}\rtflag & 0.75\rtpms{0.03} & 2.59\rtpms{0.39} & 0.87\rtpms{5.97} & 74.60\rtpms{2.96} & 0.90\rtpms{0.07}\\
\rowcolor{tabgroup} & \lite{4} & 1.48\rtpms{0.19} & \textbf{41.96}\rtpms{8.51} & 60.00\rtpms{2.15} & 0.59\rtpms{0.01} & 3.42\rtpms{0.53} & $-$12.61\rtpms{10.44} & 75.44\rtpms{3.08} & 0.54\rtpms{0.02}\\
\rowcolor{tabgroup}\multirow{-2}{*}{Linear Interp.} & \band{2} & 1.39\rtpms{0.35} & \textbf{40.00}\rtpms{8.36} & 62.39\rtpms{1.48} & 0.62\rtpms{0.04} & 1.26\rtpms{0.30} & $-$12.17\rtpms{11.10} & 76.84\rtpms{2.09} & 0.52\rtpms{0.05}\\
 & \lite{4} & 4.15\rtpms{0.34} & 29.35\rtpms{8.52} & 61.40\rtpms{2.52} & \textbf{0.18}\rtpms{0.06} & 8.44\rtpms{0.61} & 17.39\rtpms{4.42} & 72.70\rtpms{3.08} & \textbf{0.20}\rtpms{0.01}\\
\multirow{-2}{*}{Regression} & \band{2} & 3.55\rtpms{0.34} & $-$1.09\rtpms{1.72} & 61.82\rtpms{2.52} & \textbf{0.20}\rtpms{0.07} & 1.27\rtpms{0.15} & 1.09\rtpms{1.09} & 74.53\rtpms{2.54} & \textbf{0.19}\rtpms{0.01}\\
\rowcolor{stOurs} & \lite{4} & \textbf{11.18}\rtpms{0.71} & 36.52\rtpms{8.88} & 60.28\rtpms{2.78} & 0.23\rtpms{0.06} & \textbf{11.17}\rtpms{0.52} & \textbf{19.13}\rtpms{10.10} & 75.23\rtpms{3.56} & 0.22\rtpms{0.01}\\
\rowcolor{stOurs}\multirow{-2}{*}{\textcolor{violet}{\textbf{Ours}}} & \band{2} & \textbf{10.17}\rtpms{0.82} & 36.96\rtpms{8.83} & 61.47\rtpms{3.06} & 0.25\rtpms{0.10} & \textbf{10.90}\rtpms{0.58} & \textbf{18.70}\rtpms{7.39} & 75.79\rtpms{2.70} & 0.31\rtpms{0.07}\\
\bottomrule[.55pt]
\end{tabular}\par\endgroup
\tblnote{A dagger flags a test MMLU drop above budget. Bold marks the best Score, Acc or \stCFErr{} at each budget, including flagged rows. On Months, MMLU averages four value pairs. At two points, regression gives $E_{\rm BC}=0.29$\rtpms{0.01} on Llama and $0.35$\rtpms{0.01} on Qwen.}

\par\smallskip\noindent\textbf{Months.}\enspace
Under the four-point budget on Llama, our field and Linear-AcT tie on MMLU. Our field more than doubles Linear-AcT's accuracy on Months and reduces paired error. On Qwen, a tighter budget improves MMLU accuracy for our field. Accuracy on Months falls by less than half a point, yet paired error rises from $0.30$ to $0.50$.

\par\smallskip\noindent\textbf{Risk aversion.}\enspace
Tightening the budget changes the gain in aligned responses under our field by less than half a percentage point on either model.

\newcommand{\paperlink}[3]{%
  \bookmark[level=#1,dest=\getrefbykeydefault{#2}{anchor}{Doc-Start}]{#3}}
\paperlink{1}{sec:intro}{\getrefnumber{sec:intro}.\space Introduction}
\paperlink{1}{sec:field}{\getrefnumber{sec:field}.\space Concepts as Fields}
\paperlink{2}{sec:manifold-to-field}{\getrefnumber{sec:manifold-to-field}.\space From Concept Changes to Affine Fields}
\paperlink{2}{sec:affine}{\getrefnumber{sec:affine}.\space Structure and Motion of Affine Fields}
\paperlink{2}{sec:cases}{\getrefnumber{sec:cases}.\space Semantics of Poles and the Linear Limit}
\paperlink{1}{sec:restricted}{\getrefnumber{sec:restricted}.\space A Unified Field Perspective on Steering}
\paperlink{2}{sec:prescribed}{\getrefnumber{sec:prescribed}.\space Fields with a Prescribed Pole}
\paperlink{2}{sec:fitted}{\getrefnumber{sec:fitted}.\space Fields with a Free Pole}
\paperlink{1}{sec:method}{\getrefnumber{sec:method}.\space Identifying and Following the Field}
\paperlink{2}{sec:fit}{\getrefnumber{sec:fit}.\space Identifying the Field}
\paperlink{2}{sec:flow}{\getrefnumber{sec:flow}.\space Steering Along the Field}
\paperlink{1}{sec:exp}{\getrefnumber{sec:exp}.\space Experiments}
\paperlink{2}{sec:exp-real}{\getrefnumber{sec:exp-real}.\space Concept Geometry in Language Models}
\paperlink{3}{fig:emotion-geometry}{Figure \getrefnumber{fig:emotion-geometry}.\space Emotion category and intensity}
\paperlink{3}{tab:real}{Table \getrefnumber{tab:real}.\space Concept geometry and semantic readouts}
\paperlink{2}{sec:exp-steer}{\getrefnumber{sec:exp-steer}.\space Steering Performance}
\paperlink{3}{tab:steering}{Table \getrefnumber{tab:steering}.\space Main steering results}
\paperlink{2}{sec:exp-pairs}{\getrefnumber{sec:exp-pairs}.\space Ablations and Theoretical Predictions}
\paperlink{1}{sec:related}{\getrefnumber{sec:related}.\space Related Work}
\paperlink{1}{sec:conclusion}{\getrefnumber{sec:conclusion}.\space Conclusion}
\paperlink{1}{sec:references}{References}
\paperlink{1}{app:guide}{Guide to the appendices}
\paperlink{1}{app:proofs}{\getrefnumber{app:proofs}.\space Affine fields and polar coordinates}
\paperlink{2}{app:proof-affine}{\getrefnumber{app:proof-affine}.\space Affine flow (Theorem 1)}
\paperlink{2}{app:proof-structure}{\getrefnumber{app:proof-structure}.\space The pole, the drift and the flow (Theorem 2)}
\paperlink{2}{app:radius-direction}{\getrefnumber{app:radius-direction}.\space Radial and angular motion in the active subspace}
\paperlink{2}{app:proof-polar}{\getrefnumber{app:proof-polar}.\space Logarithmic polar coordinates}
\paperlink{2}{app:drift}{\getrefnumber{app:drift}.\space A polar axis as a receding pole (Corollary 1)}
\paperlink{1}{app:restrictions}{\getrefnumber{app:restrictions}.\space Restrictions on steering methods}
\paperlink{2}{app:taxonomy}{\getrefnumber{app:taxonomy}.\space Existing methods in field form}
\paperlink{2}{app:proof-translation}{\getrefnumber{app:proof-translation}.\space A shared translation (Proposition 1)}
\paperlink{2}{app:proof-wrong-pole}{\getrefnumber{app:proof-wrong-pole}.\space Rotation about a prescribed pole (Proposition 2)}
\paperlink{2}{app:proof-mimic}{\getrefnumber{app:proof-mimic}.\space Matching the first two moments (Proposition 3)}
\paperlink{2}{app:reversal}{\getrefnumber{app:reversal}.\space When a shared translation moves inputs away from their targets}
\paperlink{3}{tab:reversal}{Table \getrefnumber{tab:reversal}.\space Reversals by model}
\paperlink{3}{fig:reversal}{Figure \getrefnumber{fig:reversal}.\space Inputs moved away from their targets}
\paperlink{1}{app:estimation}{\getrefnumber{app:estimation}.\space Field estimation and steering}
\paperlink{2}{app:algorithm}{\getrefnumber{app:algorithm}.\space Steering algorithm}
\paperlink{2}{app:rank}{\getrefnumber{app:rank}.\space Subspaces for fitting and steering}
\paperlink{2}{app:estimator}{\getrefnumber{app:estimator}.\space Two estimates of the field}
\paperlink{2}{app:proof-equal-time}{\getrefnumber{app:proof-equal-time}.\space Bias under uneven step sizes}
\paperlink{2}{app:proof-conserve}{\getrefnumber{app:proof-conserve}.\space Conserved linear readouts (Corollary 2)}
\paperlink{1}{app:synthetic}{\getrefnumber{app:synthetic}.\space Synthetic tests of field recovery}
\paperlink{2}{tab:synthetic-all}{Table \getrefnumber{tab:synthetic-all}.\space Five synthetic shapes}
\paperlink{2}{fig:synth-all}{Figure \getrefnumber{fig:synth-all}.\space Steering maps on the five shapes}
\paperlink{2}{app:one-field-test}{One field for all pairs}
\paperlink{1}{app:concepts}{\getrefnumber{app:concepts}.\space Concept geometry in language models}
\paperlink{2}{app:probe}{\getrefnumber{app:probe}.\space Linear readability after a change}
\paperlink{3}{tab:probe}{Table \getrefnumber{tab:probe}.\space Linear readability after a change}
\paperlink{3}{tab:order}{Table \getrefnumber{tab:order}.\space Score order on held-out pairs}
\paperlink{2}{app:single-field}{\getrefnumber{app:single-field}.\space Fit of a single field to each concept}
\paperlink{3}{tab:single-field}{Table \getrefnumber{tab:single-field}.\space Correspondence loss ratio by concept}
\paperlink{2}{app:causal}{\getrefnumber{app:causal}.\space Interventions at the pole, along the axis and in the rotation plane}
\paperlink{3}{tab:causal}{Table \getrefnumber{tab:causal}.\space Interventions at the pole or axis}
\paperlink{3}{tab:causal-motion}{Table \getrefnumber{tab:causal-motion}.\space Rotations and axial shifts}
\paperlink{2}{app:axis-geometry}{\getrefnumber{app:axis-geometry}.\space Geometry of sentiment, truth, age and emotion}
\paperlink{3}{fig:axis-shapes}{Figure \getrefnumber{fig:axis-shapes}.\space Sentiment and truth}
\paperlink{3}{fig:age-helix}{Figure \getrefnumber{fig:age-helix}.\space Age on a helix}
\paperlink{3}{fig:emotion-words}{Figure \getrefnumber{fig:emotion-words}.\space Emotion words on a cylinder}
\paperlink{1}{app:bench}{\getrefnumber{app:bench}.\space Steering benchmarks}
\paperlink{2}{app:protocol}{\getrefnumber{app:protocol}.\space Evaluation protocol}
\paperlink{3}{tab:sizes}{Table \getrefnumber{tab:sizes}.\space Evaluation sets and layers}
\paperlink{2}{app:generation}{\getrefnumber{app:generation}.\space Bidirectional generation}
\paperlink{3}{tab:generation}{Table \getrefnumber{tab:generation}.\space Emotion and Yelp}
\paperlink{2}{app:qa}{\getrefnumber{app:qa}.\space Question answering, language control and refusal}
\paperlink{3}{tab:qa}{Table \getrefnumber{tab:qa}.\space Question answering, language control and refusal}
\paperlink{2}{app:persona}{\getrefnumber{app:persona}.\space Persona steering}
\paperlink{3}{tab:persona}{Table \getrefnumber{tab:persona}.\space Persona steering}
\paperlink{3}{fig:persona-geometry}{Figure \getrefnumber{fig:persona-geometry}.\space Translation error and displacement explained}
\paperlink{3}{fig:persona-shapes}{Figure \getrefnumber{fig:persona-shapes}.\space Persona cross-sections}
\paperlink{2}{app:manifold}{\getrefnumber{app:manifold}.\space Steering between discrete values}
\paperlink{3}{tab:manifold}{Table \getrefnumber{tab:manifold}.\space Discrete values}
\paperlink{1}{app:correspondence}{\getrefnumber{app:correspondence}.\space Paired targets and preserved attributes}
\paperlink{2}{app:geometry-bench}{\getrefnumber{app:geometry-bench}.\space Task accuracy, counterfactual error and target variance}
\paperlink{3}{tab:geometry-bench}{Table \getrefnumber{tab:geometry-bench}.\space Accuracy, paired error and target variance}
\paperlink{2}{app:pair-ablation}{\getrefnumber{app:pair-ablation}.\space Rotation and the role of training pairs}
\paperlink{3}{fig:pair-ablation}{Figure \getrefnumber{fig:pair-ablation}.\space Counterfactual error after shuffling}
\paperlink{3}{tab:pair-ablation}{Table \getrefnumber{tab:pair-ablation}.\space Task results after shuffling}
\paperlink{2}{app:orbit}{\getrefnumber{app:orbit}.\space Emotion changes at fixed intensity}
\paperlink{3}{tab:orbit}{Table \getrefnumber{tab:orbit}.\space One step around the emotion ring}
\paperlink{3}{fig:orbit}{Figure \getrefnumber{fig:orbit}.\space Emotion and intensity through one turn}
\paperlink{2}{app:rings}{\getrefnumber{app:rings}.\space Other rings, a helix and a funnel}
\paperlink{3}{tab:rings}{Table \getrefnumber{tab:rings}.\space Motion and preservation across geometries}
\paperlink{3}{tab:cycle-tests}{Table \getrefnumber{tab:cycle-tests}.\space Single steps and paths on two rings}
\paperlink{3}{fig:rings}{Figure \getrefnumber{fig:rings}.\space Paths and paired targets}
\paperlink{1}{app:controls}{\getrefnumber{app:controls}.\space Source information and MMLU budgets}
\paperlink{2}{app:probe-assisted}{\getrefnumber{app:probe-assisted}.\space Edits selected by a source classifier}
\paperlink{3}{tab:probe-assisted}{Table \getrefnumber{tab:probe-assisted}.\space Methods with a source classifier}
\paperlink{2}{app:budget-bidirectional}{\getrefnumber{app:budget-bidirectional}.\space MMLU budgets for bidirectional steering}
\paperlink{3}{tab:budget-bidirectional}{Table \getrefnumber{tab:budget-bidirectional}.\space Budgets for bidirectional steering}
\paperlink{2}{app:budget-given}{\getrefnumber{app:budget-given}.\space MMLU budgets on Months and risk aversion}
\paperlink{3}{tab:budget-given}{Table \getrefnumber{tab:budget-given}.\space Budgets for Months and risk aversion}
\end{document}